\documentclass[lettersize,journal]{IEEEtran}
\usepackage{amsmath,amsfonts}
\usepackage{algorithmic}
\usepackage{algorithm}
\usepackage{array}
\usepackage[caption=false,font=normalsize,labelfont=sf,textfont=sf]{subfig}
\usepackage{textcomp}
\usepackage{stfloats}
\usepackage{url}
\usepackage{verbatim}
\usepackage{graphicx}
\usepackage{cite}
\usepackage{graphicx}
\renewcommand{\arraystretch}{1.3} 
\usepackage{float}  % forge figure position
\usepackage{textcomp}
\usepackage{booktabs}
\usepackage{diagbox}  
\usepackage{bbm}
\usepackage{verbatim}

\usepackage{color}
\usepackage{multirow}
\usepackage{colortbl}
\usepackage{listings}
\usepackage{xcolor}
\usepackage{amsthm}
\usepackage{subcaption}
\usepackage{orcidlink}

\newtheorem{definition}{Definition}[section]
\newtheorem{proposition}{Proposition}[section]

\newtheorem{theorem}{Theorem}[section]

\usepackage{multirow}
\usepackage{makecell}
\usepackage[table]{xcolor}

\begin{document}

\title{Generalizing Multi-Modal Learning with Causal Complete Cause Discovery}

%%%%%%%%%%%%%%%%%%%%%%%%%% Authors %%%%%%%%%%%%%%%%%%%%%%%%%%%%%%%%%
\author{Jingyao~Wang\orcidlink{0000-0003-1782-8704},
           Wenwen~Qiang\orcidlink{0000-0002-7985-5743},
           Jiahuan Zhou\orcidlink{0000-0002-3301-747X},
           Changwen~Zheng\orcidlink{0000-0002-2311-6757},
           Hui~Xiong\orcidlink{0000-0001-6016-6465},~\IEEEmembership{Fellow,~IEEE},
           Gang~Hua\orcidlink{0000-0001-9522-6157},~\IEEEmembership{Fellow,~IEEE}   
\IEEEcompsocitemizethanks{\IEEEcompsocthanksitem J. Wang, W. Qiang, and C. Zheng are with the National Key Laboratory of Space Integrated Information System, Institute of Software Chinese Academy of Sciences, Beijing, China. They are also with the University of Chinese Academy of Sciences, Beijing, China. E-mail: \{wangjingyao2023, qiangwenwen, changwen\}@iscas.ac.cn.
\IEEEcompsocthanksitem J. Zhou is with the Wangxuan Institute of Computer Technology, Peking University, Beijing, China. E-mail: jiahuanzhou@pku.edu.cn.
\IEEEcompsocthanksitem H. Xiong is with Thrust of Artificial Intelligence, The Hong Kong University of Science and Technology (Guangzhou), China. They are also with Department of Computer Science and Engineering, The Hong Kong University of Science and Technology, Hong Kong SAR, China. E-mail: xionghui@ust.hk.
\IEEEcompsocthanksitem G. Hua is with Amazon.com, Inc., Bellevue, WA, 98004, USA. E-mail: ganghua@gmail.com.
\IEEEcompsocthanksitem Corresponding authors: Wenwen Qiang and Jiahuan Zhou
}
%\thanks{An earlier version of this work was published in \cite{sun-etal-2021-inconsistency-matters}}
}
% \author{IEEE Publication Technology,~\IEEEmembership{Staff,~IEEE,}
%         % <-this % stops a space
% \thanks{This paper was produced by the IEEE Publication Technology Group. They are in Piscataway, NJ.}% <-this % stops a space
% \thanks{Manuscript received April 19, 2021; revised August 16, 2021.}}

% The paper headers
\markboth{Journal of \LaTeX\ Class Files,~Vol.~14, No.~8, August~2021}%
{Wang \MakeLowercase{\textit{et al.}}: Generalizing Multi-Modal Learning with Causal Complete Cause Discovery}

% \IEEEpubid{0000--0000/00\$00.00~\copyright~2021 IEEE}
% Remember, if you use this you must call \IEEEpubidadjcol in the second
% column for its text to clear the IEEEpubid mark.

\maketitle

\begin{abstract}
Multi-Modal Learning (MML) aims to learn effective representations across modalities for accurate prediction. Existing approaches typically emphasize modality consistency or specificity, but from a causal perspective, they risk producing representations that are insufficient or unnecessary. We argue that effective MML representations must be both causally sufficient and necessary.
To achieve this, we introduce Causal Complete Cause ($C^3$), which quantifies the probability that a representation satisfies sufficiency and necessity. Unlike prior works that rely on strong assumptions such as exogeneity and monotonicity, we relax these conditions to account for practical challenges in MML, including spurious correlations, modality conflicts, and causal sustenance under interventions. We first establish the definition and identifiability of $C^3$, supported by an instrumental variable that enables estimation without exogeneity or monotonicity.
We then propose $C^3$ risk as a measurement framework, operationalized through a twin network: (i) a real-world branch that employs the instrumental variable to extract causal factors with causal bundle constraints for sufficiency evaluation, and (ii) a hypothetical-world branch that generates counterfactuals via gradient-based adjustments and sustenance-preserving constraints for necessity evaluation. Theoretical analyses confirm the reliability and generalization of this design.
Finally, we develop $C^3$ Regularization, a plug-and-play method that minimizes $C^3$ risk to enforce causal completeness in learned representations. Extensive experiments across various benchmarks validate its effectiveness and robustness in practical MML settings.
\end{abstract}


%%%%%%%%%%%%%%%%%%%%%%%%%%%%%%%%%%%%%%%%%%%%%%%%%%%%%%%%%%%%%%%%

%%%%%%%%%%%%%%%%%%%%%%%%%%%%%%%%%%%%%%%%%%%%%%%%%%%%%%%%%%%%%%%%
\section{Introduction}
\label{sec:1}

\IEEEPARstart{T}{he} initial inspiration for artificial intelligence is to imitate human cognitive processes that rely on diverse and complementary sources of information \cite{mlsurvey1,mlsurvey2}, such as vision, language, and structured reasoning. Each modality contributes distinct information with its own statistical characteristics \cite{baltruvsaitis2018multimodal, wang2023amsa}.
A key feature of human cognition is the ability to integrate signals from different modalities to form a coherent understanding of the world \cite{mmlsurvey}. Multi-modal learning (MML) \cite{huang2021makes, ge2023improving} has therefore emerged as a promising paradigm to approximate this capability. It aims to learn good representations from multiple modalities that can achieve accurate decisions.

Under this context, a key question arises: what constitutes a ``good'' MML representation? Existing approaches typically define it from two main perspectives: modality consistency and modality specificity \cite{zhang2023generalization,ge2023improving,radford2021learning,fan2024improving,dong2024simmmdg}.
Modality consistency emphasizes capturing semantics that are shared across modalities and directly aligned with the target task. For example, in vision-language classification, both the image and its caption should consistently reflect the same object category (e.g., an image of a cat and the caption ``a cat sitting on the sofa'' should be mapped to the same semantic concept). Typical methods \cite{implicit2,xia2024achieving,abdollahzadeh2021revisit} project heterogeneous inputs into a shared embedding space, enforcing cross-modal agreement and redundancy. This ensures robustness when some modalities are missing or corrupted, but it may suppress subtle, modality-dependent signals.
Modality specificity, in contrast, focuses on retaining information unique to each modality, which may provide complementary cues unavailable from others. For instance, in medical diagnosis, X-ray images may reveal structural anomalies while textual reports capture nuanced clinical descriptions; preserving both is critical for accurate decision-making. The methods in this line \cite{dong2024simmmdg,yang2022learning,frost2015domain,zhou2021specificity} often explicitly disentangle shared and private components, applying decomposition to maintain both. This enhances coverage of diverse signals, but may also introduce spurious patterns or amplify noise from irrelevant factors.
While these two perspectives are conceptually complementary, they are not sufficient on their own: consistency-centered methods may risk underfitting by discarding fine-grained details, whereas specificity-centered methods may risk overfitting by retaining noise. In other words, they remain largely grounded in statistical correlation rather than causal relevance: both modality consistency and specificity describe what features are preserved but not why those features matter for the prediction. This gap raises a deeper question: how can we ensure that an MML representation truly captures the causal factors underlying the task?

\begin{figure*}
    \centering
    \includegraphics[width=\linewidth]{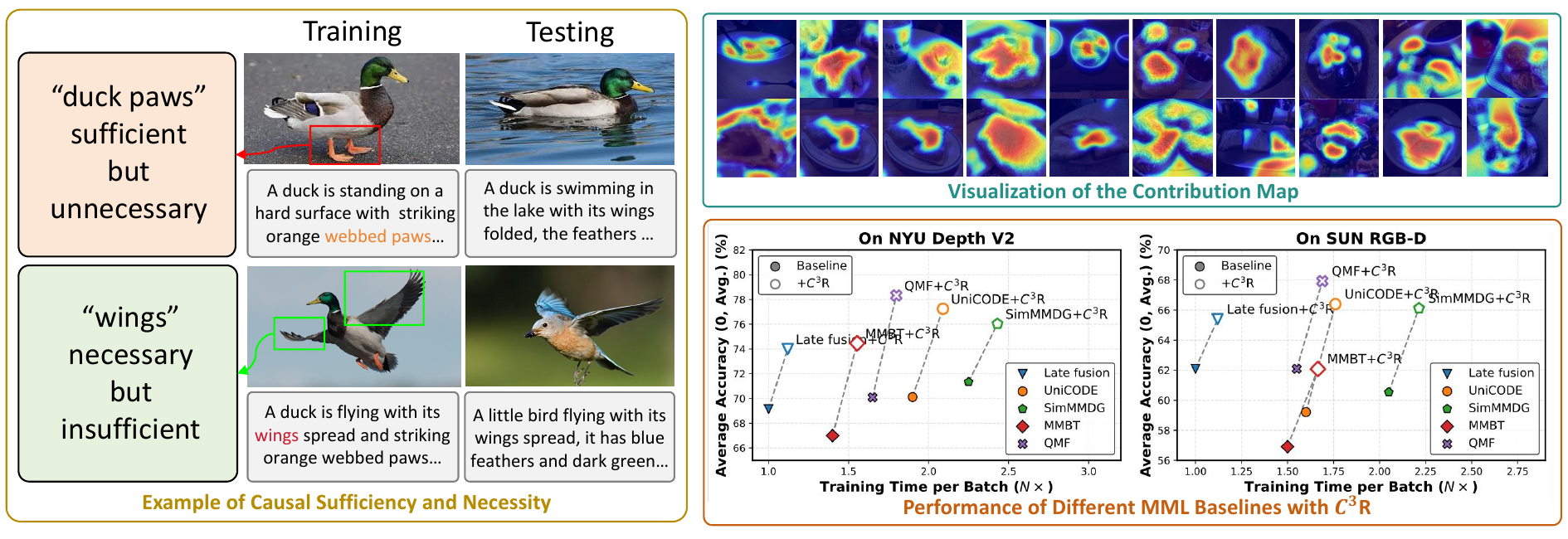}
    \caption{\textbf{Left:} Example of causal sufficiency and necessity in ``duck'' classification task (See \textbf{Section \ref{sec:3}} for more analyses). \textbf{Upper Right:} Visualization of the contribution maps, which highlights that truly useful regions occupy only a small portion of the image. \textbf{Lower Right:} The performance-efficiency trade-off, showing that by explicitly extracting and emphasizing these causal regions via $C^3$R, MML baselines achieve stable and consistent performance gains with only modest extra training cost. }
    \label{fig:example}
\end{figure*}

From a causal inference perspective \cite{ahuja2020invariant,koyama2020invariance}, we propose that a ``good'' MML representation can be more rigorously characterized through the notions of causal sufficiency and causal necessity \cite{pearl2009causality}. According to \cite{pearl2009causality}, causal sufficiency requires that the learned representation alone is sufficient to determine the correct prediction. Causal necessity, on the other hand, ensures that removing relevant components from the representation would alter the outcome, thereby ruling out reliance on irrelevant or spurious factors. 
These two conditions jointly guarantee that the representation captures the true causal factors of the task rather than merely correlated patterns. 
\textbf{Figure \ref{fig:example}} provides an example.
If an MML model emphasizes only causal sufficiency, it may risk discarding critical modality-specific semantics, thereby weakening its generalization ability. Conversely, if it prioritizes only causal necessity, it may rely on background cues or other spurious factors, leading to reduced discriminability and incorrect decisions.
Correspondingly, the aforementioned two types of MML methods often fail to satisfy both conditions simultaneously. For instance, models emphasizing modality consistency may enforce cross-modal alignment but risk discarding subtle modality-specific cues that are causally relevant, thereby violating sufficiency. Conversely, approaches that highlight modality specificity may preserve diverse signals, but without causal constraints, they may also encode irrelevant or spurious variations, undermining necessity. As a result, existing MML representations may often be causally incomplete: they either lack the information required for robust generalization or rely on features that are unnecessary for correct prediction.
The experiments in \textbf{Section \ref{sec:7}} further prove this (\textbf{Figure \ref{fig:ex_app_3}} and \textbf{Table \ref{tab:ex_1}}): (i) representations learned by existing methods exhibit substantially lower alignment with sufficient and necessary causes compared to our approach; (ii) when these methods are retrofitted with causal constraints, their performance improves markedly. The analyses in \textbf{Section \ref{sec:4}} also underscore the critical role of causal sufficiency and necessity.
This motivates a criterion: a good MML representation should be both causally sufficient and necessary, i.e., causally complete. Such representations not only integrate heterogeneous modalities in a statistically consistent manner but also isolate and preserve the underlying causal factors essential for generalizable performance across diverse conditions.

Noticeably, enforcing causal sufficiency and necessity in practical MML applications remains highly challenging. Existing discussions \cite{yang2024invariant,pearl2009causality} often rely on strong assumptions such as exogeneity and monotonicity (\textbf{Definition \ref{def:exogeneity}} and \textbf{Definition \ref{def:monotonicity}} in \textbf{Subsection \ref{sec:4.2}}). Exogeneity assumes that external interventions have negligible impacts on the conditional distribution of the label when the causal representation variable is exogenous, while monotonicity presumes a consistent, unidirectional effect of the representation on the label.
However, in real-world MML scenarios, these assumptions are frequently violated. The inseparability of multi-modal semantics often induces spurious correlations across modalities (\textbf{Figure \ref{fig:scm}}), while cross-modal conflicts and high-dimensional nonlinear interactions \cite{huang2021learning,wang2023hacking} break the monotonicity assumption. As a result, the classical conditions underlying causal sufficiency and necessity become difficult to uphold in practice.
To address this, we argue that it is essential to move beyond rigid causal assumptions and instead consider causal bundles with maintenance: ensuring that certain causal mechanisms or dependency structures remain valid and stable under interventions or distributional shifts, without collapsing. This perspective aligns naturally with MML, where heterogeneous and potentially conflicting modalities must be integrated into representations that are not only causally meaningful but also resilient to perturbations in the data-generating process.

To this end, we move beyond the rigid assumptions of exogeneity and monotonicity and instead investigate causal sufficiency and necessity in MML to ensure the quality of learned representations. We define causal complete causes ($C^3$) \cite{pearl2009causality}, which quantify the probability that a representation is causally complete by estimating the likelihood of label change under interventions, considering both sufficiency and necessity. We further analyze the causal identifiability of $C^3$, enabling its estimation from observable data. To relax the reliance on strong assumptions, we introduce an instrumental variable that separates genuine causal effects from spurious correlations.
Building on this, we propose to measure $C^3$ with a twin network, where the resulting $C^3$ risk quantifies causal completeness: a lower risk implies higher confidence that the representation is both sufficient and necessary. The key challenges lie in (i) eliminating spurious correlations when evaluating sufficiency, and (ii) generating reliable counterfactuals for the evaluation of necessity. To address these, the twin network is designed with two complementary branches. The real-world branch employs the instrumental variable to extract causal factors and imposes a causal bundle constraint via intra-bundle dependency consistency to ensure that dependencies among modalities are preserved in a stable manner. The hypothetical-world branch generates counterfactual representations via gradient-based adjustments under a minimal-change principle, and enforces a sustenance-preserving constraint that keeps the counterfactuals within feasible distributions. 

The main contributions are as follows: (i) We explore and propose a theoretical framework of causal sufficiency and necessity for MML, called causal complete cause ($C^3$). It introduces the definition, causal identifiability, measurement, and estimation of $C^3$, ensuring robust and accurate prediction in practical MML systems.
(ii) We establish the theoretical guarantees of $C^3$, proving the reliability of counterfactual modeling, the sustenance property of causal bundles, and generalization guarantees.
(iii) We propose $C^3$R, a plug-and-play method based on $C^3$ risk, which can be integrated into any MML model to learn causally complete representations.
(iv) We conduct extensive experiments across diverse domains and settings, demonstrating the effectiveness, robustness, and general applicability of $C^3$R in realistic MML scenarios.

This manuscript is an extension of our previous conference paper \cite{wang2024towards}.
In this study, we have made extensive extensions, including:
(i) exploration of causal sufficiency and necessity in practical MML systems, introducing causal bundles with maintenance to ensure stability under interventions and distributional shifts;
(ii) methodological improvement with causal bundle and sustenance-preserving constraints for robust causal representation learning (\textbf{Subsection \ref{sec:4.3}} and \textbf{Section \ref{sec:6}});
(iii) theoretical analysis to clarify the advantages and reliability of our method (\textbf{Subsections \ref{sec:theoretical_twin}-\ref{sec:theoretical_guarantee}});
(iv) extensive experiments beyond i.i.d. MML settings, validating the robustness and practicality of $C^3$R in realistic MML scenarios (\textbf{Section \ref{sec:7}}). The proposed methodology is supported by theoretical and empirical guarantees for practical applications.

%%%%%%%%%%%%%%%%%%%%%%%%%%%%%%%%%%%%%%%%%%%%%%%%%%%%%%%%%%%%%%%%

%%%%%%%%%%%%%%%%%%%%%%%%%%%%%%%%%%%%%%%%%%%%%%%%%%%%%%%%%%%%%%%%
\section{Related Work}
\label{sec:2}

\subsection{Multi-Modal Learning}
Multi-modal learning (MML) \cite{mmlsurvey} aims to leverage complementary information from multiple modalities to learn more effective representations, thereby improving predictive accuracy. Each modality corresponds to a distinct information source, perspective, or feature subset, and integrating them enhances generalization and robustness.
Recent advances in MML can be broadly divided into two directions \cite{zhou2024probing,kumar2011co,xu2015co}: methods emphasizing modality consistency and those that additionally preserve modality specificity. The first category aligns heterogeneous modalities into a shared representation space by enforcing consistency across them. Some approaches tokenize multimodal inputs into unified sequences and apply Transformer-based architectures for joint learning \cite{liang2024survey,wang2022ofa}, as summarized in \cite{mmlsurvey, wang2023amsa, fan2024improving}. Other models, such as CLIP \cite{radford2021learning} and ALIGN \cite{jia2021scaling}, use modality-specific encoders and adopt contrastive learning to align their representations, capturing cross-modal semantic similarities.
The second category extends this framework by explicitly modeling modality-specific information. These methods decompose representations into shared and modality-specific components, learned separately to preserve both common semantics and distinctive characteristics of each modality \cite{jiang2023understanding, dong2024simmmdg, wang2023multi}.
However, these approaches still face limitations. Many learned representations are either causally insufficient (missing critical information for accurate prediction) or causally unnecessary (capturing spurious or irrelevant factors). Moreover, they often rely on strong assumptions, such as perfect semantic alignment across modalities \cite{implicit1,wang2023amsa,explicitly1} or access to ideal, noise-free data \cite{ge2023improving,zhang2023generalization}, which rarely hold in real-world multimodal scenarios. While the notions of causal sufficiency and necessity were formally introduced in \cite{pearl2009causality}, they have not been thoroughly investigated in the context of MML, particularly under practical conditions.
To address these challenges, we propose a novel causal framework for MML that jointly enforces causal completeness and explicitly models the actual causes driving prediction outcomes. Unlike prior works, our approach does not rely on strong assumptions about modality alignment or data ideality, thereby enabling robust and interpretable representation learning across diverse environments.

\subsection{Causal Inference}
Causal inference \cite{pearl2009causality} aims to uncover the underlying cause-and-effect relationships from data, going beyond statistical associations to support robust decision-making. Unlike conventional correlational analysis, causal inference seeks to answer interventional and counterfactual queries such as ``What would happen if we did $X$ instead of $Y$?'', which are crucial in fields like healthcare \cite{brunello2016causal}, economics \cite{heckman2000causal}, etc. To achieve this, causal inference typically relies on structural assumptions and data generation models \cite{wang2021desiderata,brehmer2022weakly}. 
In machine learning, recent advances \cite{hu2022causal,wang2024towardstask,kim2024causal} have introduced causal discovery algorithms to learn latent causal graphs from data, as well as causal representation learning methods such as Invariant Risk Minimization (IRM) \cite{arjovsky2019invariant}, counterfactual data modeling \cite{wang2024towards,pitis2022mocoda}, and meta-learned interventions \cite{binz2024meta,wang2023hacking}. They aim to mitigate spurious correlations and improve generalization under distribution shifts. 
However, most of these methods focus on the representational accuracy for a specific task, while overlooking the causal sufficiency and necessity of the learned representations. As a result, such models may perform poorly on new tasks or in real-world systems \cite{xu2023multi,li2024multi}. For example, practical MML systems often suffer from inherent modality-specific biases and entanglement between different modalities.
Inspired by causal theory, our work explicitly explores the causal sufficiency and necessity concepts for MML in practical systems. We aim to extract and learn the actual causes to guide the learning of causally-grounded, robust, and interpretable representations across modalities, thus enabling more reliable reasoning in complex real-world systems.

\section{Problem Analysis}
\label{sec:3}

\subsection{Problem Settings}

Let $\mathcal{X}$, $\mathcal{Y}$, and $\mathcal{Z}$ denote the input space, label space, and latent space, respectively. Consider a MML task with data $(x, y) \in \mathcal{X} \times \mathcal{Y}$, where $x \in \mathcal{X}$ is a sample and $y \in \mathcal{Y}$ is its label. All samples are drawn from the joint distribution $P_{XY}$. The training dataset is defined as $\mathcal{D}_{tr} = \{(x_i, y_i)\}_{i=1}^N$, and the test dataset as $\mathcal{D}_{te}$. Each sample $x_i = \{x^{(1)}_i, \dots, x^{(K)}_i\}$ consists of $K$ modalities, where each modality may correspond to a distinct modality, domain, feature space, resolution, or semantic abstraction.
The objective of MML is to learn a robust model $f_{\theta} = \mathcal{W} \circ g$ that generalizes well to unseen test data $\mathcal{D}_{te}$. Here, $g: \mathcal{X} \rightarrow \mathcal{Z}$ is the feature extractor and $\mathcal{W}: \mathcal{Z} \rightarrow \mathcal{Y}$ is the classifier. 
Formally, the objective can be written as minimizing the expected risk:
\begin{equation}
    \min_{\theta} \; \mathbb{E}_{(x,y)\sim P_{XY}} \; \ell\big(f_\theta(x), y\big),
\end{equation}
which in practice is approximated by empirical risk minimization on $\mathcal{D}_{tr}$:
\begin{equation}
    \min_{\theta} \; \frac{1}{N} \sum_{i=1}^N \ell\big(f_\theta(x_i), y_i\big),
\end{equation}
where $\ell(\cdot,\cdot)$ denotes the task-specific loss (e.g., cross-entropy).

From the perspective of data generation \cite{suter2019robustly,hu2022improving}, each sample is generated from a set of underlying factors, such as color, shape, or resolution. In MML, these generating factors may be distributed across different modalities, each capturing partial and potentially complementary information. From a causal perspective \cite{pearl2009causality}, the generating factors can be divided into causal factors $\text{F}_c$, which are task-relevant and support accurate predictions, and non-causal factors $\text{F}_s$, which are task-irrelevant and may introduce spurious correlations. Accordingly, the goal of $f_\theta$ is to learn representations that aggregate all causal factors $\text{F}_c$ across modalities while excluding the non-causal ones $\text{F}_s$. Formally, the desired latent representation $Z=g(x)$ should satisfy $Z \supseteq \text{F}_c$ and $Z \not\supseteq \text{F}_s$.

\subsection{Example of Causal Sufficiency and Necessity} 
In this subsection, we provide an example of causal Sufficiency and necessity. More examples and numerical analysis are provided in \textbf{Appendix D-B}.
As shown in \textbf{Figure \ref{fig:example}}, assume the goal of this MML task is to classify the ``duck'', the analysis is conducted under specific task and data conditions. Each modality corresponds to a specific modality. The training data of this task contains three modalities, i.e., image, text, and audio, and all the modalities have the feature ``duck paws''. 
The models that emphasize consistency may learn to associate ``duck paws'' with the label ``duck''. While this works when ``duck paws'' are present (\textbf{upper left in Figure \ref{fig:example}}), the model may fail in another ``duck'' scenario where such features are absent, e.g., ``duck swims on the lake'' (\textbf{upper right in Figure \ref{fig:example}}). This indicates that the learned representation reflects sufficient but unnecessary causes: the label can be predicted from the representation, but the representation does not generalize across all scenarios.
Conversely, a model may capture \textit{necessary but insufficient} causes, such as the feature ``wings''. Take the \textbf{Line 2 of Figure \ref{fig:example}} as an example, every duck has wings, yet wings also appear in other classes (e.g., ``bird'' in the \textbf{lower right of Figure \ref{fig:example}}), leading to ambiguity and misclassification.
A feature like the ``flat duck bill'' may serve as a \textit{sufficient and necessary} cause in this example, since its presence reliably indicates ``duck'', and every ``duck'' instance contains it. In summary, sufficient and necessary causes ensure that learned representations not only contain features predictive of the target label but also features essential to the label itself. Therefore, a good representation should satisfy both causal sufficiency and necessity, i.e., be causally complete, to support accurate and robust predictions. This is the central goal we pursue in this study.

\begin{figure}[t]
    \centering
    \subfloat[]{\includegraphics[width=0.46\linewidth]{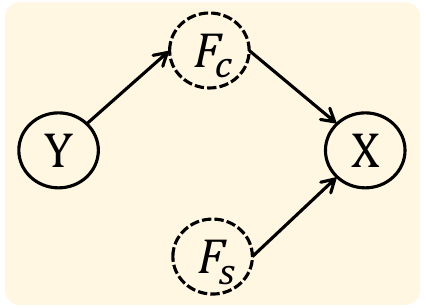}
        \label{fig:scm_1}}
    \hfill
    \subfloat[]{\includegraphics[width=0.46\linewidth]{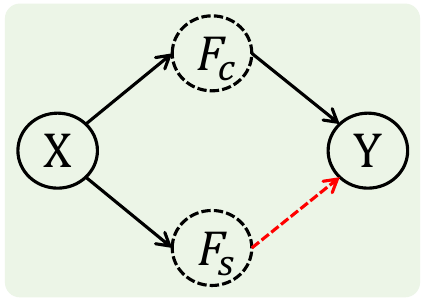}
        \label{fig:scm_2}}
    \caption{Structural Causal Model (SCM) for MML. (a) shows the SCM conducted via the causal generating mechanism, and (b) shows the SCM for the learning process. The solid and dashed circles denote observable and unobservable variables, respectively. The black arrows represent true correlations, and red dashed arrows represent spurious correlations.}
    \label{fig:scm}
\end{figure}

\subsection{Causal Analysis}
In this subsection, we construct structural causal models (SCMs) to perform causal analyses for MML. The purpose is to formalize how multi-modal data are produced, how labels are linked to underlying generating processes, and why models may fail when relying on incomplete or irrelevant information. This causal perspective serves as the basis for defining sufficiency and necessity in MML representations.

We begin by considering the data-generating process, illustrated in \textbf{Figure \ref{fig:scm_1}}. Here, $\text{Y}$ denotes the task label and $\text{X}$ the observed multi-modal data. The generation of $\text{X}$ is influenced by two sets of underlying factors: task-relevant generating factors $\text{F}_c$, which are causally linked to the label $\text{Y}$; and task-irrelevant generating factors $\text{F}_s$, which arise from external conditions such as environmental variations or sensor noise. For example, in an MML classification task of identifying cats versus dogs, task-relevant factors $\text{F}_c$ may include features such as ear shape, body size, or vocalization patterns, which directly determine the label. Task-irrelevant factors $\text{F}_s$ may include background color, lighting conditions, camera resolution, or viewpoint differences, which do not determine the label but still affect the observed modalities. Formally, the label determines the causal factors ($\text{Y} \rightarrow \text{F}_c$), while the irrelevant factors $\text{F}_s$ are independent of $\text{Y}$. Both sets of factors jointly generate the multi-modal observations, giving rise to the causal structure $\text{F}_c \rightarrow \text{X}$ and $\text{F}_s \rightarrow \text{X}$.
Thus, we obtain \textbf{Figure \ref{fig:scm_1}}.

Based on this mechanism, we further model the learning process of MML, shown in \textbf{Figure \ref{fig:scm_2}}.
It can be viewed as the inverse process of the causal generating mechanism.
In principle, an MML model is expected to learn representations that capture only the task-relevant causal factors $\text{F}_c$, which are both sufficient and necessary for predicting $\text{Y}$. At the same time, the representation should remain invariant to variations in the task-irrelevant factors $\text{F}_s$, such as environmental noise, viewpoint changes, or background clutter. Such an ideal disentanglement ensures that the prediction depends solely on information that is causally linked to the label. However, in practice, the learned representation often entangles $\text{F}_{c}$ with $\text{F}_{s}$ \cite{dong2024simmmdg,li2023decoupled}, causing the model to rely partly on non-causal factors. This coupling introduces spurious associations between $\text{F}_{s}$ and $\text{Y}$, which can be viewed as an additional path $\text{F}_{s} \rightarrow \text{Y}$ in \textbf{Figure \ref{fig:scm_2}}.

The existence of spurious correlations can lead to unreliable predictions in MML. In particular, the learned representations may fall into four categories: (i) sufficient and necessary: capturing the complete set of causal factors $\text{F}_c$; (ii) necessary but insufficient: capturing only a subset of $\text{F}_c$; (iii) sufficient but unnecessary: capturing all of $\text{F}_c$ together with non-causal factors $\text{F}_s$; (iv) insufficient and unnecessary: capturing only $\text{F}_s$. 
Further analyses are provided in \textbf{Appendix D}. To achieve accurate and robust MML, our goal is to develop a methodology that enforces the learning of representations containing only the causally sufficient and necessary information.

\section{Causal Complete Cause Discovery}
\label{sec:4}

To evaluate whether the learned representations in MML are both causally sufficient and necessary, we develop a systematic framework for Causal Complete Cause ($C^3$) Discovery. We begin by formalizing the concepts of causal sufficiency and necessity in the context of MML and provide a rigorous definition of $C^3$ (\textbf{Subsection \ref{sec:4.1}}). We then analyze the identifiability of $C^3$, which establishes how $C^3$ can be quantified from observable data, even under challenging conditions such as non-monotonicity and non-exogeneity (\textbf{Subsection \ref{sec:4.2}}). Building on these results, we introduce the measurement of $C^3$, termed $C^3$ risk, which captures the probability that a learned representation is causally complete (\textbf{Subsection \ref{sec:4.3}}). To further validate and strengthen this framework, we conduct a series of theoretical analyses: first, examining the reliability of the proposed twin network for $C^3$ estimation (\textbf{Subsection \ref{sec:theoretical_twin}}); second, proving the sustenance property of $C^3$ risk, which guarantees stability of causal mechanisms under interventions or distributional shifts (\textbf{Subsection \ref{sec:theoretical_causal}}); and finally, establishing the performance guarantees of $C^3$ risk to ensure robustness in practice (\textbf{Subsection \ref{sec:theoretical_guarantee}}).

\subsection{Definition of Causal Complete Cause}
\label{sec:4.1}
To learn representations of the causal factors $\text{F}_{c}$ in MML that satisfy both causal sufficiency and necessity, we introduce the probability of Causal Complete Cause ($C^3$) following \cite{pearl2009causality}:

\begin{definition}[Probability of Causal Complete Cause ($C^3$)]\label{def:C3} 
    Let $\text{X}$ and $\text{Y}$ denote the multi-modal data and corresponding label variables, and let $\text{Z}$ denote the learned representation. Consider two realizations of $\text{Z}$: (i) $c$, which yields the correct label prediction $\text{Y}=y$; (ii) $\bar{c} \neq c$, which yields an incorrect prediction $\text{Y}\neq y$. The probability that $\text{Z}$ serves as the causal complete cause of $\text{Y}$ is defined as:
\begin{equation}\label{eq:c3}
\begin{split}
    C^3(\text{Z}) :=&\scalebox{0.85}{$\underbrace{P(\text{Y}_{do(\text{Z}=c)}=y\mid \text{Z} = \bar{c}, \text{Y}\not=y)}_{\text{Sufficiency}} P( \text{Z}= \bar{c}, \text{Y}\not=y)$} \\
    &\scalebox{0.85}{$+\underbrace{P(\text{Y}_{do(\text{Z}=\bar{c})}\not=y\mid \text{Z} = c, \text{Y}=y)}_{\text{Necessity}} P( \text{Z} = c, \text{Y}=y)$},
\end{split}
\end{equation}
    where $P(\text{Y}_{do(\text{Z}=c)}=y\mid \text{Z} = \bar{c}, \text{Y}\not=y)$ denotes the probability of $\text{Y}=y$ when force $\text{Z}$ to be $c$ via do-operator $do(\text{Z}=c)$, when giving observations $\text{Z} = \bar{c}$ and $\text{Y}\not=y$ with probability $P( \text{Z}= \bar{c}, \text{Y}\not=y)$. Similarly, the second term corresponds to the case where the observations are $\text{Z} = c$ and $\text{Y}=y$, the probability of $\text{Y}$ becomes incorrect when forcing $\text{Z}=\bar{c}$. 
\end{definition}
\textbf{Definition \ref{def:C3}} indicates that a representation $\text{Z}$ with a high $C^3$ score has a high probability of being both causally sufficient and necessary for predicting $\text{Y}$. In other words, sufficiency ensures that the representation can produce the correct label on its own, while necessity guarantees that removing it changes the label outcome.
Under this framework, the learned representations may fall into four possible cases: they may be sufficient and necessary, necessary but insufficient, sufficient but unnecessary, or insufficient and unnecessary (\textbf{Appendix D-A} for detailed analyses).
Our objective is to constrain the $C^3$ score of the learned representation so that it retains only those features that are simultaneously sufficient and necessary, thereby achieving robust and accurate MML.

\subsection{Causal Identifiability Analyses}
\label{sec:4.2}

Since it is generally infeasible to obtain all samples from the multi-modal data distribution, directly computing the probability of $C^3$ remains highly challenging. This is particularly the case in real-world systems, where counterfactual data required in the definition of $C^3$ mainly are unavailable \cite{kusner2017counterfactual,morgan2015counterfactuals}. To enable estimation from observable MML data, we investigate the causal identifiability of $C^3$ in this section.

Identifiability refers to the ability to uniquely infer causal effects from observational data under certain assumptions \cite{pearl2009causality}. In the MML setting, it means that the causal factors within the learned representation $\text{Z}$ can be uniquely mapped to the label $\text{Y}$, given the sample $\text{X}$. To ensure reliable estimation, we impose identifiability constraints on the $C^3$ score of the representation $\text{Z}$.
In previous studies \cite{tian2002general,yang2024invariant}, identifying causal probabilities typically assumes that statistical data are derived under exogeneity and monotonicity conditions. Exogeneity refers to where the external intervention's impact on the conditional distribution $P(\text{Y}|\text{Z})$ is negligible when the variable \(\text{Z}\) is exogenous to \(\text{Y}\). 
This ensures the learned \text{Z} to recognize $\text{F}_c$ without being affected by $\text{F}_s$, defined as:
\begin{definition}[Exogeneity]\label{def:exogeneity} 
    Variable $\text{Z}$ is exogenous relative to variable $\text{Y}$ if and only if the $\text{Y}$ would potentially respond to conditions $c$ or $\bar{c}$ is independent of the actual value of $\text{Z}$. 
    The intervention probability is identified by conditional probability $P(\text{Y}_{do(\text{Z}=c)}=y) = P(\text{Y}=y|\text{Z}=c)$.
\end{definition}
Exogeneity assumes that when $\text{Z}$ is exogenous to $\text{Y}$, external interventions have negligible influence on the conditional distribution of $\text{Z}$ and $\text{Y}$. In other words, $\text{Z}$ is insulated from external noise, ensuring that its causal effect on $\text{Y}$ remains stable across modalities. Under this assumption, the learned representation $\text{Z}$ captures only task-relevant factors $\text{F}_c$, avoiding spurious correlations introduced by non-causal factors $\text{F}_s$.

Monotonicity requires that the effect of the representation $\text{Z}$ on the label $\text{Y}$ is consistent and unidirectional. 
That is, once $\text{Z}$ contributes to predicting $\text{Y}$, its influence cannot be reversed or contradicted by variations in other factors, defined as:
\begin{definition}[Monotonicity]\label{def:monotonicity} 
    Variable $Y$ is monotonic relative to $\text{Z}$ if and only if $\text{Y}_{do(\text{Z}=c)}=\bar{y} \wedge \text{Y}_{do(\text{Z}=c)}=y$ is false or $\text{Y}_{do(\text{Z}=\bar{c})}=y \wedge \text{Y}_{do(\text{Z}=c)}=\bar{y}$ is false, where $\bar{y}\not=y$. For probabilistic formulations, $P(Y_{do(\text{Z}=c)}=y, Y_{do(\text{Z}=\bar{c})}\not=y)=0$ or $P(Y_{do(\text{Z}=c)}\not=y, Y_{do(\text{Z}=\bar{c})}=y)=0$.
\end{definition}
Monotonicity (\textbf{Definition \ref{def:monotonicity}}) requires that the effect of the representation $\text{Z}$ on the label $\text{Y}$ is consistent and unidirectional. Specifically, if $\text{Z}$ increases (or decreases) along some dimension, $\text{Y}$ correspondingly and consistently increases (or decreases). This constraint helps the model to capture the causal effect of $\text{Z}$ on $\text{Y}$ more reliably: even when different modalities depict $\text{Z}$ with slight variations, the overall causal direction remains stable. It simplifies the causal structure and is a common assumption for complex scenarios.

In practical MML scenarios, however, exogeneity and monotonicity are often violated. Causal and non-causal semantics become entangled, inducing spurious correlations (\textbf{Figure \ref{fig:scm}}), while cross-modal conflicts and nonlinear interactions break monotonicity, making previous identifiability conditions infeasible.
Concretely, enforcing these assumptions during training can distort learning. The causal factors $F_c$ are rarely shielded from external interventions, and correlations between $F_s$ and $Y$ violate exogeneity, causing the model to fit spurious patterns. When monotonicity fails, e.g., some modalities exhibit nonlinear or time-varying relations between $\text{Z}$ and $Y$, causal effects are misestimated. The real-world feedback loops aggravate this: changes in $Y$ can in turn affect $F_c$ or other variables (e.g., user behavior shaping recommendations), so one-way causal constraints ignore dynamic dependencies and bias the learned structure.
From a performance standpoint, rigidly imposing these assumptions harms generalization. The models trained under them can fail when the assumptions do not hold, misestimate the contribution of $F_c$ to $Y$, and incur higher risk.
To overcome these issues, we relax exogeneity and monotonicity and study the identifiability of $C^3$, enabling the reliable computation of the $C^3$ score from observable data.

Inspired by \cite{caner2004instrumental}, the central idea is to introduce an instrumental variable $V$ to estimate the piecewise effects of conditional distributions in the definition of $C^3$. The variable $V$ is designed to be independent of the non-causal factors ($V \perp\!\!\!\perp \text{F}_s$) while exerting a controllable influence on the causal factors ($V \to \text{F}_c \to \text{Y}$). This construction allows \$V\$ to filter out the spurious influence of $\text{F}_s$ while preserving the variation in $\text{F}_c$ that is relevant to predicting $\text{Y}$. Then, we have:
\begin{theorem}[Causal Identifiability under Non-Monotonicity and Non-Exogeneity]
\label{theorem:identifiability_2}
    Let $f_\theta$ be an MML model that learns the causal effect $\text{Z} \to \text{Y}$, where the representation is decomposed as $\text{Z} = \Xi_c \text{F}_c + \Xi_s \text{F}_s$, with $\Xi_{(\cdot)}$ denoting weight matrices. By introducing an instrumental variable $V$ that satisfies $P(\text{Y}\mid \text{Z},V)\approx P(\text{Y}\mid \text{Z})$, the probability of $C^3$ can be identified as: 
\begin{equation}\label{eq:c3_non_assumptions}
\begin{split}
    C^3(\text{Z}) & = \int_v \big[P(\text{Y}=y \mid \text{Z} = c, V = v) \\
    & - P(\text{Y}=y \mid \text{Z} = \bar{c}, V = v)\big] P(V = v) \, \text{d}v.
\end{split}
\end{equation}
\end{theorem}
\textbf{Theorem \ref{theorem:identifiability_2}} shows that by leveraging the instrumental variable $V$, $C^3$ can be identified without relying on exogeneity or monotonicity assumptions. In this formulation, $V$ isolates the effect of causal factors and enables the integration over conditional distributions, making $C^3$ estimable. The proofs of the above theorems are provided in \textbf{Appendix A}, respectively. 
According to this theorem, the practical estimation of \( C^3 \) hinges on how the sufficiency and necessity terms are constrained under $V$. These issues are addressed in the next subsection, i.e., measurement of $C^3$.

\subsection{Measurement of Causal Complete Cause: $C^3$ Risk}
\label{sec:4.3}

Based on \textbf{Definition \ref{def:C3}} and \textbf{Theorem \ref{theorem:identifiability_2}}, we propose the measurement of $C^3$ in MML, i.e., $C^3$ risk. It estimates the causal completeness of the representation distribution $P(\text{Z}| \text{X}=x)$ drawn from the multi-modal data distribution $P_{XY}$. A higher $C^3$ risk indicates that the learned representation contains less causally sufficient and necessary information. To support this, we first construct an instrumental variable $V$ following \textbf{Theorem \ref{theorem:identifiability_2}}, which enforces representations $\text{Z}$ to capture only causal factors $\text{F}_c$ while filtering out spurious components $\text{F}_s$, thereby ensuring identifiability (\textbf{Theorem \ref{theorem:variable_Z}}).
Building on this, we further design a twin network to operationalize the $C^3$ risk (\textbf{Theorem \ref{theorem:c3r}}). It consists of two complementary branches: (i) the real-world branch, which employs the instrumental variable to extract causal representations and enforces a causal bundle constraint through intra-bundle dependency consistency, ensuring stable preservation of inter-modal causal relationships; and (ii) the hypothetical-world branch, which generates counterfactual representations via gradient-based adjustments under a minimal-change principle, further regularized by a sustenance-preserving constraint to guarantee that counterfactuals remain within feasible distributions and retain valid causal dependencies. Together, these design choices allow the $C^3$ risk to jointly evaluate sufficiency and necessity in MML representations, while maintaining robustness to interventions and distributional shifts.

Firstly, as shown in \textbf{Section \ref{sec:3}}, we establish the model $f_{\theta} = \mathcal{W} \circ g$ by combining a feature extractor $g$ and a linear classifier $\mathcal{W}: \mathbb{R}^d \rightarrow \mathcal{Y}$. The overall representation is given by $\text{Z}=g(\text{X})$, where $\text{Z} = \Xi_c \text{F}_c + \Xi_s \text{F}s$, and the label is obtained as $\text{Y} = {\rm sign} (\mathcal{W}^{\top} g(\text{X}))$. To infer the causal factors $\text{F}{c}$ from observable data $x \sim \mathcal{X}$, we introduce an instrumental variable (IV) $V$. The key idea is to constrain $\text{Z}$ such that it primarily contains $\text{F}_c$ for decision-making, while satisfying the identifiability conditions in \textbf{Theorem \ref{theorem:identifiability_2}}. We propose:
\begin{theorem}[Instrumental Variable \(V\) in MML]
\label{theorem:variable_Z}
For input $X \in \mathbb{R}^{K \times d}$, representing $K$ modalities each with feature dimension $d$, an instrumental variable $V$ is introduced to extract causal factors $\text{F}_c$ while suppressing non-causal factors $\text{F}_s$. $V$ is constructed from $X$ using a self-attention mechanism:
\begin{equation}\label{eq:z}
\begin{split}
    V = \sum_{j=1}^K \frac{\exp(s_{ij})}{\sum_{k=1}^K \exp(s_{ik})} X_j W_V,\\
    \text{where}\quad s_{ij} = \frac{q_i^\top k_j}{\sqrt{d}} - \alpha \|q_i - k_j\|^2.
\end{split}
\end{equation}
where \( q_i = X_i W_Q \) and \( k_j = X_j W_K \) are the query and key of \( i \)-th and \( j \)-th modalities' features, \( W_Q, W_K, W_V \in \mathbb{R}^{d \times d} \) are linear projection matrices, mapping query, key and value respectively. Then, $V$ satisfies (i) $P(\text{Z} \mid V) \neq P(\text{Z})$; (ii) $P(\text{F}_s \mid V) = P(\text{F}_s)$; and (iii) $P(\text{Y} \mid \text{Z}, V) = P(\text{Y} \mid \text{F}_c)$.
\end{theorem}
\textbf{\emph{Proof Sketch.}} Following the paradigm of \cite{hartford2017deep}, in the high-dimensional multi-modal latent space, the reliability of our constructed $V$ is grounded in its adherence to three essential properties of a valid instrumental variable: 
(i) Relevance ($V \not\perp \text{F}_c$): $V$ is generated by aggregating cross-modal consensus features that are informative for predicting $\text{Y}$. Since the causal factor $\text{F}_c$ represents the shared semantic core across modalities, optimizing the prediction loss $\mathcal{L}$ naturally encourages the attention scores $s_{ij}$ to focus on $\text{F}_c$. This gradient-driven alignment strengthens the dependence between $V$ and the representation $\text{Z}$ (i.e., $P(\text{Z}|V) \neq P(\text{Z})$), guiding the learning process toward true causal factors. 
(ii) Independence ($V \perp \text{F}_s$): To address multi-modal misalignment, the distance-based penalty term $-\alpha\|q_i - k_j\|^2$ acts as an information bottleneck. By penalizing inconsistent feature pairs $(i, j)$ that exhibit idiosyncratic, modality-specific variations, it significantly reduces their impact on the attention weights. This mechanism suppresses non-causal fluctuations, effectively decoupling $V$ from the spurious factors $\text{F}_s$ and ensuring conditional independence. 
(iii) Exclusion ($\text{Y} \perp V \mid \text{F}_c$): Because $V$ is isolated from the spurious factors $\text{F}_s$ during its construction via the aforementioned distance penalty, it reduces confounding information. Consequently, any influence of $V$ on the final outcome $\text{Y}$ is mediated by the causal representation $\text{F}_c$. 
Thus, this design ensures that $V$ satisfies three essential properties: Relevance ($V$ influences $\text{F}_c$), Independence ($V$ is conditionally independent of $\text{F}_s$), and Exclusion ($V$ affects $\text{Y}$ only through $\text{F}_c$). The detailed proofs are provided in \textbf{Appendix A-B}.

\textbf{Theorem \ref{theorem:variable_Z}} demonstrates that the latent instrumental variable $V$ can be effectively approximated through a parameterized cross-modal self-attention mechanism. By strengthening the dependence between $V$ and $\text{Z}$, the representation is guided toward causal factors $\text{F}_c$ while suppressing non-causal components $\text{F}_s$. To address multi-modal misalignment, the distance term $\|q_i - k_j\|^2$ with weight $\alpha$ penalizes inconsistent modalities, reducing their impact on the attention weights.

\begin{figure}
    \centering
    \includegraphics[width=\linewidth]{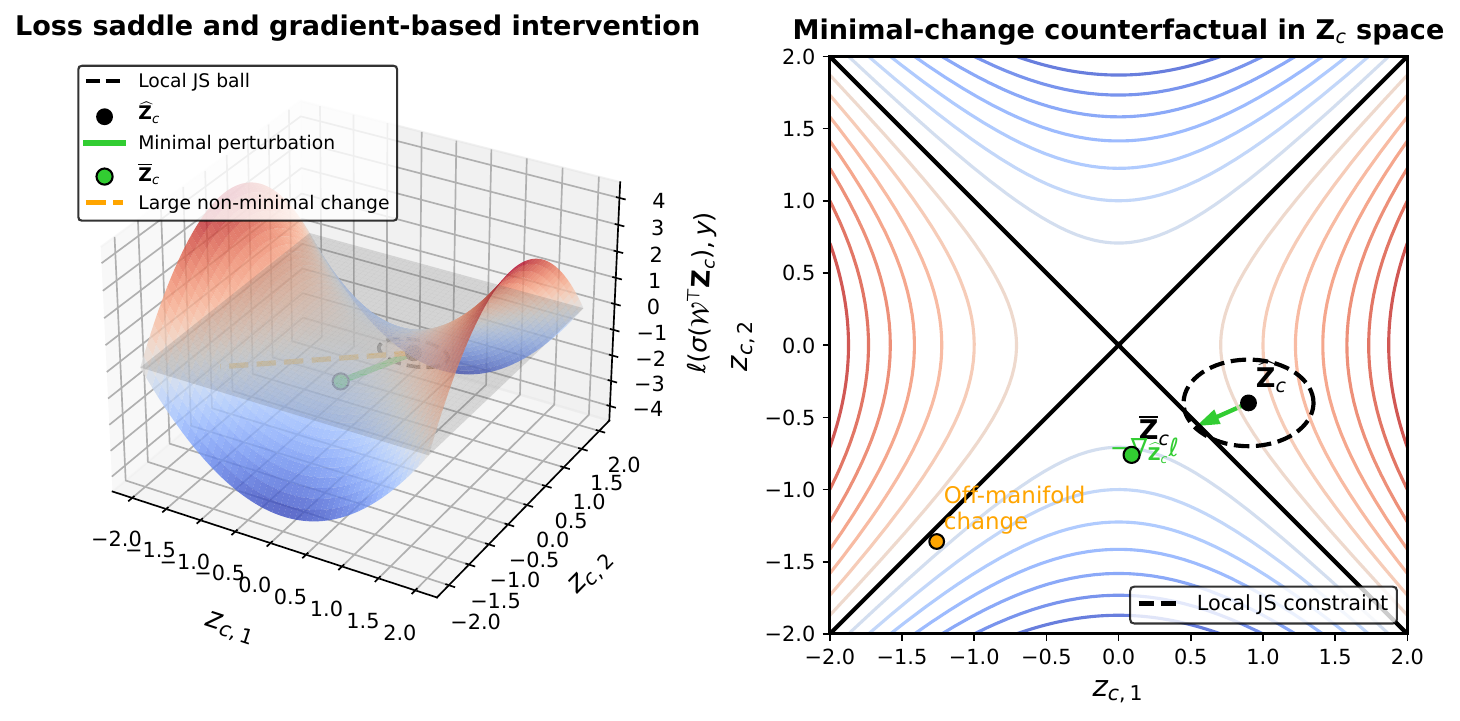}
    \caption{Illustration of gradient-based counterfactual modeling.
\textbf{Left}: a loss saddle $\ell(\sigma(\mathcal{W}^\top \mathbf{Z}_c), y)$ over the representation space. \textbf{Right}: 2D contour view of the same landscape. The gray plane is the decision boundary. The green segment shows a small-step update staying inside a local JS ball (dashed ellipse). The orange dashed trajectory is a non-minimal perturbation that corresponds to an off-manifold change.}
    \label{fig:minimal}
    \vspace{-0.1in}
\end{figure}

Next, based on these results, we define the measurement of $C^3$, i.e., $C^3$ risk. 
We list the definitions of all notations in Table VI.
We first use the instrumental variable $V$ to constrain $f_\theta$, separating causal factors $\text{F}_c$ from spurious ones $\text{F}_s$ and ensuring identifiability (\textbf{Theorem \ref{theorem:variable_Z}}). This yields a representation $\text{Z}_c$ that mainly contains $\text{F}_c$. We then define sufficiency risk (cases where $\text{Z}=c$ but $\text{Y}\neq y$) and necessity risk (cases where $\text{Z}=\bar{c}$ but $\text{Y}=y$), and combine them to obtain the $C^3$ risk according to \textbf{Definition \ref{def:C3}} and Eq.~\ref{eq:c3_non_assumptions}.
The key challenges are that (i) counterfactual representations $\overline{\text{Z}}_c$ are unobservable \cite{kusner2017counterfactual,morgan2015counterfactuals}, and (ii) causal preemption and redundancy frequently occur across modalities \cite{pearl2009causality}. To address this, we design a twin network tailored to MML. It has two coordinated branches:
(i) the real-world branch, which extracts $\widehat{\text{Z}}_c$ using $V$ and imposes a causal bundle constraint via intra-bundle dependency consistency, ensuring that redundant causal mechanisms are jointly preserved while spurious correlations are suppressed; and
(ii) the hypothetical-world branch, which generates counterfactual representations $\overline{\text{Z}}_c$ via gradient-based adjustments under a minimal-change principle (\textbf{Figure \ref{fig:minimal}} provides a geometric illustration). It is further regularized by a sustenance-preserving constraint to maintain stable causal dependencies under interventions or distributional shifts.
Both branches share parameters to ensure mirrored correspondence and causal consistency between observed and counterfactual worlds. Thus, we get:
\begin{theorem}[$C^3$ Risk]\label{theorem:c3r}
    Given \(N\) observable samples \(\{(x_i,\,y_i)\}_{i=1}^N\) drawn from the multi-modal distribution \(P_{XY}\), and the model $f_{\theta} = \mathcal{W} \circ g$, we define the following twin-network: (i) For the real-world branch:
\begin{equation}\label{eq:twin_1}
\begin{split}
\widehat{\text{Z}}_{c,i} = g^*(x_i,v_i),\;\text{s.t.}\;\mathcal{L}_{\text{CB}}=  \sum_{k=1}^{K}
\|
\widehat{\text{Z}}_{c,i}^{(k)} - \frac{1}{K}\sum_{j=1}^K \widehat{\text{Z}}_{c,i}^{(j)}
\|^2 \leq \delta,
\end{split}
\end{equation}
where $\mathcal{L}_{\text{CB}}$ preserving intra-bundle dependency consistency across $K$ modalities, $g^*(x_i,v_i)$ is the calibrated $g$ with $v_i$ using Kullback-Leibler divergence $\mu_{\text{KL}}(\cdot)$, i.e., with loss $\mathcal{L}_{v}=\mathbb{E}_{(x,y)\sim P_{XY}} \mathbb{E}_{v_i\in V}\mu_{\text{KL}}(g(x),v_i)$, to estimate the causal representation \(\widehat{\text{Z}}_{c,i}\). (ii) For the hypothetical-world branch: 
\begin{equation}\label{eq:twin_2}
\begin{split}
&\overline{\text{Z}}_{c,i} = \widehat{\text{Z}}_{c,i} + \Delta_i, \;\text{where}\; \Delta_i = -\nabla_{\widehat{\text{Z}}_{c,i}}\ell\Bigl(\sigma(\mathcal{W}^\top \widehat{\text{Z}}_{c,i}),\,y_i\Bigr),\\
&\text{s.t.}\quad \mu_{\text{KL}}(\overline{\text{Z}}_{c,i}, \widehat{\text{Z}}_{c,i}) \leq \varepsilon, \; D_{\text{JS}}\big(P(\overline{\text{Z}}_{c,i}) \| P(\widehat{\text{Z}}_{c,i})\big) \leq \gamma,\; \forall i,
\end{split}
\end{equation}
where $D_{\text{JS}}$ denotes Jensen-Shannon divergence, $\Delta_i$ arises from the gradient-based intervention with $ v_i \sim V $ under a minimal-change constraint $\mu_{\text{KL}}(\overline{\text{Z}}_{c,i}, \widehat{\text{Z}}_{c,i})$. If $f_\theta$ converges to optimal under a Monte Carlo approximation of \(V\), then by:
\begin{equation}\label{eq:c3r}
\begin{split}
\scalebox{0.9}{$\widehat{R}^{C^3}
=
\frac{1}{N} \sum_{i=1}^N\Big[ 
  \rho[\sigma(\mathcal{W}^\top \widehat{\text{Z}}_{c,i})\neq y_i]+
  \rho[\sigma(\mathcal{W}^\top \overline{\text{Z}}_{c,i})= y_i]
\Big],$}
\end{split}
\end{equation}
the discrepancy between \(\widehat{R}_{N}^{C^3}\) and the ideal causal complete quantity approaches zero with high probability.
Here, $\sigma $ denotes the signum function, $\rho (\cdot)$ denotes an indicator function which is equal to 1 if the condition in $\rho (\cdot)$ is true.
\end{theorem}
\textbf{Theorem \ref{theorem:c3r}} provides a method to evaluate the causal completeness of MML representations directly from observable data. It integrates instrumental variables $V$ with a twin-network architecture to address two key challenges: spurious correlations across modalities and the absence of counterfactual samples. The detailed proofs and analysis are provided in \textbf{Appendix A-C}. 
More specifically, in the real-world branch, $V$ guides $g$ toward causal factors via \textbf{Theorem \ref{theorem:variable_Z}}; while a causal bundle constraint $\mathcal{L}_{\text{CB}}$ enforces intra-modal consistency by bounding the deviation of each modality-specific representation $\widehat{\text{Z}}_{c,i}^{(k)}$ from the causal center within $\delta$. This variance-shrinking constraint prevents any single modality from dominating the causal explanation. 
Note that the constraint $L_{CB}$ does not demand the model's output to remain invariant under the perturbation of $V$. Instead, based on \cite{pearl2009causality,kusner2017counterfactual}, we treat $V$ as a controlled intervention; if the representation $Z$ relies on spurious correlations, the introduction of $V$ will break these non-causal dependencies and lead to distributional shifts in the output. Our $C^3$ risk mechanism leverages these shifts as error signals to identify and penalize low-quality learning; the stability of $C^3$ estimation refers to the model's robust ability to utilize perturbation-induced changes to purify the causal semantics from the representation, rather than seeking absolute numerical invariance. This allows the model to maintain its causal essence even in the presence of modality noise or missing inputs.
In the hypothetical-world branch, counterfactual representations $\overline{\text{Z}}_{c,i}$ are generated by gradient-based interventions $\Delta_i$ under a minimal-change principle (demonstrated in \textbf{Subsection \ref{sec:theoretical_twin}}). These counterfactuals are further regularized by a sustenance-preserving condition: KL divergence $\mu_{\text{KL}}$ enforces distributional proximity, while JS divergence $D_{\text{JS}}$ ensures the stability of causal dependencies under interventions or shifts.
This design enables the $C^3$ risk to capture not only sufficiency and necessity, but also the resilience of causal mechanisms in practical systems.

\subsection{Theoretical Analysis of the Twin Network}
\label{sec:theoretical_twin}
\begin{figure}
    \centering
    \includegraphics[width=0.85\linewidth]{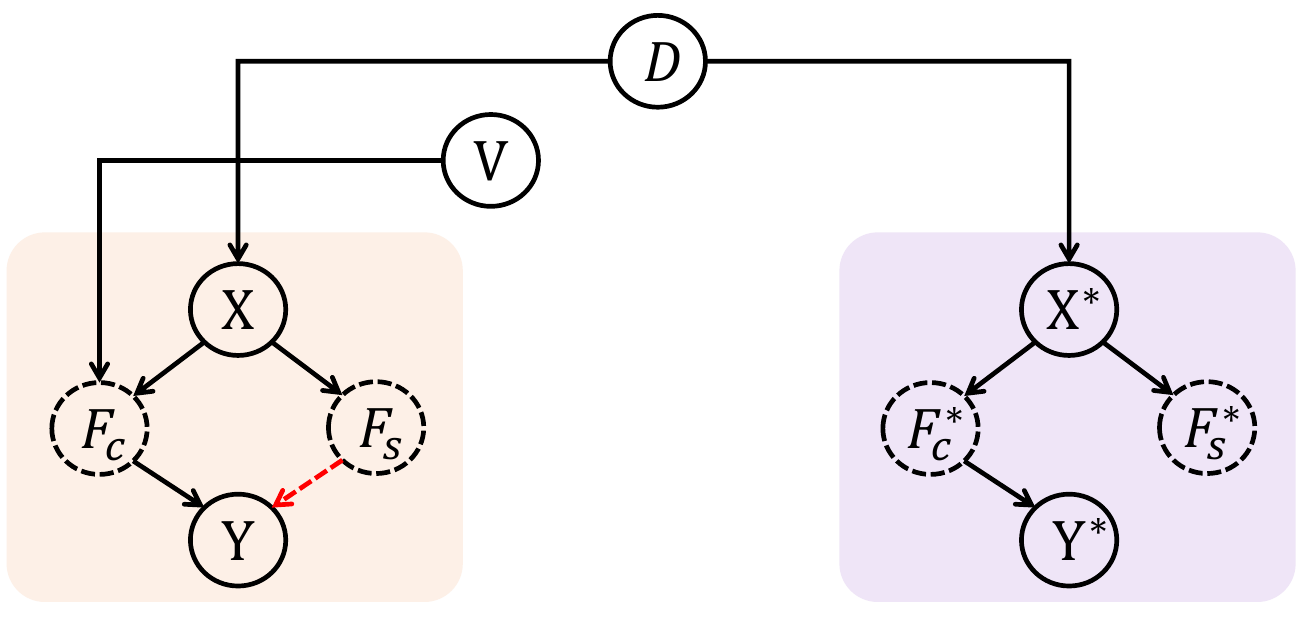}
    \caption{Twin Network for MML. The orange and purple part denote the real-world and hypothetical-world branches, The solid and dashed circles denote observable and unobservable variables, respectively. The black arrows represent true correlations, and red dashed arrows represent spurious correlations.}
    \label{fig:twin_network}
\end{figure}

In this subsection, we conduct theoretical analyses to demonstrate the reliability of the proposed twin network. While the previous subsection established the construction of $C^3$ risk, it remains crucial to demonstrate why the twin network can faithfully approximate counterfactual scenarios and thereby provide a sound basis for evaluating causal sufficiency and necessity. Specifically, the discussion proceeds in three steps: (i) First, we illustrate the intuition of the twin network and its associated SCM (\textbf{Figure \ref{fig:twin_network}}), showing how real and hypothetical branches jointly capture observed and counterfactual worlds. (ii) Second, we argue that the design follows the minimal-change principle, ensuring that generated counterfactuals remain reliable and interpretable. (iii) Finally, we present two propositions, local invertibility and Markov identifiability, that formally guarantee the identifiability and uniqueness of causal effects under this framework.

We begin by providing an illustration of the twin network in \textbf{Figure \ref{fig:twin_network}}. The twin network mirrors the structure of an SCM, where the real-world branch corresponds to the observed data $(X, F_c, F_s, Y)$ and the hypothetical branch corresponds to an intervened version $(X^, F_c^, F_s^, Y^)$. Both branches connect to the overhead nodes \(D, V\), where $D$ denotes the variable for data generation and $V$ denotes the instrumental variable, meaning that they share certain background and content variable but can diverge in some causal nodes. Following \cite{pearl2009causality}, in causal inference or counterfactual analysis, if we aim to compare how the world actually is (the real scenario) with how the world would be under certain interventions (the hypothetical/counterfactual scenario), we naturally create two similar branches in a diagram, sharing part of the background or parent nodes (such as \(D\), \(V\)) but intervening in certain causal nodes (\(F_c^*\) or \(X^*\)). 
It shows two conditions of the same model.

As mentioned in \textbf{Subsection \ref{sec:4.3}}, the key challenge lies in modeling counterfactual data \(\text{Z} = \bar{c}\). Note that true counterfactual effects involve unobserved outcomes, making direct modeling intractable \cite{pearl2009causality}. 
A standard workaround is the minimal-change principle: counterfactuals should be obtained by altering only outcome-relevant variables while keeping all other factors essentially fixed \cite{pearl2009causality,kusner2017counterfactual}. This keeps the counterfactual instance as close as possible to the original, except for the intended intervention. For example, \cite{wachter2017counterfactual} shows that small changes to treatment variables, while preserving the distribution of other covariates, yield counterfactuals that retain the properties of the original data and support accurate causal estimation.
Motivated by this, we construct approximate counterfactual representations via gradient-based interventions. Instrumental variables are first used to extract the causal representation $\widehat{\text{Z}}_c$ in the factual branch. In the counterfactual branch, we then set $\overline{\text{Z}}_c = \widehat{\text{Z}}_c + \Delta$, where $\Delta$ is taken along the loss gradient and restricted to dimensions relevant to the causal mechanism, thereby enforcing a small, targeted update.
This construction relies on two points: (i) constraining the gradient direction keeps counterfactuals within the feasible latent space \cite{berger2012differential}; and (ii) using only small perturbations enforces the minimal-change principle. Under the Markov assumption \cite{frydenberg1990chain,blumenthal1957extended}, disturbance variables are independent of $Y$ given $\widehat{\text{Z}}_c$. Thus, flipping the outcome requires only a small adjustment to $\widehat{\text{Z}}_c$, which aligns with the core counterfactual question: if we slightly modify $\widehat{\text{Z}}_c$, does $Y$ change? These controlled perturbations allow $\overline{\text{Z}}_c$ to serve as a faithful approximation to the true counterfactual representation.
To validate that the generated counterfactuals satisfy the minimal-change principle, we perform a distributional consistency check using the Wasserstein distance $D_w$ between the covariate distributions of factual and counterfactual samples; smaller $D_w$ indicates better adherence. We further conduct toy experiments on LCKD and NYU Depth V2. Following \cite{galles1998axiomatic}, we design curated examples and compare our method with a recent transport-based counterfactual modeling approach \cite{de2024transport}. \textbf{Table \ref{tab:model_counterfactual}} shows that our method attains higher accuracy with the lowest cost.

\begin{table}
\centering
\caption{Model performance and calculation overhead}
\label{tab:model_counterfactual}
\begin{tabular}{l|c|c}
\toprule
\textbf{Model}            & \textbf{Accuracy} & \textbf{Calculation Overhead} \\
\midrule
$C^3$R                    & 77.6              & $1\times$                    \\
manually curated example  & 71.2              & $4.1\times$                  \\
Transport-based           & 77.2              & $2.3\times$                  \\
\bottomrule
\end{tabular}
\end{table}

Based on the above analyses, we propose the following propositions to expand the ability to identify causal effects:
\begin{proposition}[Local Invertibility]\label{theorem:c3r_property}
    Let \(M\) be a network that operates on exogenous variables \(s\). Suppose that in every local neighborhood of \(M\), the mapping $P\bigl(Y | \mathrm{Pa}(Y)\bigr) \longmapsto P(s)$ is injective, i.e. from the conditional distribution of \(Y\) given its parents \(\mathrm{Pa}(Y)\), one can uniquely solve for the distribution \(P(s)\). Then, any counterfactual statement in \(M\) is uniquely identifiable from the observational data.
\end{proposition}
\textbf{Proposition \ref{theorem:c3r_property}} shows that in each neighborhood, fixing $\mathrm{Pa}(Y)=v$ uniquely determines the distribution of $s$. When $\mathrm{Pa}(Y)$ shifts from its real-world value to an intervened value $v'$ (the do($x'$) operation), this new condition enforces a unique $s$. If local invertibility were absent, multiple distributions of $s$ could yield the same conditional $P(Y\mid \mathrm{Pa}(Y)=v)$, leading to ambiguous counterfactuals. With local invertibility, such ambiguity is eliminated, ensuring that both local and global counterfactual queries in the twin network are identifiable from observational data. The proof is shown in \textbf{Appendix D-C}.

Building upon this local property, we further extend the analysis to the global graphical structure of the twin network. While local invertibility ensures uniqueness within neighborhoods, a broader identifiability guarantee requires additional structural assumptions. This leads to the following proposition:
\begin{proposition}[Markov Identifiability]\label{proposition:2}
    If the twin network $M$ is semi-Markovian, and furthermore satisfies graphical criteria \cite{pearl2009causality}, then the quantities \(C^3\), \(C^3_{su}\), and \(C^3_{ne}\) are all identifiable within such a causal model, and the causal effect can be uniquely determined from the topology of the graph.
\end{proposition}
\textbf{Proposition \ref{proposition:2}} shows that when $M$ satisfies the semi-Markovian assumption together with the cited conditions, both the causal effect and the individual-level sufficiency/necessity measures can be identified purely from the graph topology. As noted in \cite{norton2009introduction}, if confounders appear in specific structures (e.g., back-door or front-door paths, or without cyclic links in the unobserved components), the joint distribution can be decomposed into observational parts or partial adjustments. This extends naturally to the multi-world queries required for $C^3$, $C^3_{su}$, and $C^3_{ne}$. In contrast, if multiple valid expressions were consistent with the same graph, identifiability would fail \cite{tangirala2018principles}. It guarantees uniqueness, ensuring that these cross-world probabilities admit a single, unambiguous expression.

\subsection{Causal Sustenance of $C^3$ Risk}
\label{sec:theoretical_causal}
In real-world MML systems, representations may be subject to dynamic conditions such as sensor failures, asynchronous modality acquisition, or environmental disturbances \cite{pearl2009causality,morgan2015counterfactuals}. These factors go beyond simple distributional shifts and can directly affect the stability of causal inference across modalities \cite{galles1998axiomatic}. Although the proposed $C^3$ risk quantifies causal sufficiency and necessity, it is also important to establish that this measure remains valid under such system-level perturbations. To this end, in this subsection, we prove the causal sustenance property of $C^3$ risk, showing that its evaluation remains stable even when practical system variations intervene. This ensures that $C^3$ risk not only captures causal completeness in idealized settings but also provides a reliable foundation for robust and interpretable learning in real-world MML applications.

Following \cite{pearl2009causality}, we formalize how the proposed twin-network constraints ensure that $C^3$ risk remains stable under distributional shifts or interventions in practical MML systems.
\begin{theorem}[Causal Sustenance of $C^3$ Risk]\label{theorem:causal_sustenance}
According to Theorem \ref{theorem:variable_Z} and Theorem \ref{theorem:c3r}, consider a multi-modal SCM:
    \begin{equation}
    \begin{split}
&X^{(k)} = g_k(F_c, F_s, U_k, e),\\
&Y = f(F_c, U_Y),        
    \end{split}
    \end{equation}
for $k=1,\dots,K$, where $F_c$ are task-relevant factors, $F_s$ are task-irrelevant factors, $U_k, U_Y$ are exogenous noise, and $e\in\mathcal E$ denotes the environment. Given that:
\begin{itemize}
    \item (S1) For any environments $e,e'$, if only $F_s$ or $g_k$ are (softly) intervened or shifted, while $f(\cdot)$ and $P(U_Y)$ remain unchanged, then the causal effects $P(Y\mid \mathrm{do}(F_c))$ and $P(Y\mid \mathrm{do}(Z_c))$ remain invariant across $e,e'$.
    \item (S2) $V \perp\!\!\!\perp F_s$, and $V\to F_c\to Y$, satisfying the IV conditions introduced in the identifiability analysis. 
    \item (S3) the constraints $\mathcal{L}_{\text{CB}}\leq \delta$, $\mu_{\text{KL}}(\overline{\text{Z}}_{c,i}, \widehat{\text{Z}}_{c,i}) \leq \varepsilon$, and $D_{\text{JS}}\big(P(\overline{\text{Z}}_{c,i}) \| P(\widehat{\text{Z}}_{c,i})\big) \leq \gamma$ hold via Theorem \ref{theorem:c3r}.
\end{itemize}
Let $R^{C^3}_e(f_\theta)$ denote the $C^3$ risk under environment $e$. Then there exist constants $C_1,C_2>0$ such that for any environment shift $e\to e'$ involving only $F_s$ or $g_k$:
\begin{equation}\label{eq:causal_su}
    \big|R^{C^3}_{e'}(f_\theta)-R^{C^3}_{e}(f_\theta)\big|
\;\le\;
C_1\sqrt{\gamma}+C_2\sqrt{\delta}+o(\varepsilon).
\end{equation}
In particular, when $\gamma=\delta=\varepsilon=0$, $R^{C^3}_{e'}(f_\theta)=R^{C^3}_{e}(f_\theta)$.
\end{theorem}
\textbf{Theorem \ref{theorem:variable_Z}} shows that when invariance holds and our proposed constraints are enforced, the $C^3$ risk is sustained across different environments. 
From modularity, if $f(F_c,U_Y)$ is unchanged, then causal effects w.r.t. $Z_c$ are transferable across environments. S2 guarantees $Z_c$ approximates $F_c$. The bundle consistency $\mathcal L_{\mathrm{CB}}$ bounds cross-modal variance, mitigating redundancy and preemption. The sustenance-preserving constraint controls the deviation of counterfactuals via KL and JS divergences, ensuring robustness. Combining these yields Eq.\ref{eq:causal_su}. The detailed proofs and analyses are provided in \textbf{Appendix A-D}. 
Meanwhile, from this theorem and the corresponding analyses, we also demonstrate that if $P(F_c)$ and $f(F_c,U_Y)$ remain the same across $e,e'$, and $\gamma=\delta=\varepsilon=0$, then $R^{C^3}_{e'}(f_\theta)=R^{C^3}_{e}(f_\theta)$ (\textbf{Corollary A.1}). Thus, both sufficiency and necessity terms are invariant to interventions or shifts that only affect $F_s$ or observation mechanisms. The growth of $C^3$ risk remains sublinear in the perturbation magnitude, ensuring robust generalization (\textbf{Corollary A.2}).

\subsection{Performance Guarantee of $C^3$ Risk}
\label{sec:theoretical_guarantee}

In this subsection, we provide theoretical analyses to establish the connection between the proposed $C^3$ risk and the generalization performance of MML models.

Before discussing generalization, we first define the empirical and expected $C^3$ risks of the MML model $f_\theta$ on training and test data. The empirical risk is denoted as $\widehat{R}^{C^3}(f_\theta)$ (Eq.~\ref{eq:c3r}), while the expected risk is:
\begin{equation}
    \scalebox{0.9}{${R}^{C^3}(f_\theta) = \mathbb{E}_{(x,y)\sim P_{XY}}\Big[\rho[\sigma(\mathcal{W}^\top \widehat{\text{F}}_{c,i})\neq y_i] + \rho[\sigma(\mathcal{W}^\top \overline{\text{F}}_{c,i})= y_i]\Big],$}
\end{equation}
where $\widehat{\text{F}}{c,i}$ and $\overline{\text{F}}{c,i}$ represent the causal representations in the real-world and hypothetical branches, respectively.

We then establish the following performance guarantee:
\begin{theorem}[Performance Guarantee via $C^3$]\label{theorem:theo_1}
    Let $\mathcal{H}$ denote the hypothesis set of linear classifiers $\mathcal{W} \in \mathcal{H} \subseteq {h: \mathbb{R}^d \rightarrow \mathcal{Y}}$, and let $H = \text{\emph{Pdim}}({\ell_h : h \in \mathcal{H}})$. Then, with probability at least $1-\delta$, for training samples drawn from the empirical distribution $\mathcal{D}_{tr}(x, y)$, the following bound holds:
    \begin{equation}
        {R}^{C^3}(f_\theta) \leq \widehat{R}^{C^3}(f_\theta) +M \mathfrak{R}(\mathcal{H})+\sqrt{\frac{ln(1/\delta)}{2H}}.
    \end{equation}
    where $\mathfrak{R}(\mathcal{H})$ is the Rademacher complexity of the hypothesis class $\mathcal{H}$, and $M$ is a finite constant.
\end{theorem}
\textbf{Theorem \ref{theorem:theo_1}} provides an upper bound on the generalization error of the $C^3$ risk, linking its empirical performance on training data to its behavior on unseen samples. The bound consists of three terms: the empirical $C^3$ risk, the Rademacher complexity of the hypothesis class, and a confidence term controlling the probability of deviation. This result offers a theoretical guarantee for optimizing MML models with $C^3$ risk. The detailed proofs are provided in \textbf{Appendix A-E}.

\section{Generalizing Multi-Modal Learning}
\label{sec:6}

Building on the above theoretical results, we propose a plug-and-play method, Causal Complete Cause Regularization ($C^3$R), which leverages the $C^3$ risk to extract causally complete representations from observable multi-modal data.

Specifically, we first impose instrumental variable constraints (\textbf{Theorem \ref{theorem:variable_Z}}) to ensure that the MML model $f_\theta$ learns causal representations with practical identifiability. We then minimize the $C^3$ risk of the learned representations (\textbf{Theorem \ref{theorem:c3r}}) to guarantee causal completeness, i.e., both sufficiency and necessity. The overall objective of $C^3$R combines these two components and can be seamlessly embedded into various MML models. The objective can be expressed as:
\begin{equation}\label{eq:objective_c3r}
\begin{split}
    \underset{f_\theta}{\min}\,\widehat{R}^{C^3}+\lambda_{v}\mathcal{L}_{v}+\lambda_{cb}\mathcal{L}_{\text{CB}}+\lambda_{fe}\mathcal{L}_{fe}
\end{split}
\end{equation}
where $\lambda_v$, $\lambda_{cb}$, and $\lambda_{fe}$ denote the importance weights, the four terms: (i) \(\widehat{R}^{C^3}\) (Eq.\ref{eq:c3r}) constrains the model to learn a causally complete representation, i.e., one that exhibits minimal sufficiency and necessity risk; (ii) \(\mathcal{L}_{v}\), built upon \textbf{Theorem \ref{theorem:variable_Z}}, employs the instrumental variable \(V\) to guide the model toward the causal representation, corresponding to the real-world branch; (iii) $\mathcal{L}_{\text{CB}}$, as mentioned in Eq.\ref{eq:twin_1}, shrinks cross-modal variance, ensuring intra-bundle consistency, also corresponding to the real-world branch; (iv) \(\mathcal{L}_{fe}\) stems from the counterfactual construction condition in Eq.\ref{eq:twin_2}, specifically $\mathcal{L}_{fe}=\frac{1}{N}\sum_{i=1}^{N} \mu_{\text{KL}}\bigl(\overline{\text{Z}}_{c,i},\, \widehat{\text{Z}}_{c,i}\bigr)$, ensuring that \(\widehat{\text{Z}}_{c,i}\) remains within the feasible region. Note that the sustenance-preserving constraints (KL and JS divergences in Eq.\ref{eq:twin_2}) are not added as extra losses, because they are already embedded in the construction of the hypothetical-world branch. Hence, they are implicitly enforced when minimizing the $C^3$ risk.
Thus, by optimizing this objective, $C^3$R produces representations that are not only identifiable but also causally sufficient, necessary, and resilient across modalities and environments. Then, it makes the learned representation causally sufficient and necessary with high confidence for practical applications.

\begin{table*}[t]
\caption{Performance comparison on NYU Depth V2 \cite{silberman2012indoor}, SUN RGB-D \cite{song2015sun}, UPMC FOOD101 \cite{wang2015recipe} and MVSA \cite{niu2016sentiment} when 50\% samples are corrupted with Gaussian noise, i.e., zero mean with variance $N$. ``(N, Avg.)'' and ``(N, Worst.)'' denote the average and worst-case accuracy. $C^3$R$^\dagger$ denotes the results of the conference version. The best results are highlighted in \textbf{bold}, and the results with (confidence interval) CI and improvement mark are shown in the \textbf{Tables VI-VII} in the appendix.} 
\setlength\tabcolsep{1pt}
\begin{center}
\resizebox{1.0\linewidth}{!}{
\begin{tabular}{l|cccc|cccc|cccc|cccc}
\toprule
\multirow{2}{*}{\textbf{Method}} 
& \multicolumn{4}{c|}{\textbf{NYU Depth V2}} 
& \multicolumn{4}{c|}{\textbf{SUN RGB-D}} 
& \multicolumn{4}{c|}{\textbf{FOOD 101}}  
& \multicolumn{4}{c}{\textbf{MVSA}} \\ 
& \textbf{(0,Avg.)} & \textbf{(0,Worst.)} & \textbf{(10,Avg.)} & \textbf{(10,Worst.)} 
& \textbf{(0,Avg.)} & \textbf{(0,Worst.)} & \textbf{(10,Avg.)} & \textbf{(10,Worst.)} 
& \textbf{(0,Avg.)} & \textbf{(0,Worst.)} & \textbf{(10,Avg.)} & \textbf{(10,Worst.)} 
& \textbf{(0,Avg.)} & \textbf{(0,Worst.)} & \textbf{(10,Avg.)} & \textbf{(10,Worst.)} \\ 
\midrule
CLIP \cite{sun2023eva} 
& 69.32 & 68.29 & 51.67 & 48.54 
& 56.24 & 54.73 & 35.65 & 32.76
& 85.24 & 84.20 & 52.12 & 49.31 
& 62.48 & 61.22 & 31.64 & 28.27 \\
ALIGN \cite{jia2021scaling} 
& 66.43 & 64.33 & 45.24 & 42.42 
& 57.32 & 56.26 & 38.43 & 35.13
& 86.14 & 85.00 & 53.21 & 50.85 
& 63.25 & 62.69 & 30.55 & 26.44 \\
MaPLe \cite{khattak2023maple} 
& 71.26 & 69.27 & 52.98 & 48.73 
& 62.44 & 61.76 & 34.51 & 30.29
& 90.40 & 86.28 & 53.16 & 40.21 
& 77.43 & 75.36 & 43.72 & 38.82 \\
CoOp \cite{jia2022visual} 
& 67.48 & 66.94 & 49.43 & 45.62 
& 58.36 & 56.31 & 39.67 & 35.43
& 88.33 & 85.10 & 55.24 & 51.01 
& 74.26 & 73.61 & 42.58 & 37.29 \\
VPT \cite{jia2022visual} 
& 62.16 & 61.21 & 41.05 & 37.81 
& 54.72 & 53.92 & 33.48 & 29.81
& 83.89 & 82.00 & 51.44 & 49.01 
& 65.87 & 64.98 & 32.79 & 29.21 \\
RGB \cite{explicitly3} 
& 63.33 & 62.54 & 45.46 & 42.20 
& 56.78 & 56.51 & 42.94 & 41.02
& 83.54 & 82.43 & 54.32 & 52.32 
& 69.28 & 69.12 & 51.43 & 47.26 \\ 
Depth \cite{explicitly3} 
& 62.65 & 61.01 & 44.13 & 35.93 
& 52.99 & 51.32 & 35.63 & 33.07
& 81.37 & 81.21 & 46.29 & 43.57 
& 67.52 & 66.76 & 43.77 & 38.68 \\ 
Late fusion \cite{wang2016learning} 
& 69.14 & 68.35 & 51.99 & 44.95 
& 62.09 & 60.55 & 47.33 & 44.60
& 90.69 & 90.58 & 58.00 & 55.77 
& 76.88 & 74.76 & 55.16 & 47.78 \\
ConcatMML \cite{zhang2021modality} 
& 70.30 & 69.42 & 53.20 & 47.71 
& 61.90 & 61.19 & 45.64 & 42.95
& 89.43 & 88.79 & 56.02 & 54.33 
& 75.42 & 75.33 & 53.42 & 50.47 \\
AlignMML \cite{wang2016learning} 
& 70.31 & 68.50 & 51.74 & 44.19 
& 61.12 & 60.12 & 44.19 & 38.12
& 88.26 & 88.11 & 55.47 & 52.76 
& 74.91 & 72.97 & 52.71 & 47.03 \\
Bow \cite{explicitly3} 
& 61.38 & 59.23 & 37.98 & 34.24 
& 54.37 & 54.11 & 39.07 & 36.43
& 82.50 & 82.32 & 41.95 & 41.41 
& 48.79 & 35.45 & 41.57 & 32.18  \\
Img \cite{explicitly3} 
& 43.27 & 42.96 & 29.27 & 28.53 
& 36.28 & 35.26 & 21.32 & 20.31
& 64.62 & 64.22 & 33.03 & 32.67 
& 64.12 & 62.04 & 45.00 & 39.31  \\
BERT \cite{explicitly3} 
& 65.31 & 63.23 & 38.64 & 36.45 
& 57.98 & 56.74 & 42.51 & 38.53
& 86.46 & 86.42 & 43.88 & 43.56 
& 75.61 & 74.76 & 47.41 & 45.86  \\
ConcatBow \cite{explicitly3} 
& 49.64 & 48.66 & 31.43 & 29.87 
& 41.25 & 40.54 & 26.76 & 24.27
& 70.77 & 70.68 & 35.68 & 34.92 
& 64.09 & 62.04 & 45.40 & 40.95  \\
ConcatBERT \cite{explicitly3} 
& 70.56 & 69.83 & 44.52 & 43.29 
& 59.76 & 58.92 & 45.85 & 41.76
& 88.20 & 87.81 & 49.86 & 47.79 
& 65.59 & 64.74 & 46.12 & 41.81  \\
MMTM \cite{joze2020mmtm} 
& 71.04 & 70.18 & 52.28 & 46.18 
& 61.72 & 60.94 & 46.03 & 44.28
& 89.75 & 89.43 & 57.91 & 54.98 
& 74.24 & 73.55 & 54.63 & 49.72 \\
TMC \cite{han2020trusted} 
& 71.06 & 69.57 & 53.36 & 49.23 
& 60.68 & 60.31 & 45.66 & 41.60
& 89.86 & 89.80 & 61.37 & 61.10 
& 74.88 & 71.10 & 60.36 & 53.37 \\
LCKD \cite{wang2023learnable} 
& 68.01 & 66.15 & 42.31 & 40.56 
& 56.43 & 56.32 & 43.21 & 42.43
& 85.32 & 84.26 & 47.43 & 44.22 
& 62.44 & 62.27 & 43.52 & 38.63 \\
UniCODE \cite{xia2024achieving} 
& 70.12 & 68.74 & 44.78 & 42.79 
& 59.21 & 58.55 & 46.32 & 42.21
& 88.39 & 87.21 & 51.28 & 47.95 
& 66.97 & 65.94 & 48.34 & 42.95 \\
SimMMDG \cite{dong2024simmmdg} 
& 71.34 & 70.29 & 45.67 & 44.83 
& 60.54 & 60.31 & 47.86 & 45.79
& 89.57 & 88.43 & 52.55 & 50.31 
& 67.08 & 66.35 & 49.52 & 44.01 \\
MMBT \cite{kiela2019supervised} 
& 67.00 & 65.84 & 49.59 & 47.24 
& 56.91 & 56.18 & 43.28 & 39.46
& 91.52 & 91.38 & 56.75 & 56.21 
& 78.50 & 78.04 & 55.35 & 52.22  \\
QMF \cite{explicitly3} 
& 70.09 & 68.81 & 55.60 & 51.07 
& 62.09 & 61.30 & 48.58 & 47.50
& 92.92 & 92.72 & 62.21 & 61.76 
& 78.07 & 76.30 & 61.28 & 57.61  \\
\midrule
\rowcolor{gray!10}CLIP+$C^3$R$^\dagger$ 
& 76.54 & 75.12 & 56.73 & 52.90 
& 62.31 & 58.71 & 41.59 & 37.52
& 92.93 & 91.80 & 59.77 & 57.54 
& 69.61 & 68.64 & 39.58 & 35.89 \\
\rowcolor{gray!10}ALIGN+$C^3$R$^\dagger$ 
& 71.92 & 70.33 & 52.59 & 51.26 
& 62.99 & 61.95 & 46.08 & 41.95
& 90.91 & 90.13 & 58.74 & 57.96 
& 68.71 & 67.21 & 37.26 & 33.60 \\
\rowcolor{gray!10}MaPLe+$C^3$R$^\dagger$ 
& 77.07 & 74.45 & 58.94 & 55.95 
& 66.21 & 65.51 & 40.12 & 37.34
& 94.38 & 93.51 & 60.63 & 46.07 
& 81.19 & 81.51 & 49.32 & 45.98 \\
\rowcolor{gray!10}Late fusion+$C^3$R$^\dagger$ 
& 73.26 & 71.62 & 57.21 & 50.98 
& 64.84 & 63.25 & 53.35 & 50.43
& 94.09 & 92.24 & 65.27 & 59.02 
& 83.77 & 79.79 & 62.14 & 52.50 \\
\rowcolor{gray!10}UniCODE+$C^3$R$^\dagger$ 
& 76.52 & 74.39 & 51.51 & 48.09 
& 65.78 & 64.49 & 51.42 & 49.70
& 91.76 & 89.74 & 54.79 & 52.14 
& 70.49 & 67.96 & 52.56 & 47.55 \\
\rowcolor{gray!10}SimMMDG+$C^3$R$^\dagger$ 
& 75.32 & 74.61 & 49.99 & 47.22 
& 65.50 & 64.58 & 52.69 & 51.70
& 92.24 & 91.14 & 57.32 & 53.56 
& 73.62 & 71.01 & 51.65 & 51.07 \\
\rowcolor{gray!10}MMBT+$C^3$R$^\dagger$ 
& 73.74 & 71.82 & 54.35 & 52.57 
& 61.47 & 59.99 & 48.42 & 46.07
& 94.25 & 93.90 & 60.41 & 60.11 
& 82.76 & 81.64 & 62.12 & 58.93 \\
\rowcolor{gray!10}QMF+$C^3$R$^\dagger$ 
& 77.58 & 74.95 & 59.72 & 59.18 
& 67.35 & 65.84 & 52.26 & 51.28
& 94.87 & 93.79 & 66.45 & 63.69 
& 83.13 & 81.98 & 66.66 & 64.51 \\

\midrule
\rowcolor{orange!10}CLIP+$C^3$R 
& 77.29 (+7.97) & 75.85 (+7.56) & 57.16 (+5.49) & 53.35 (+4.81) 
& 62.85 (+6.61) & 59.27 (+4.54) & 41.92 (+6.27) & 37.85 (+5.09)
& 93.69 (+8.45) & 92.56 (+8.36) & 60.28 (+8.16) & 58.08 (+8.77) 
& 70.27 (+7.79) & 69.12 (+7.90) & 40.07 (+8.43) & 36.33 (+8.06) \\
\rowcolor{orange!10}ALIGN+$C^3$R 
& 72.56 (+6.13) & 71.06 (+6.73) & 53.04 (+7.80) & 51.67 (+9.25) 
& 63.60 (+6.28) & 62.56 (+6.30) & 46.51 (+8.08) & 42.34 (+7.21)
& 91.58 (+5.44) & 90.94 (+5.94) & 59.37 (+6.16) & 58.47 (+7.62) 
& 69.24 (+5.99) & 67.89 (+5.20) & 37.75 (+7.20) & 34.12 (+7.68) \\
\rowcolor{orange!10}MaPLe+$C^3$R 
& 77.82 (+6.56) & 75.16 (+5.89) & 59.49 (+6.51) & 56.48 (+7.75) 
& 66.82 (+4.38) & 66.13 (+4.37) & 40.47 (+5.96) & 37.69 (+7.40)
& 94.75 (+4.35) & 94.16 (+7.88) & 61.12 (+7.96) & 46.45 (+6.24) 
& 82.02 (+4.59) & 82.30 (+6.94) & 49.83 (+6.11) & 46.41 (+7.59) \\
\rowcolor{orange!10}Late fusion+$C^3$R 
& 73.99 (+4.85) & 72.38 (+4.03) & 57.76 (+5.77) & 51.41 (+6.46) 
& 65.39 (+3.30) & 63.88 (+3.33) & \textbf{53.71 (+6.38)} & 50.80 (+6.20)
& 94.68 (+3.99) & 93.03 (+2.45) & 65.85 (+7.85) & 59.53 (+3.76) 
& 84.02 (+7.14) & 80.41 (+5.65) & 62.58 (+7.42) & 53.04 (+5.26) \\
\rowcolor{orange!10}UniCODE+$C^3$R 
& 77.24 (+7.12) & 75.12 (+6.38) & 51.95 (+7.17) & 48.51 (+5.72) 
& 66.40 (+7.19) & 65.10 (+6.55) & 51.79 (+5.47) & 50.12 (+7.91)
& 92.60 (+4.21) & 90.63 (+3.42) & 55.25 (+3.97) & 52.59 (+4.64) 
& 71.11 (+4.14) & 68.67 (+2.73) & 53.15 (+4.81) & 48.10 (+5.15) \\
\rowcolor{orange!10}SimMMDG+$C^3$R 
& 76.04 (+4.70) & 75.37 (+5.08) & 50.45 (+4.78) & 47.67 (+2.84) 
& 66.12 (+5.58) & 65.23 (+4.92) & 53.09 (+5.23) & \textbf{52.09 (+6.30)}
& 93.00 (+3.43) & 91.83 (+3.40) & 57.88 (+5.33) & 54.11 (+3.80) 
& 74.11 (+7.03) & 71.72 (+5.37) & 52.15 (+2.63) & 51.64 (+7.63) \\
\rowcolor{orange!10}MMBT+$C^3$R 
& 74.46 (+7.46) & 72.55 (+6.71) & 54.78 (+5.19) & 53.01 (+5.77) 
& 62.08 (+5.17) & 60.59 (+4.41) & 48.77 (+5.49) & 46.43 (+6.97)
& 94.87 (+3.35) & \textbf{94.59 (+3.21)} & 61.01 (+4.26) & 60.70 (+4.49) 
& 83.34 (+4.84) & 82.23 (+4.19) & 62.76 (+7.41) & 59.52 (+7.30) \\
\rowcolor{orange!10}QMF+$C^3$R 
& \textbf{78.32 (+8.23)} & \textbf{75.67 (+6.86)} & \textbf{60.25 (+4.65)} & \textbf{59.72 (+8.65)} 
& \textbf{67.93 (+5.84)} & \textbf{66.43 (+5.13)} & 52.67 (+4.09) & 51.69 (+4.19)
& \textbf{95.26 (+2.34)} & 94.42 (+1.70) & \textbf{67.04 (+4.83)} & \textbf{64.30 (+2.54)} 
& \textbf{84.08 (+6.01)} & \textbf{82.89 (+6.59)} & \textbf{67.20 (+5.92)} & \textbf{65.09 (+7.48)} \\

\bottomrule
\end{tabular}
}
\end{center}
\vspace{-0.1in}
\label{tab:ex_1}
\end{table*}

\begin{table*}[t]
\caption{Performance with missing modalities on BraTS. The brackets ``()'' indicate the effect changes after introducing $C^3$R. ``$\bullet$'' and ``$\circ$'' indicate the availability and absence of the modality for testing. The best results are highlighted in \textbf{bold}.}
\setlength\tabcolsep{1pt}
\begin{center}
\resizebox{1.0\linewidth}{!}{
\begin{tabular}{cccc|cccccc|cccccc|cccccc}
\toprule
    \multicolumn{4}{c|}{\textbf{Modalities}}               & \multicolumn{6}{c|}{\textbf{Enhancing Tumour}}                     & \multicolumn{6}{c|}{\textbf{Tumour Core}}                          & \multicolumn{6}{c}{\textbf{Whole Tumour}}                         \\ 
\midrule
    \textbf{Fl}        & \textbf{T1}        & \textbf{T1c}       & \textbf{T2}  
    & HMIS  & HVED  & RSeg  & mmFm  & LCKD & \cellcolor{orange!10}LCKD+$C^3$R          
    & HMIS  & HVED  & RSeg  & mmFm  & LCKD & \cellcolor{orange!10}LCKD+$C^3$R          
    & HMIS  & HVED  & RSeg  & mmFm  & LCKD & \cellcolor{orange!10}LCKD+$C^3$R \\ 
\midrule
$\bullet$ & $\circ$  & $\circ$   & $\circ$   
& 11.78 & 23.80 & 25.69 & 39.33 & 45.48 & \cellcolor{orange!10}50.38 (+4.90)
& 26.06 & 57.90 & 53.57 & 61.21 & 72.01 & \cellcolor{orange!10}77.13 (+5.12)
& 52.48 & 84.39 & 85.69 & 86.10 & 89.45 & \cellcolor{orange!10}92.08 (+2.63) \\
$\circ$ & $\bullet$ & $\circ$ & $\circ$ 
& 10.16 & 8.60 & 17.29 & 32.53 & 43.22 & \cellcolor{orange!10}49.65 (+6.43)
& 37.39 & 33.90 & 47.90 & 56.55 & 66.58 & \cellcolor{orange!10}72.66 (+6.08)
& 57.62 & 49.51 & 70.11 & 67.52 & 76.48 & \cellcolor{orange!10}82.82 (+6.34) \\
$\circ$ & $\circ$ & $\bullet$ & $\circ$ 
& 62.02 & 57.64 & 67.07 & 72.60 & 75.65 & \cellcolor{orange!10}81.02 (+5.37)
& 65.29 & 59.59 & 76.83 & 75.41 & 83.02 & \cellcolor{orange!10}88.53 (+5.51)
& 61.53 & 53.62 & 73.31 & 72.22 & 77.23 & \cellcolor{orange!10}82.50 (+5.27) \\
$\circ$ & $\circ$ & $\circ$ & $\bullet$ 
& 25.63 & 22.82 & 28.97 & 43.05 & 47.19 & \cellcolor{orange!10}54.68 (+7.49)
& 57.20 & 54.67 & 57.49 & 64.20 & 70.17 & \cellcolor{orange!10}77.81 (+7.64)
& 80.96 & 79.83 & 82.24 & 81.15 & 84.37 & \cellcolor{orange!10}91.31 (+6.94) \\
$\bullet$ & $\bullet$ & $\circ$ & $\circ$ 
& 10.71 & 27.96 & 32.13 & 42.96 & 48.30 & \cellcolor{orange!10}54.75 (+6.45)
& 41.12 & 61.14 & 60.68 & 65.91 & 74.58 & \cellcolor{orange!10}80.41 (+5.83)
& 64.62 & 85.71 & 88.24 & 87.06 & 89.97 & \cellcolor{orange!10}94.03 (+4.06) \\
$\bullet$ & $\circ$ & $\bullet$ & $\circ$ 
& 66.10 & 68.36 & 70.30 & 75.07 & 78.75 & \cellcolor{orange!10}83.34 (+4.59)
& 71.49 & 75.07 & 80.62 & 77.88 & 85.67 & \cellcolor{orange!10}90.12 (+4.45)
& 68.99 & 85.93 & 88.51 & 87.30 & 90.47 & \cellcolor{orange!10}94.35 (+3.88) \\
$\bullet$ & $\circ$ & $\circ$ & $\bullet$ 
& 30.195 & 32.31 & 33.84 & 47.52 & 49.01 & \cellcolor{orange!10}56.71 (+7.70)
& 57.68 & 62.70 & 61.16 & 69.75 & 75.41 & \cellcolor{orange!10}83.04 (+7.63)
& 82.95 & 87.58 & 88.28 & 87.59 & 90.39 & \cellcolor{orange!10}95.96 (+5.57) \\
$\circ$ & $\bullet$ & $\bullet$ & $\circ$ 
& 66.22 & 61.11 & 69.06 & 74.04 & 76.09 & \cellcolor{orange!10}82.18 (+6.09)
& 72.46 & 67.55 & 78.72 & 78.59 & 82.49 & \cellcolor{orange!10}88.69 (+6.20)
& 68.47 & 64.22 & 77.18 & 74.42 & 80.10 & \cellcolor{orange!10}87.49 (+7.39) \\
$\circ$ & $\bullet$ & $\circ$ & $\bullet$ 
& 32.39 & 24.29 & 32.01 & 44.99 & 50.09 & \cellcolor{orange!10}56.59 (+6.50)
& 60.92 & 56.26 & 62.19 & 69.42 & 72.75 & \cellcolor{orange!10}79.34 (+6.59)
& 82.41 & 81.56 & 84.78 & 82.20 & 86.05 & \cellcolor{orange!10}92.80 (+6.75) \\
$\circ$ & $\circ$ & $\bullet$ & $\bullet$ 
& 67.83 & 67.83 & 69.71 & 74.51 & 76.01 & \cellcolor{orange!10}84.53 (+8.52)
& 76.64 & 73.92 & 80.20 & 78.61 & 84.85 & \cellcolor{orange!10}94.10 (+9.25)
& 82.48 & 81.32 & 85.19 & 82.99 & 86.49 & \cellcolor{orange!10}94.94 (+8.45) \\
$\bullet$ & $\bullet$ & $\bullet$ & $\circ$ 
& 68.54 & 68.60 & 70.78 & 75.47 & 77.78 & \cellcolor{orange!10}83.38 (+5.60)
& 76.01 & 77.05 & 81.06 & 79.80 & 85.24 & \cellcolor{orange!10}90.91 (+5.67)
& 72.31 & 86.72 & 88.73 & 87.33 & 90.50 & \cellcolor{orange!10}95.95 (+5.45) \\
$\bullet$ & $\bullet$ & $\circ$ & $\bullet$ 
& 31.07 & 32.34 & 36.41 & 47.70 & 49.96 & \cellcolor{orange!10}56.70 (+6.74)
& 60.32 & 63.14 & 64.38 & 71.52 & 76.68 & \cellcolor{orange!10}83.25 (+6.57)
& 83.43 & 88.07 & 88.81 & 87.75 & 90.46 & \cellcolor{orange!10}96.72 (+6.26) \\
$\bullet$ & $\circ$ & $\bullet$ & $\bullet$ 
& 68.72 & 68.93 & 70.88 & 75.67 & 77.48 & \cellcolor{orange!10}84.35 (+6.87)
& 77.53 & 76.75 & 80.72 & 79.55 & 85.56 & \cellcolor{orange!10}92.94 (+7.38)
& 83.85 & 88.09 & 89.27 & 88.14 & 90.90 & \cellcolor{orange!10}96.90 (+6.00) \\
$\circ$ & $\bullet$ & $\bullet$ & $\bullet$ 
& 69.92 & 67.75 & 70.10 & 74.75 & 77.60 & \cellcolor{orange!10}83.07 (+5.47)
& 78.96 & 75.28 & 80.33 & 80.39 & 84.02 & \cellcolor{orange!10}89.86 (+5.84)
& 83.94 & 82.32 & 86.01 & 82.71 & 86.73 & \cellcolor{orange!10}92.28 (+5.55) \\
$\bullet$ & $\bullet$ & $\bullet$ & $\bullet$ 
& 70.24 & 69.03 & 71.13 & 77.61 & 79.33 & \cellcolor{orange!10}86.85 (+7.52)
& 79.48 & 77.71 & 80.86 & 85.78 & 85.31 & \cellcolor{orange!10}91.97 (+6.66)
& 84.74 & 88.46 & 89.45 & 89.64 & 90.84 & \cellcolor{orange!10}95.94 (+5.10) \\

\bottomrule
\end{tabular}
}\end{center}
\label{tab:ex_2}
\vspace{-0.15in}
\end{table*}

\begin{figure*}[t]
  \centering
  \captionsetup[subfloat]{size=footnotesize}
  \subfloat[Spurious correlation degree $D_{sp}=0.3$]{%
    \includegraphics[width=0.48\linewidth]{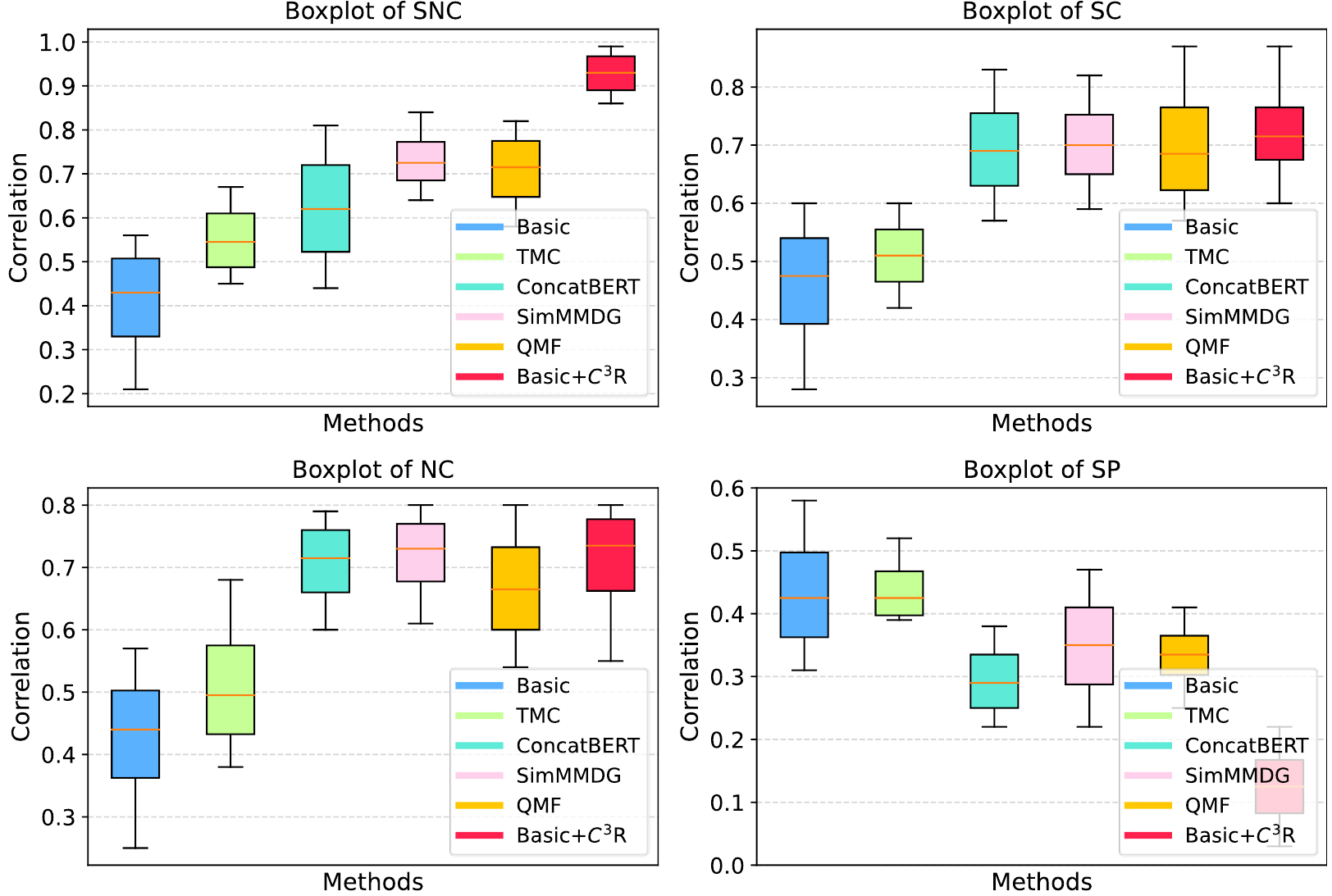}%
    \label{fig:ex_app_3a}%
  }\hfill
  \subfloat[Spurious correlation degree $D_{sp}=0.5$]{%
    \includegraphics[width=0.48\linewidth]{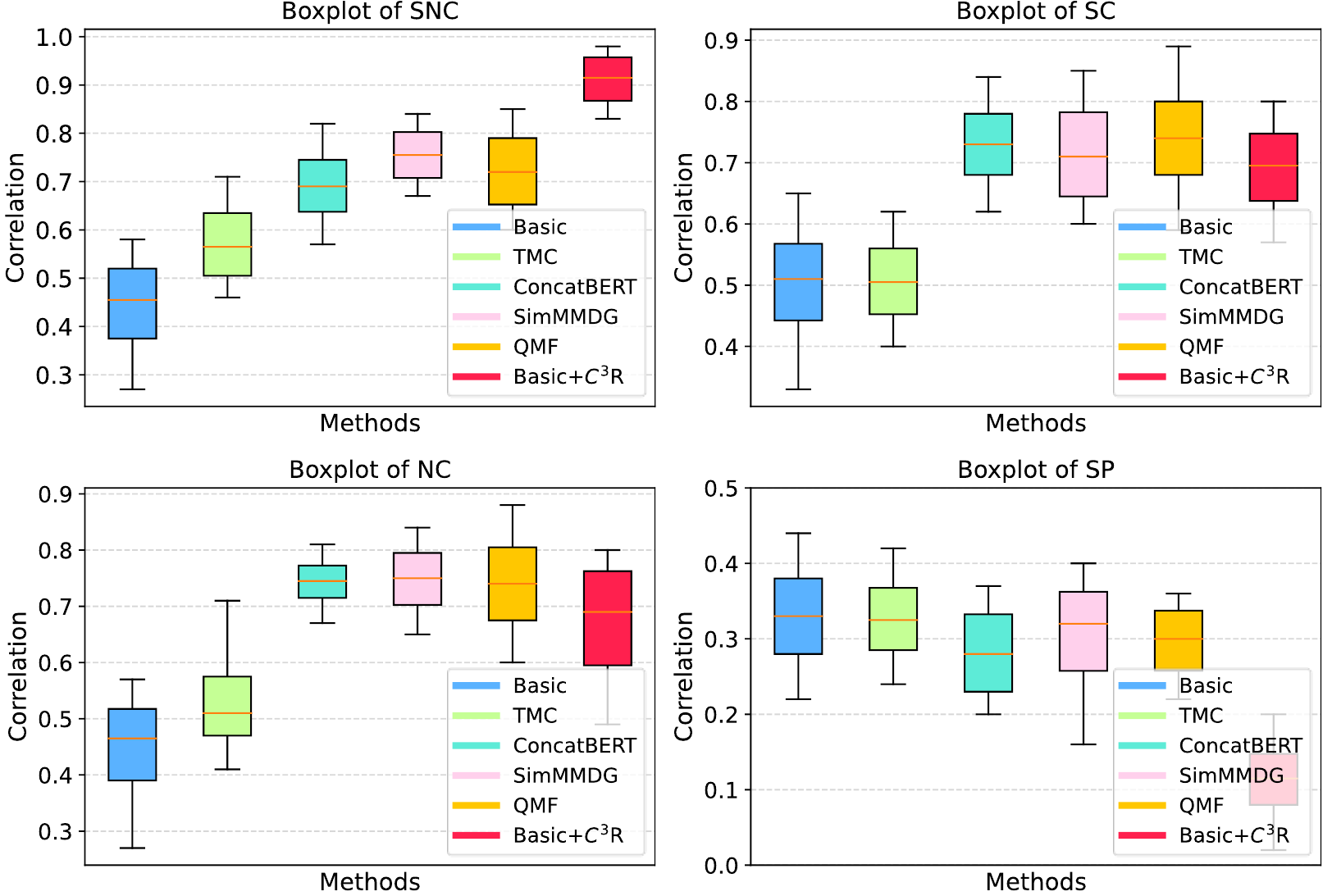}%
    \label{fig:ex_app_3b}%
  }%
  \caption{Evaluation for the property of learned representations (identification for SNC, SC, NC, and SP) with different $D_{sp}$.}
  \label{fig:ex_app_3}
  \vspace{-0.1in}
\end{figure*}

\begin{figure}[t]
    \centering 
    \includegraphics[width=\linewidth]{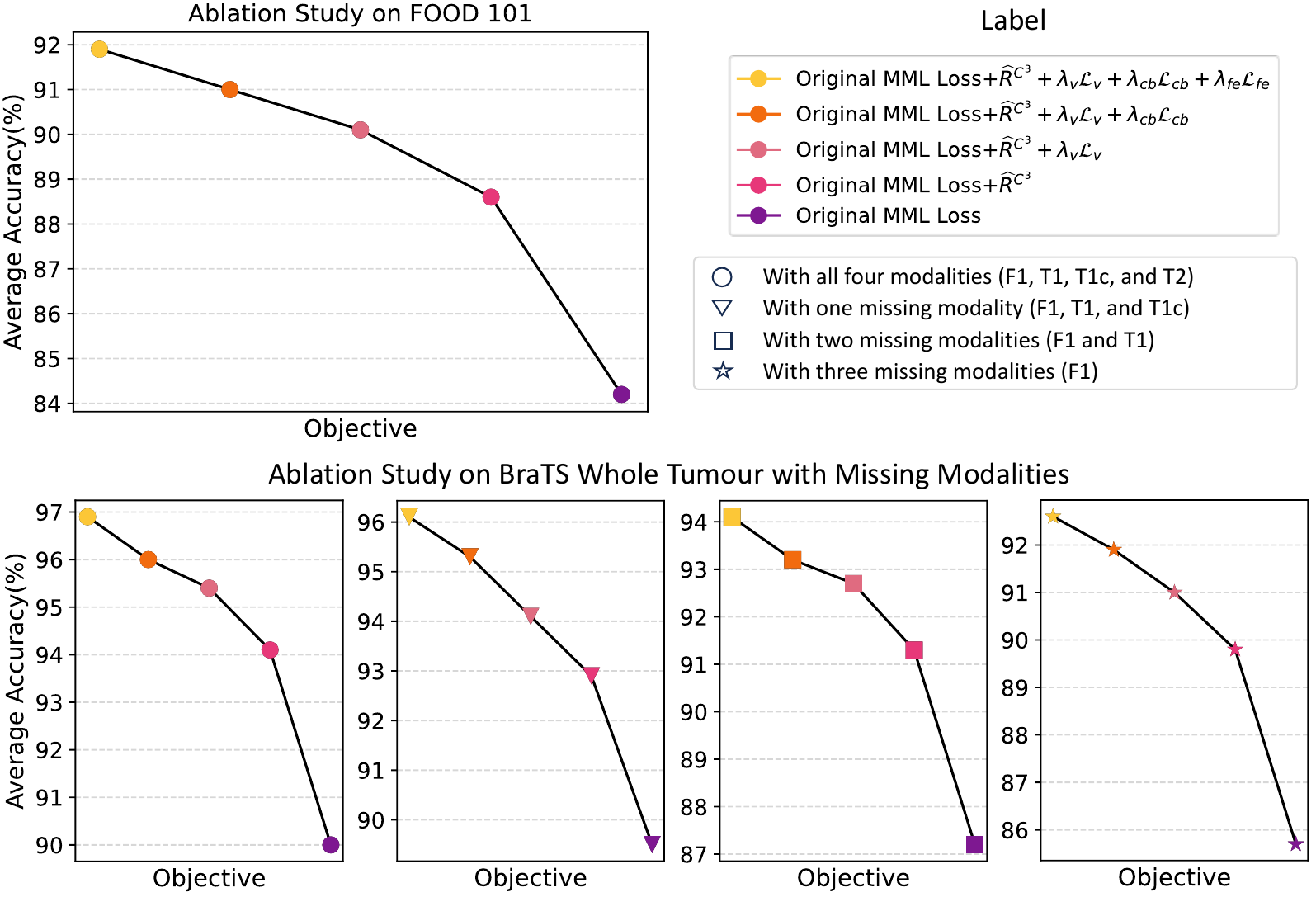}
    \caption{Ablation study of $C^3$R. It provides the model performance when removing different regular terms).} 
    \label{fig:ex_abla}
\end{figure}

\begin{figure}[t]
    \centering 
    \includegraphics[width=0.45\textwidth]{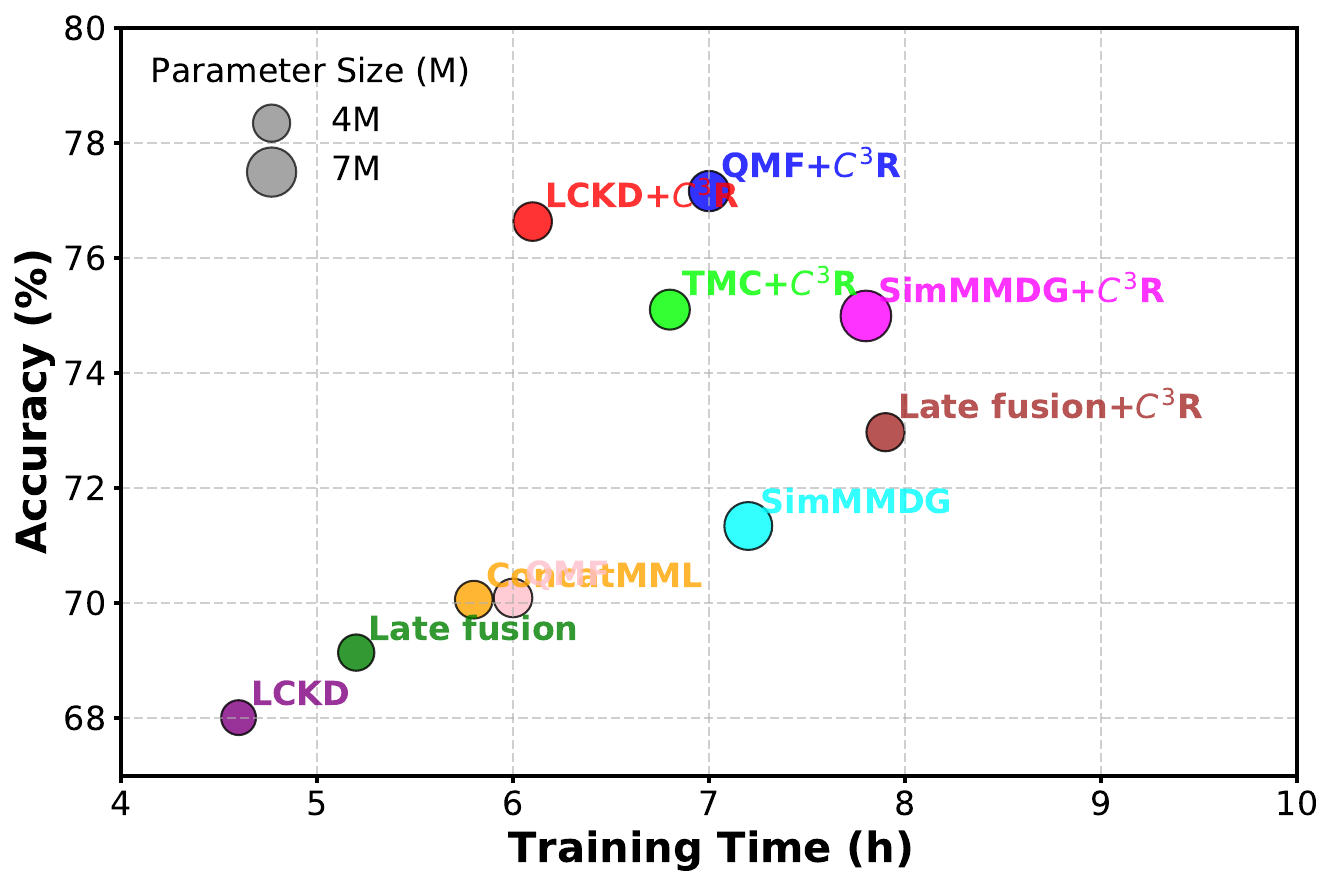}
    \caption{Trade-off Performance of different methods.}
    \label{fig:ex_model_effi}
    \vspace{-0.1in}
\end{figure}

\begin{figure}[t]
    \centering 
    \includegraphics[width=0.45\textwidth]{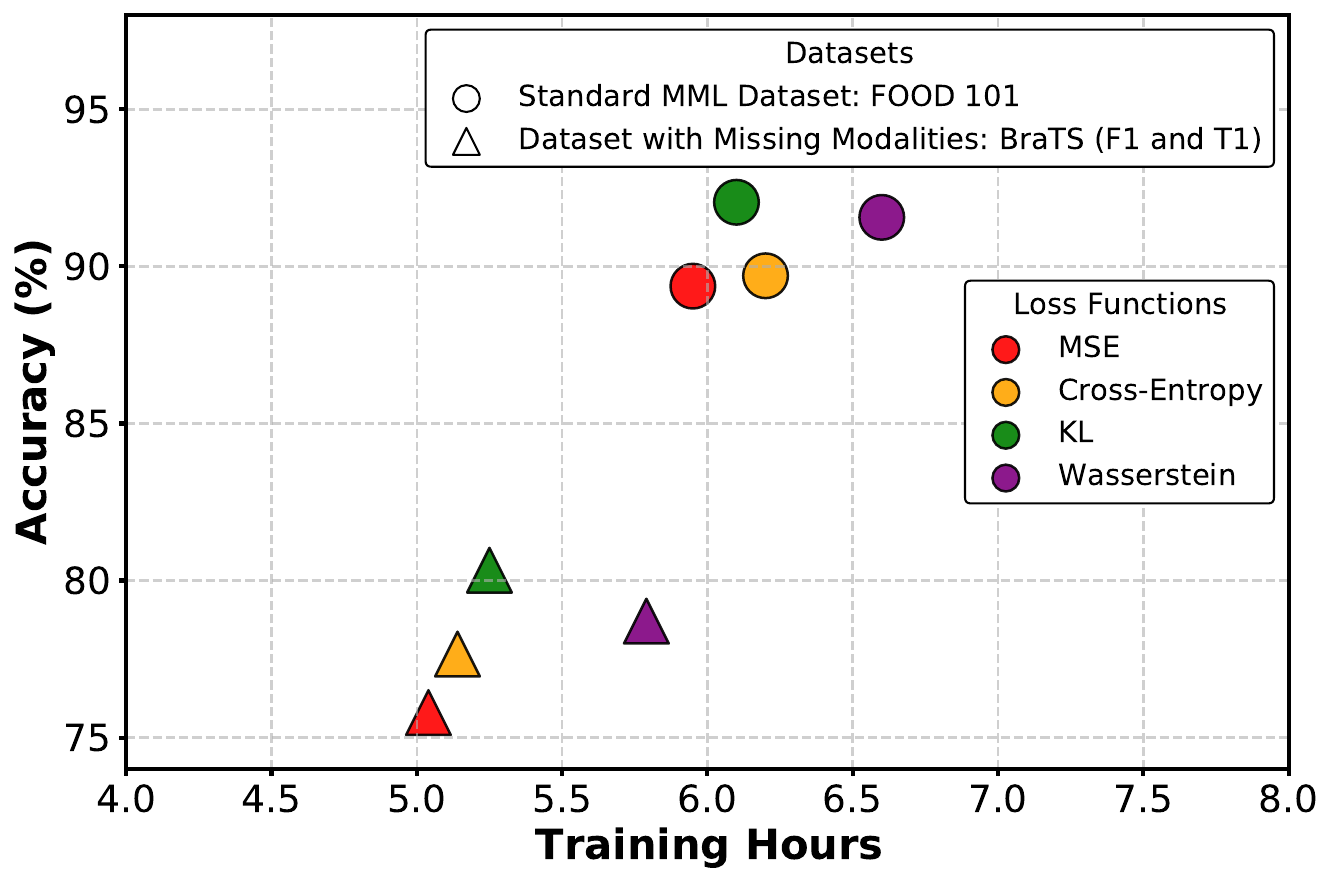}
    \caption{Trade-off Performance with different distance losses.}
    \label{fig:trade-off_loss}
\end{figure}

\begin{table}[t]
\caption{Multi-modal multi-source domain generalization on EPIC-Kitchens dataset using video and audio. }
% \vspace{-0.13in}
\setlength\tabcolsep{1pt}
\begin{center}
\resizebox{1.0\linewidth}{!}{
\begin{tabular}{lcccc}
\toprule
\textbf{Method} & D2, D3 $\rightarrow$ D1 & D1, D3 $\rightarrow$ D2 & D1, D2 $\rightarrow$ D3  & \textit{Mean Results}\\
\midrule
\rowcolor{gray!30}
\multicolumn{5}{c}{\textbf{I3D backbone}}\\
DeepAll  &  43.19   & 39.35  &       51.47      & 44.67 \\
IBN-Net~\cite{nam2018batch}  & 44.46   & 49.21 &     48.97 & 47.55   \\ 
Gradient Blending~\cite{wang2020makes}  &  41.97  & 48.40 &     51.43 & 47.27   \\ 
TBN~\cite{kazakos2019epic}  & 42.35  &  47.45 & 49.20    &  46.33  \\
AVSA~\cite{morgado2020learning}  &  42.78   & 47.38 &     51.79 & 47.32   \\
Co-Attention~\cite{cheng2020look}  &  40.87   & 43.57 &     54.88  & 46.44   \\ 
SENet~\cite{hu2018squeeze}  &   42.82  & 42.81 &    51.07 &  45.56  \\ 
Non-Local~\cite{wang2018non}  &  45.72   & 43.08 &     49.49 & 46.10   \\ 
MM-SADA~\cite{munro2020multi}  &  39.79   & 52.73 &     51.87  & 48.13   \\ 
RNA-Net~\cite{planamente2022domain}  & 45.65 & 51.64 &  55.88 &  51.06\\
SimMMDG~\cite{dong2024simmmdg} & 54.25 &  58.67  & 57.28 & 56.73  \\
\midrule
\rowcolor{orange!10}MM-SADA+$C^3$R  &  42.36   & 55.18 &   55.32  & 50.95   \\ 
\rowcolor{orange!10}RNA-Net+$C^3$R  & 49.21 & 54.99 &  59.01 &  54.40 \\
\rowcolor{orange!10}SimMMDG+$C^3$R & \textbf{57.30} &  \textbf{62.27}  & \textbf{59.88} & \textbf{59.81} \\
\midrule

\rowcolor{gray!30}
\multicolumn{5}{c}{\textbf{SlowFast backbone}}\\
DeepAll  & 47.13 & 55.73 & 57.17 &  53.34\\
MM-SADA~\cite{munro2020multi}  &   49.20  & 60.40  & 59.14     & 56.25    \\
RNA-Ne~\cite{planamente2022domain}  & 52.18 & 59.47 & 60.88  &57.51  \\
SimMMDG~\cite{dong2024simmmdg} & 57.93 & 65.47 & 66.32 & 63.24 \\
\midrule
\rowcolor{orange!10}MM-SADA+$C^3$R  & 52.31 & 62.48 & 61.95 & 58.91 \\
\rowcolor{orange!10}RNA-Net+$C^3$R  & 56.23 & 62.91 & 64.88 & 61.34 \\
\rowcolor{orange!10}SimMMDG+$C^3$R  & \textbf{61.34} & \textbf{69.00} & \textbf{70.04} & \textbf{66.79} \\
\bottomrule
\end{tabular}
}
\end{center}
\label{tab:ex_distribution}
\vspace{-0.1in}
\end{table}

\begin{figure*}[t]
\centering
\begin{minipage}{0.32\textwidth} 
    \centering 
    \includegraphics[width=\textwidth]{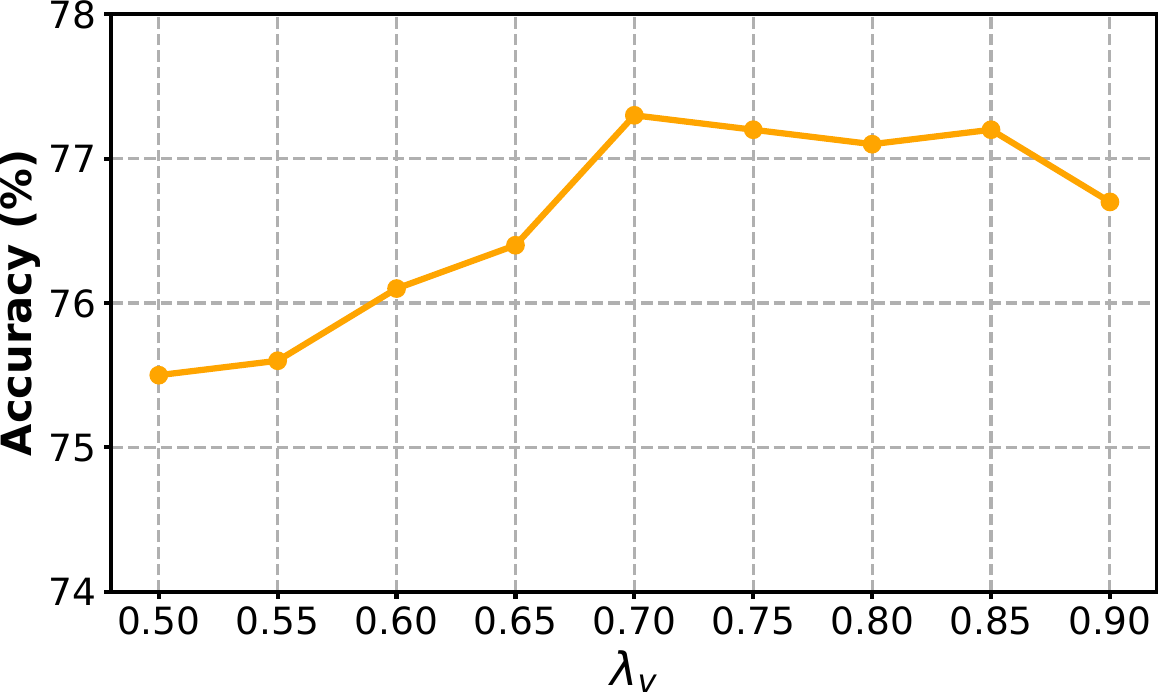}
    \caption{Parameter sensitivity about $\lambda_v$.}
    \label{fig:ex_para_1}
\end{minipage}
\hfill 
\begin{minipage}{0.32\textwidth} 
    \centering 
    \includegraphics[width=\textwidth]{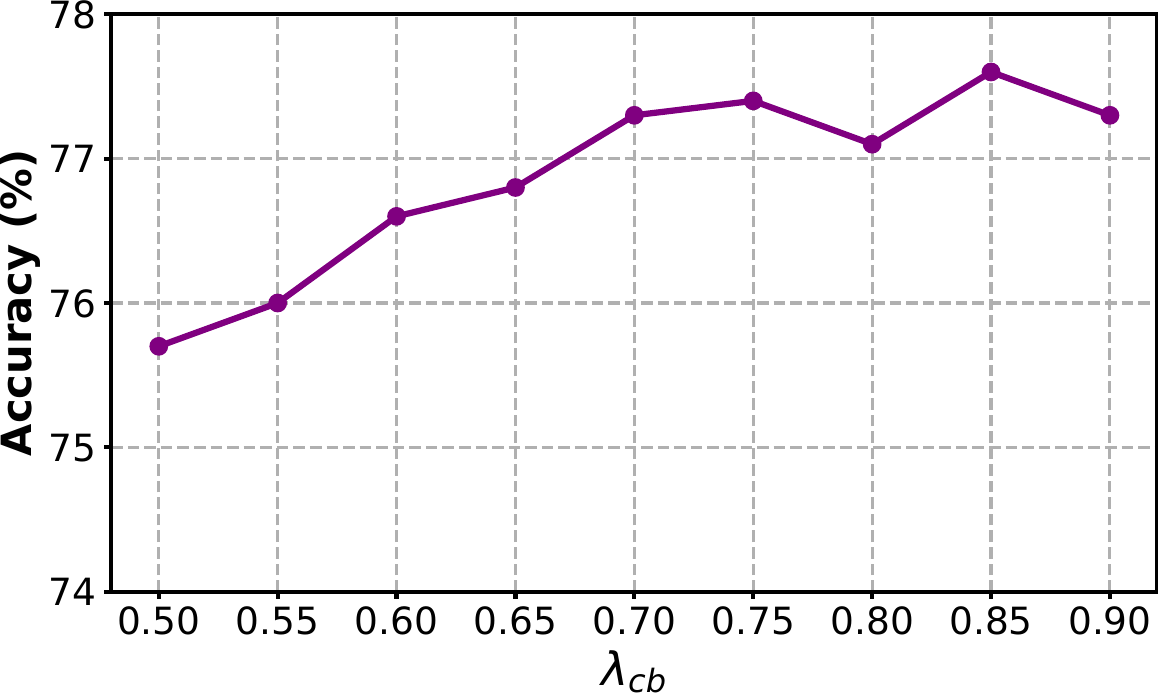}
    \caption{Parameter sensitivity about $\lambda_{cb}$.}
    \label{fig:ex_para_2}
\end{minipage}
\hfill 
\begin{minipage}{0.32\textwidth} 
    \centering 
    \includegraphics[width=\textwidth]{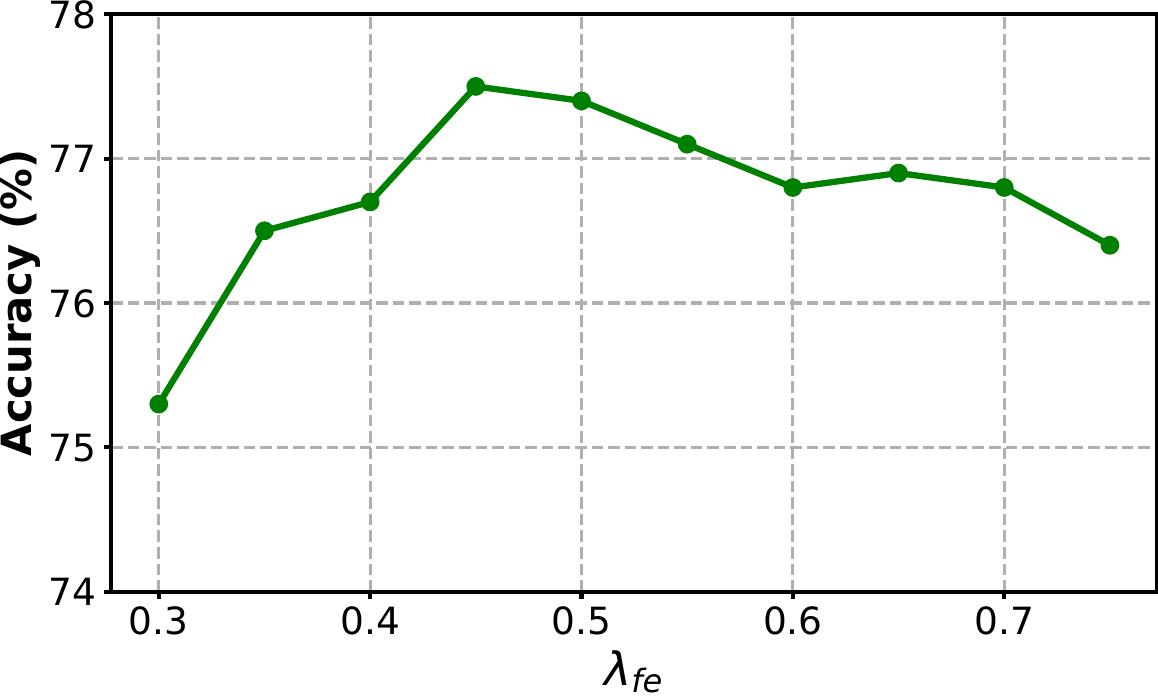}
    \caption{Parameter sensitivity about $\lambda_{fe}$.} 
    \label{fig:ex_para_3}
\end{minipage}
\vspace{-0.1in}
\end{figure*}

\begin{figure*}[t]
  \centering
  \captionsetup[subfloat]{size=footnotesize}
  \subfloat[NYU Depth V2]{%
    \includegraphics[width=0.23\linewidth]{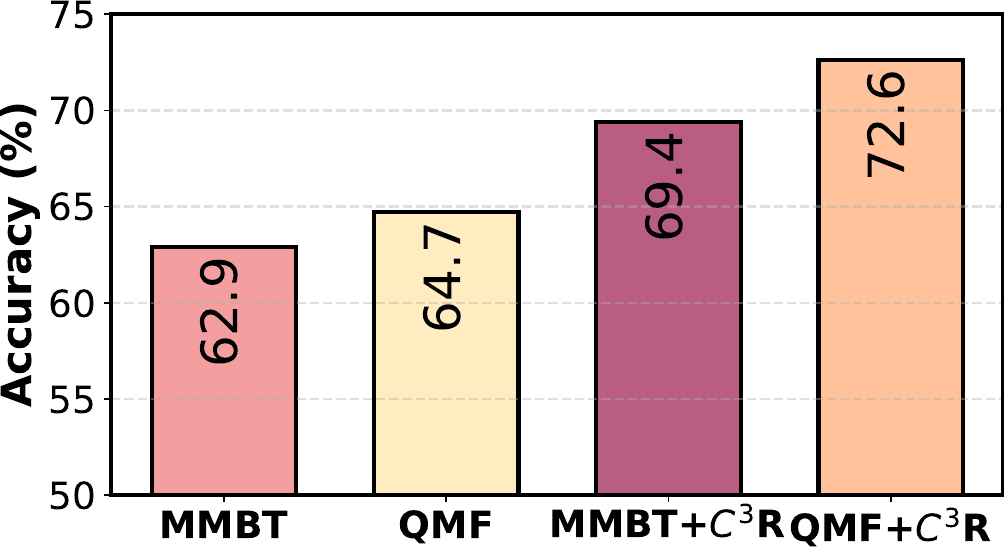}%
    \label{fig:app_noise_1}%
  }\hfill
  \subfloat[SUN RGB-D]{%
    \includegraphics[width=0.23\linewidth]{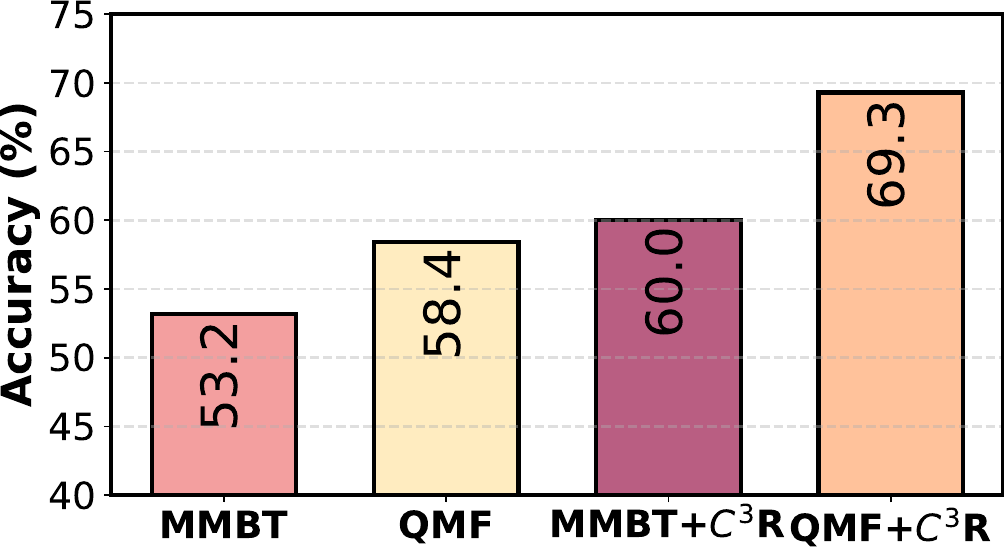}%
    \label{fig:app_noise_2}%
  }\hfill
  \subfloat[FOOD 101]{%
    \includegraphics[width=0.23\linewidth]{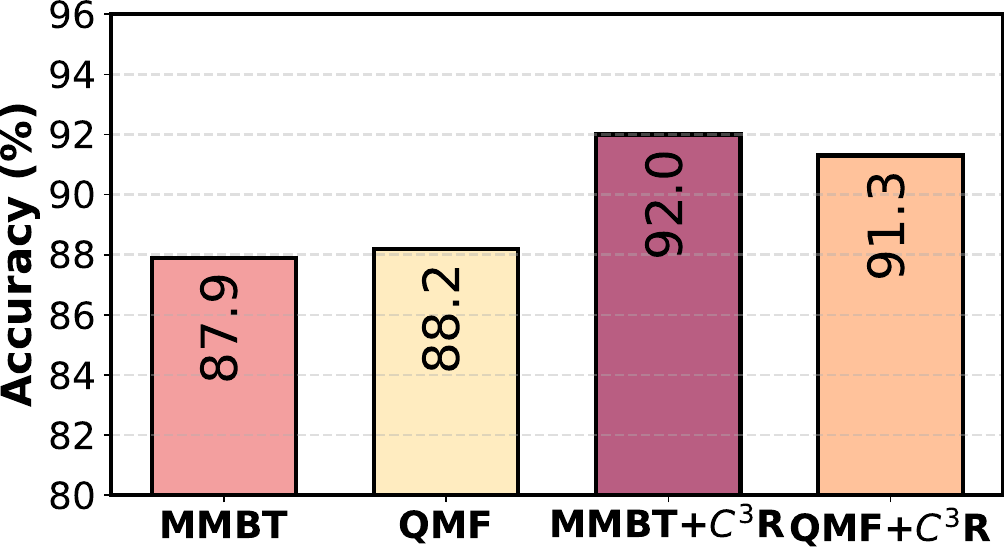}%
    \label{fig:app_noise_3}%
  }\hfill
  \subfloat[MVSA]{%
    \includegraphics[width=0.23\linewidth]{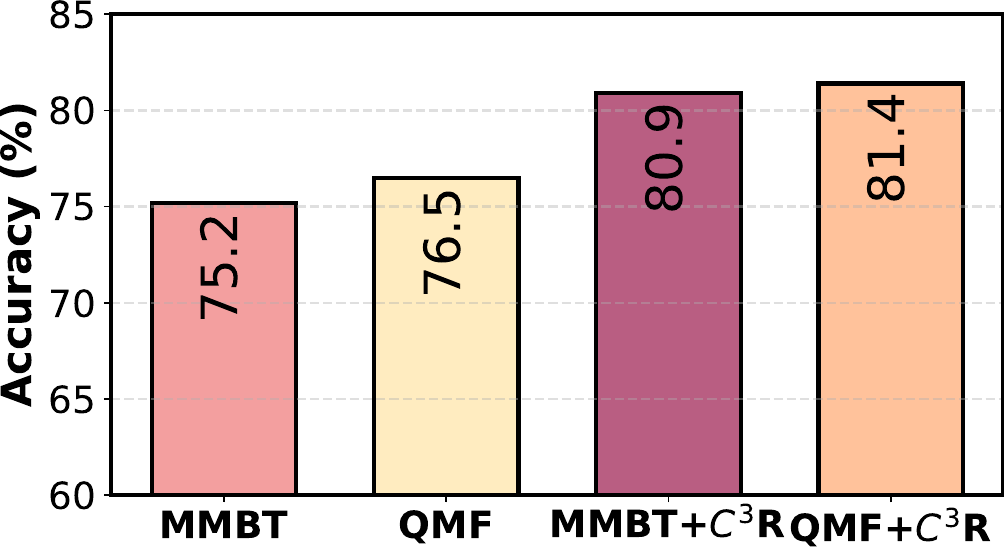}%
    \label{fig:app_noise_4}%
  }
  \caption{Performance when faces noises on four datasets: (a) NYU Depth V2, (b) SUN RGB-D, (c) FOOD 101, and (d) MVSA.}
  \label{fig:app_noise}
  \vspace{-0.1in}
\end{figure*}

\begin{figure*}[t]
  \centering
  \captionsetup[subfloat]{size=footnotesize}
  \subfloat[]{%
    \includegraphics[width=0.125\linewidth]{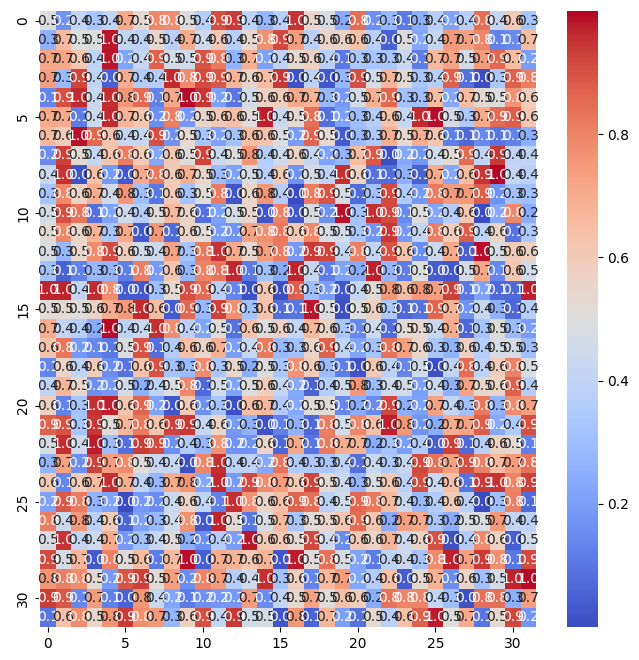}%
    \label{fig:heat3}%
  }\hfill
  \subfloat[]{%
    \includegraphics[width=0.125\linewidth]{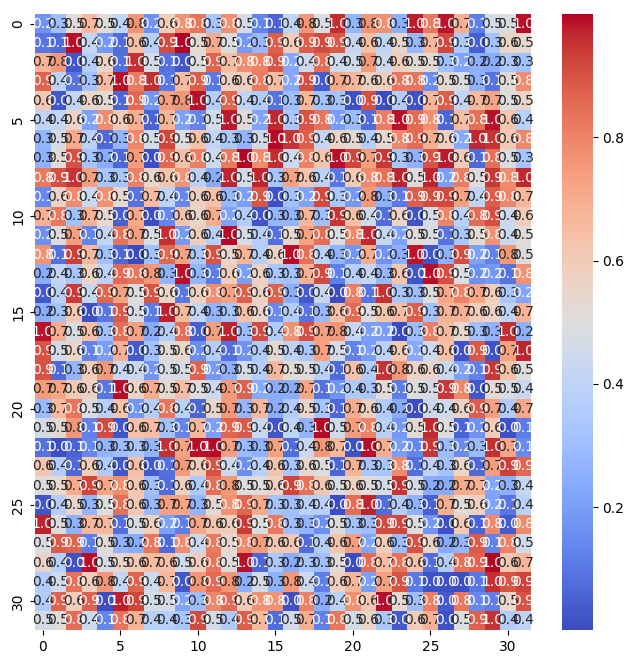}%
    \label{fig:heat4}%
  }\hfill
  \subfloat[]{%
    \includegraphics[width=0.125\linewidth]{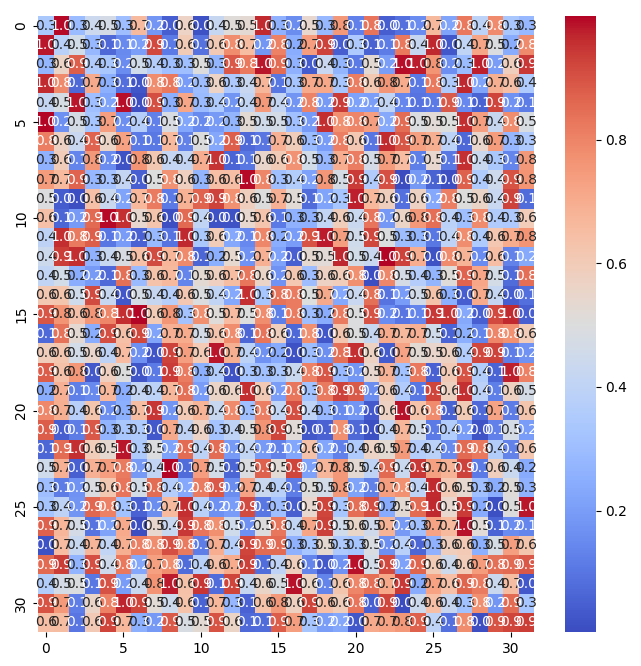}%
    \label{fig:heat5}%
  }\hfill
  \subfloat[]{%
    \includegraphics[width=0.125\linewidth]{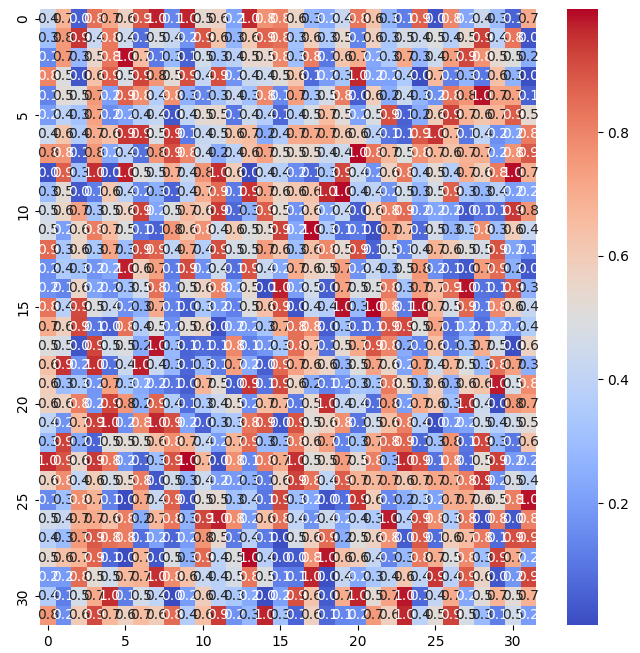}%
    \label{fig:heat6}%
  }\hfill
  \subfloat[]{%
    \includegraphics[width=0.125\linewidth]{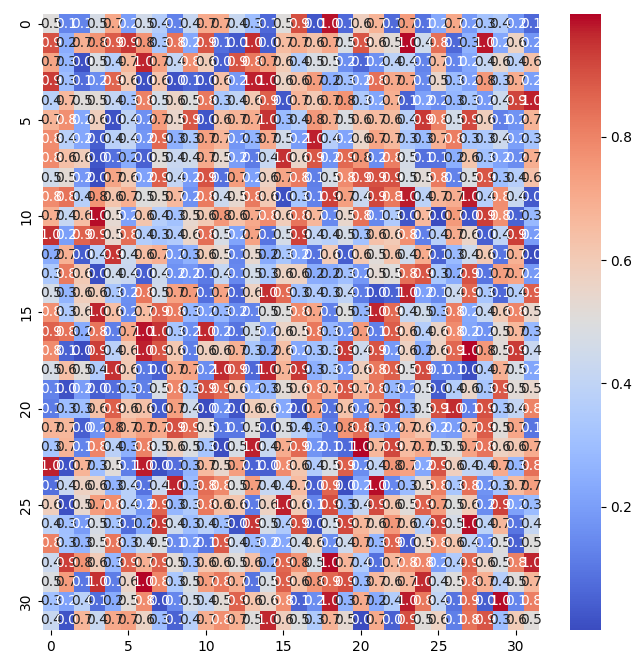}%
    \label{fig:heat7}%
  }\hfill
  \subfloat[]{%
    \includegraphics[width=0.125\linewidth]{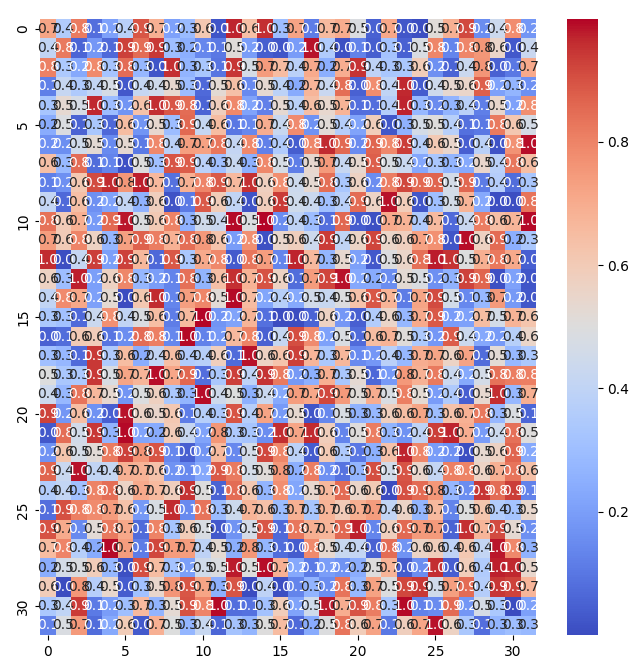}%
    \label{fig:heat8}%
  }\hfill
  \subfloat[]{%
    \includegraphics[width=0.125\linewidth]{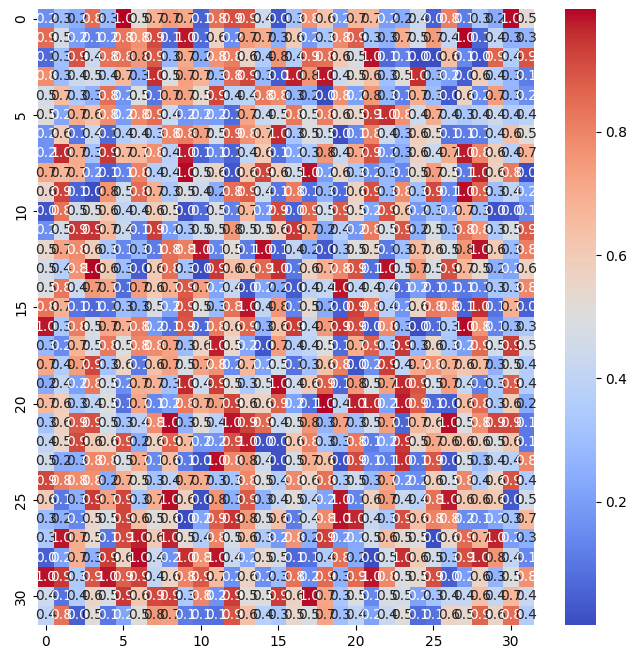}%
    \label{fig:heat7}%
  }\hfill
  \subfloat[]{%
    \includegraphics[width=0.125\linewidth]{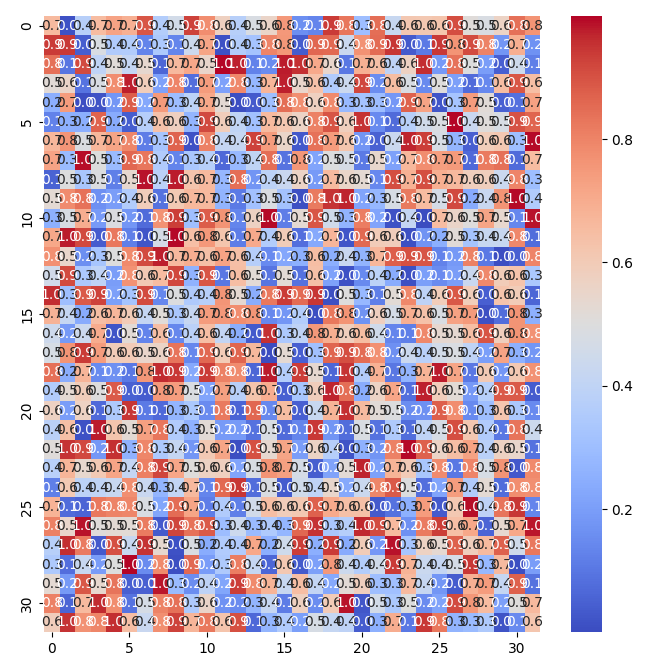}%
    \label{fig:heat8}%
  }
  \caption{Examples of visualization results. The score represents the probability that it belongs to a causal complete cause.}
  \label{fig:vis_heatmap}
\end{figure*}

\begin{figure*}[htbp]
    \centering
    \begin{minipage}{0.45\linewidth}
        \centering
        \includegraphics[width=\linewidth]{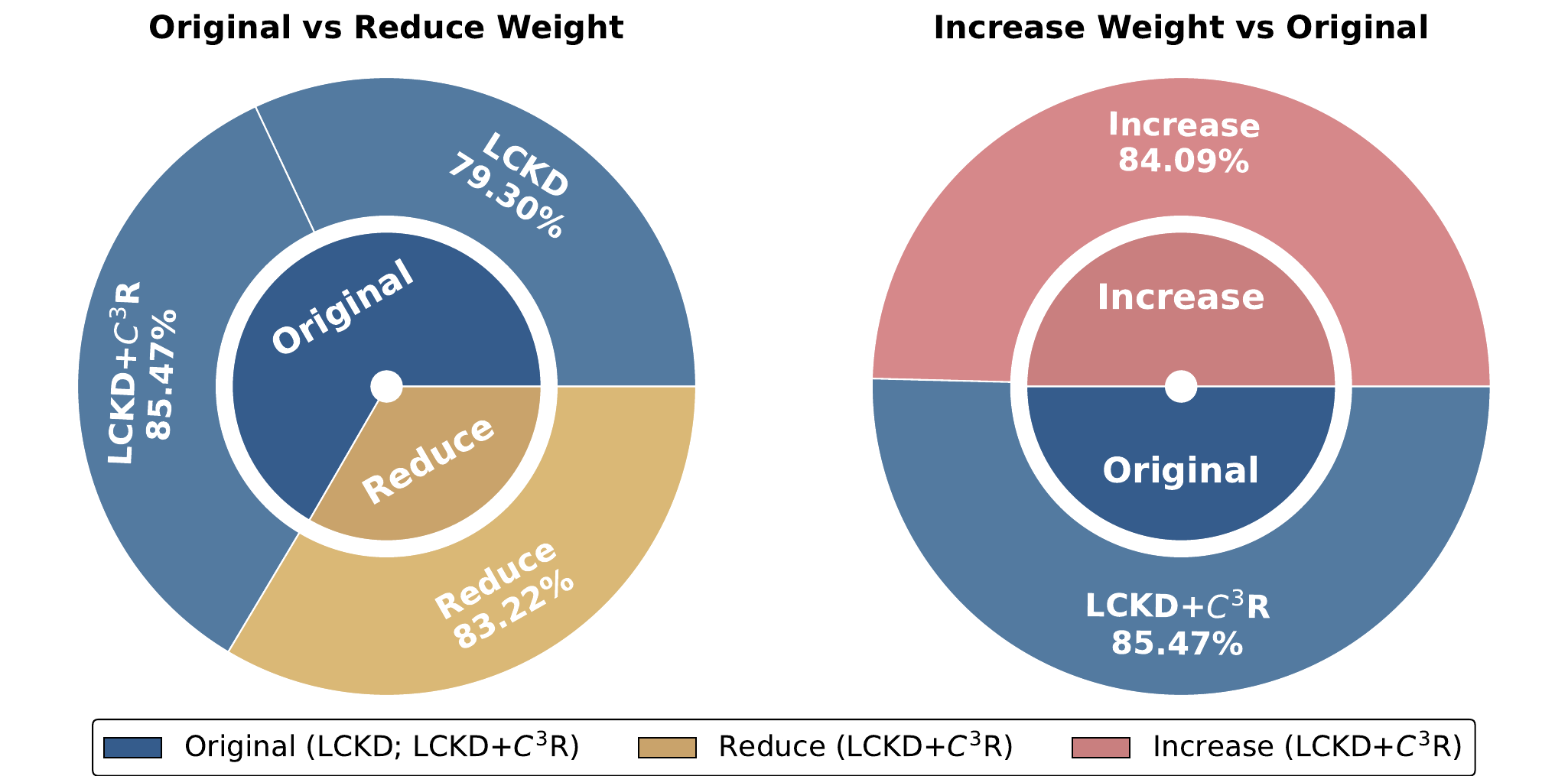}
        \caption{Effect of the extracted representation.}
        \label{fig:effect_representation}
    \end{minipage}
    \hfill 
    \begin{minipage}{0.45\linewidth}
        \centering
        \includegraphics[width=\linewidth]{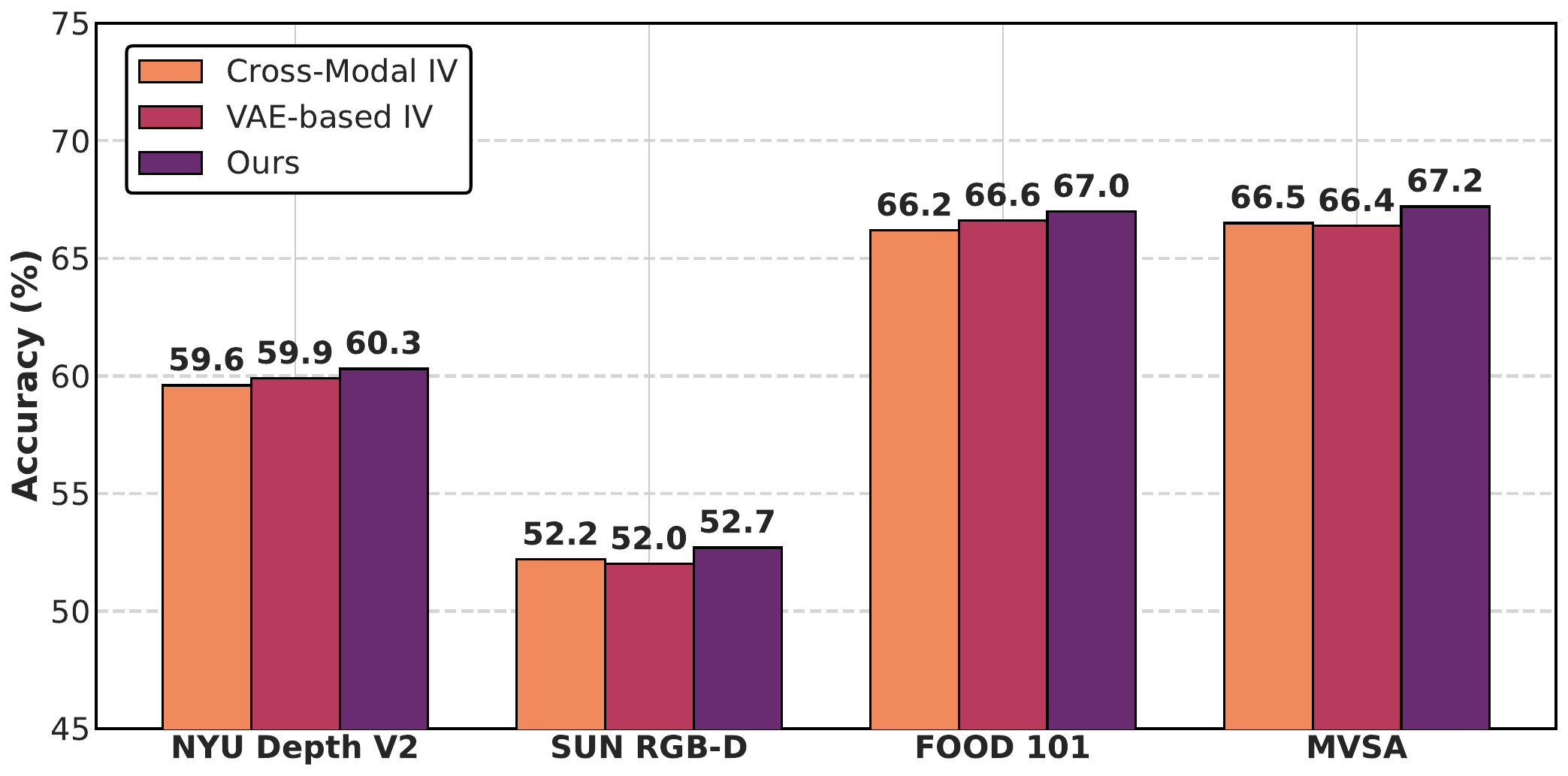}
        \caption{Selection of instrumental variable.}
        \label{fig:abla_IV}
    \end{minipage}
    
    \vspace{-0.15in}
\end{figure*}

\begin{table*}[t]
	\renewcommand{\arraystretch}{1.25}
	\renewcommand{\tabcolsep}{1.1mm}
\centering
\caption{WER (\%) comparisons on audio-visual corrupted environment. The first row represents the types of visual corruption: patch occlusion, noise, and both, and the second row indicates audio noise with different levels, SNR(dB).}
\label{table:noise}
\resizebox{1.0\linewidth}{!}{
\begin{tabular}{ccc cccccc cccccc cccccc} 
\Xhline{3\arrayrulewidth}
\multirow{2.5}{*}{\textbf{Dataset}} & \multirow{2.5}{*}{\makecell{\textbf{Input}\\\textbf{Modal}}}& \multirow{2.5}{*}{\textbf{Method}} & \multicolumn{6}{c}{\textbf{Occlusion}} & \multicolumn{6}{c}{\textbf{Noise}} & \multicolumn{6}{c}{\textbf{Occlusion+Noise}} \\  \cmidrule(l{2pt}r{2pt}){4-9} \cmidrule(l{2pt}r{2pt}){10-15} \cmidrule(l{2pt}r{2pt}){16-21} 
 & & & \textbf{clean}  & \textbf{15}  & \textbf{10}  & \textbf{5} & \textbf{0} & \textbf{-5}  & \textbf{clean}  & \textbf{15}  & \textbf{10}  & \textbf{5} & \textbf{0} & \textbf{-5}  & \textbf{clean}  & \textbf{15}  & \textbf{10}  & \textbf{5} & \textbf{0} & \textbf{-5} \\ \midrule
\multirow{6}{*}{\textbf{LRS2}} 
& A & ASR \cite{ma2021end} & 4.17 & 4.37 & 4.76 & 5.57 & 8.26 & 17.58 & \textbf{4.17} & 4.37 & 4.76 & 5.57 & 8.26 & 17.58 & \textbf{4.17} & 4.37 & 4.76 & 5.57 & 8.26 & 17.58 \\ 
& V & VSR \cite{ma2021end} & 48.11 & 48.11 & 48.11 & 48.11 & 48.11 & 48.11 & 60.11 & 60.11 & 60.11 & 60.11 & 60.11 & 60.11 & 69.61 & 69.61 & 69.61 & 69.61 & 69.61 & 69.61 \\ 
& A + V & Conformer\cite{ma2021end} & 4.91 & 5.17 & 5.36 & 6.51 & 9.85 & 17.30 & 4.84 & 5.06 & 5.33 & 6.40 & 9.67 & 17.66 & 5.03 & 5.32 & 5.63 & 6.56 & 10.41 & 20.15 \\ 
& A + V & V-CAFE\cite{hong2022vcafe} & 4.57 & 4.44 & 4.84 & 5.50 & 7.34 & 12.15 & 4.87 & 4.64 & 4.93 & 5.44 & 7.12 & 11.62 & 4.69 & 4.55 & 5.06 & 5.66 & 7.78 & 14.07 \\ 
& A + V & AV-RelScore\cite{hong2023watch} & \textbf{4.16} & \textbf{4.34} & 4.37 & 5.21 & 6.38 & 11.32 & 4.54 & \textbf{4.42} & \textbf{4.45} & 5.24 & 6.31 & 11.79 & 4.25 & \textbf{4.35} & 4.49 & 5.45 & 6.95 & 13.36 \\
& A + V & Conformer+$C^3$R & 4.19 & \textbf{4.30} & \textbf{4.32} & \textbf{5.19} & \textbf{6.25} & \textbf{11.14} & 4.21 & 4.45 & 4.59 & \textbf{5.18} & \textbf{6.18} & \textbf{11.45} & 4.20 & 4.38 & \textbf{4.42} & \textbf{5.32} & \textbf{6.74} & \textbf{12.28} \\
\midrule

\multirow{6}{*}{\textbf{LRS3}} 
& A & ASR \cite{ma2021end} & \textbf{2.53} & \textbf{2.68} & 2.97 & 3.53 & 5.64 & 12.95 & \textbf{2.53} & \textbf{2.68} & 2.97 & 3.53 & 5.64 & 12.95 & \textbf{2.53} & \textbf{2.68} & \textbf{2.97} & 3.53 & 5.64 & 12.95 \\ 
& V & VSR \cite{ma2021end} & 56.45  & 56.45 & 56.45 & 56.45 & 56.45 & 56.45 & 61.45 & 61.45 & 61.45 & 61.45 & 61.45 & 61.45 & 71.52 & 71.52 & 71.52 & 71.52 & 71.52 & 71.52 \\ 
& A + V & Conformer\cite{ma2021end} & 2.93 & 3.11 & 3.32 & 3.79 & 5.61 & 10.98 & 3.00 & 3.00 & 3.32 & 3.79 & 5.62 & 10.62 & 3.03 & 3.03 & 3.33 & 3.85 & 5.64 & 11.82 \\
& A + V & V-CAFE\cite{hong2022vcafe} & 3.39 & 3.38 & 3.46 & 3.84 & 5.34 & 9.00 & 3.49 & 3.48 & 3.63 & 3.83 & 5.31 & 8.69 & 3.67 & 3.37 & 3.69 & 4.17 & 5.70 & 10.04 \\ 
& A + V & AV-RelScore\cite{hong2023watch} & 2.91 & 2.83 & \textbf{2.89} & 3.25 & 4.81 & 8.70 & 3.05 & 2.89 & \textbf{2.92} & 3.31 & 4.61 & 8.51 & 2.95 & 2.91 & 3.10 & 3.34 & 5.11 & 9.41 \\
& A + V & Conformer+$C^3$R & 2.58 & 2.87 & 2.92 & \textbf{3.18} & \textbf{4.65} & \textbf{8.32} & 2.62 & 2.94 & 2.96 & \textbf{3.20} & \textbf{4.49} & \textbf{8.16} & 2.60 & 2.95 & 3.02 & \textbf{3.20} & \textbf{4.86} & \textbf{8.99} \\
\Xhline{3\arrayrulewidth}
\end{tabular}}
\end{table*}

\begin{figure*}
    \centering
    \includegraphics[width=\linewidth]{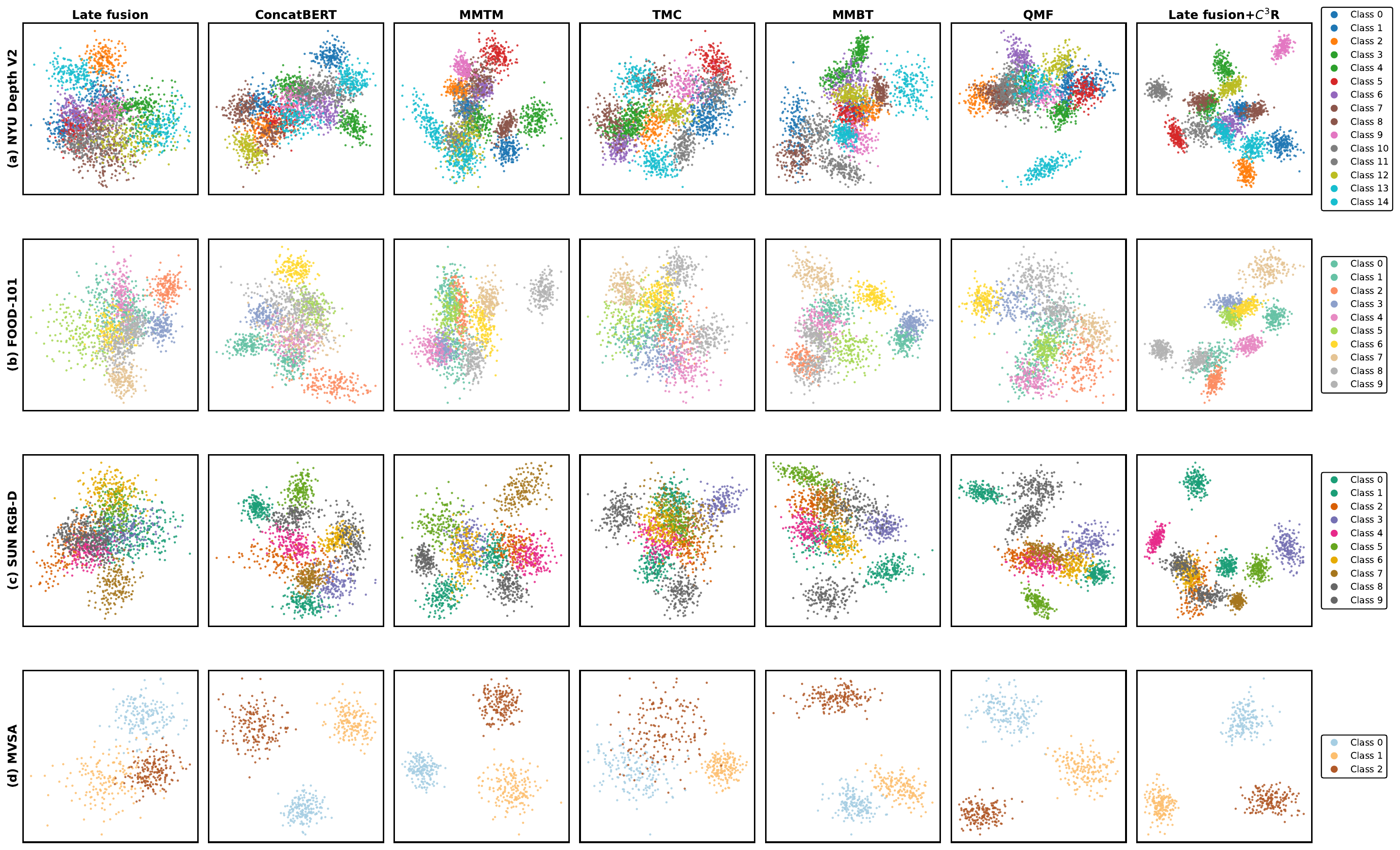}
    \caption{Qualitative t-SNE visualization of learned multimodal representations across four datasets.}
    \label{fig:t-sne}
    \vspace{-0.1in}
\end{figure*}

\begin{figure*}
    \centering
    \includegraphics[width=\linewidth]{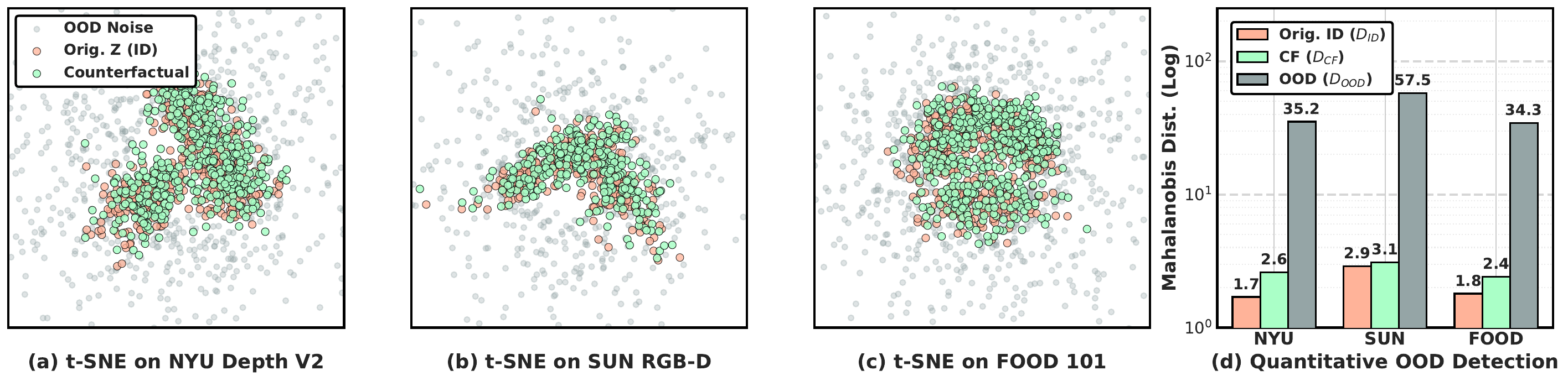}
    \caption{Evaluation of semantic integrity during counterfactual generation.}
    \label{fig:ood_analysis}
    \vspace{-0.1in}
\end{figure*}

\begin{figure*}[t]
    \centering
    \begin{minipage}{0.48\linewidth}
        \centering
        \includegraphics[width=\linewidth]{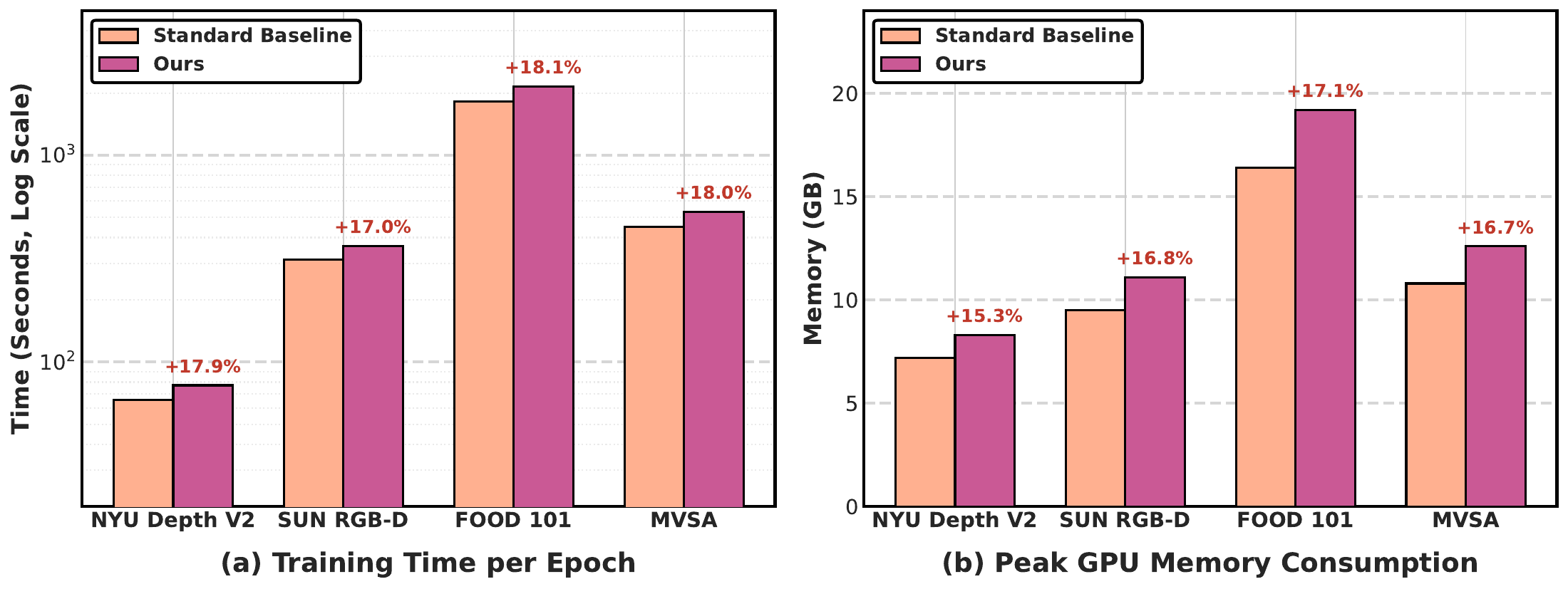}
        \caption{Computational overhead across four datasets.}
        \label{fig:overhead_analysis_breakdown}
        \vspace{-0.15in}
    \end{minipage}\hfill
    \begin{minipage}{0.48\linewidth}
        \centering
        \includegraphics[width=\linewidth]{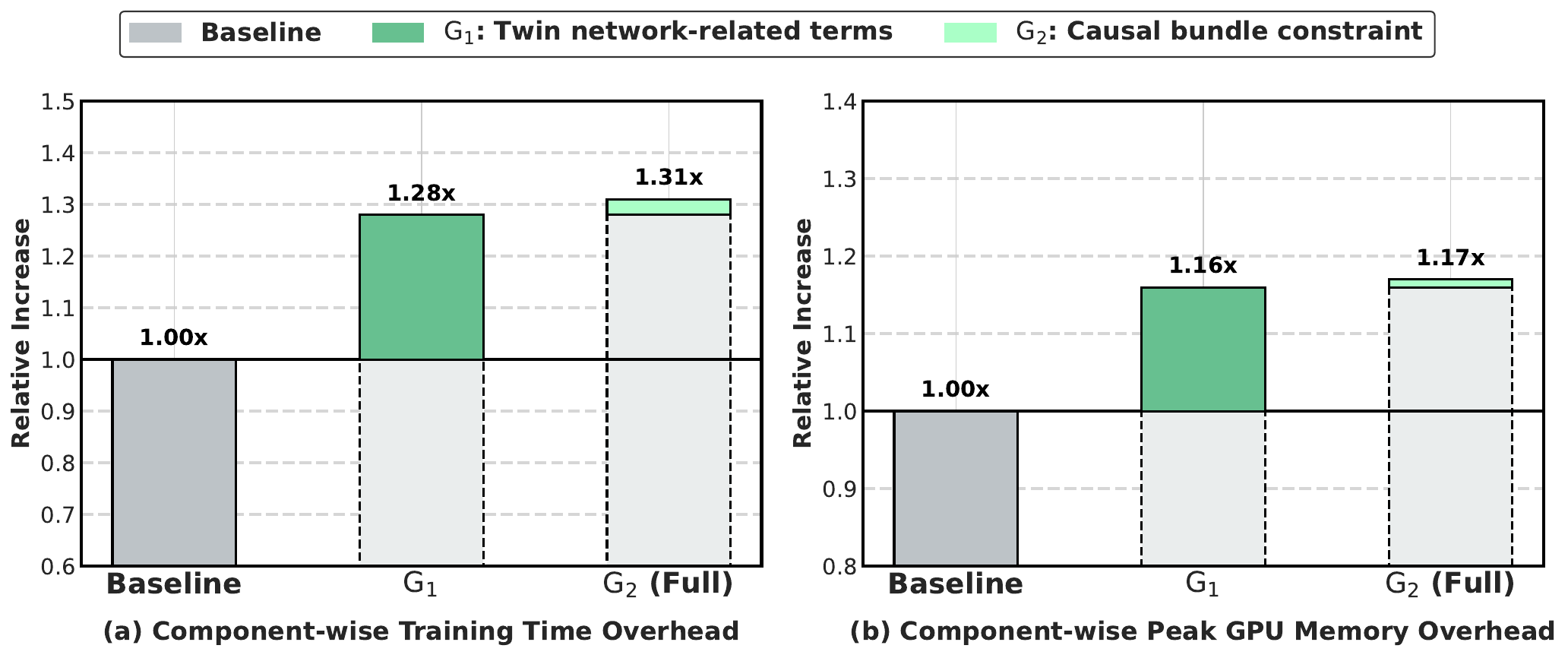}
        \caption{Component-wise profiling of the relative cost.}
        \label{fig:overhead_ablation} 
        \vspace{-0.15in}
    \end{minipage}
\end{figure*}

\begin{figure}
    \centering
    \includegraphics[width=\linewidth]{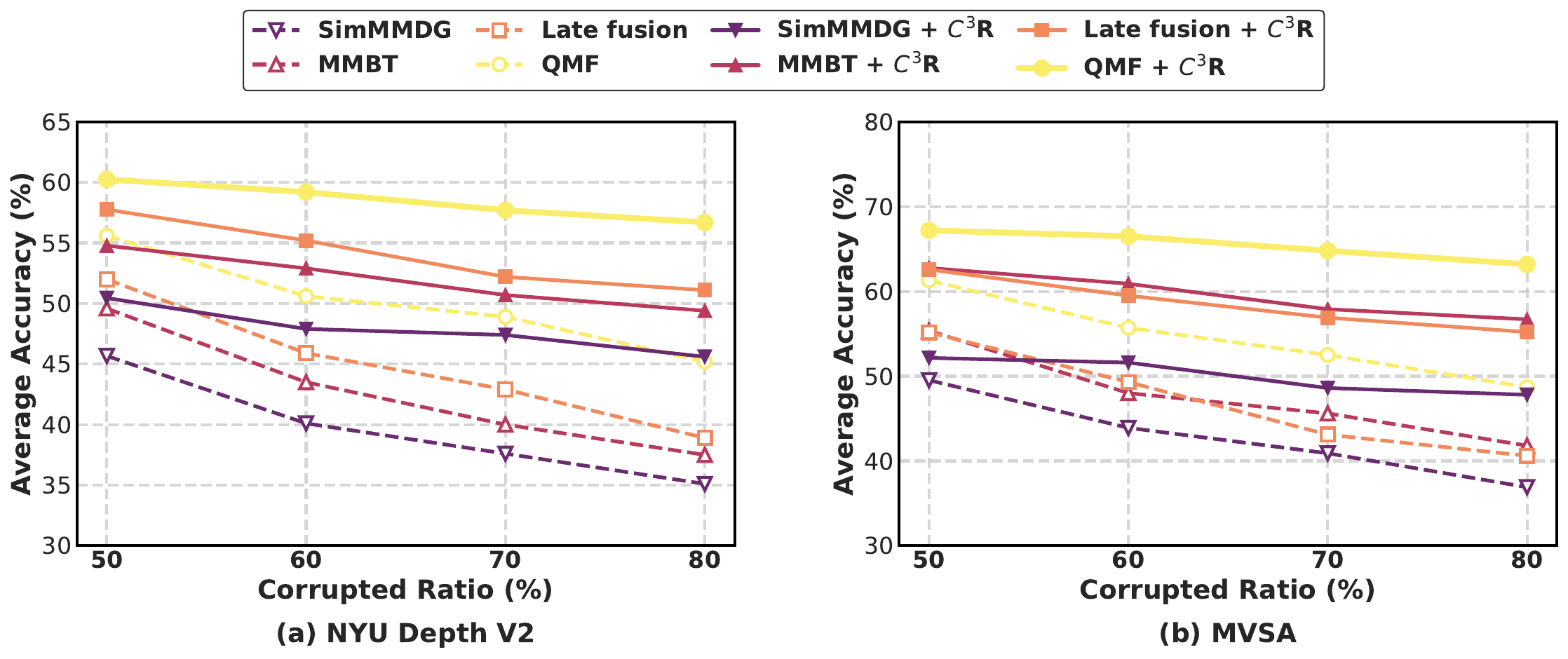}
    \caption{Performance comparison with extreme modality noise.}
    \label{fig:robust_extreme_noise}
    \vspace{-0.1in}
\end{figure}

\begin{figure}
    \centering
    \includegraphics[width=\linewidth]{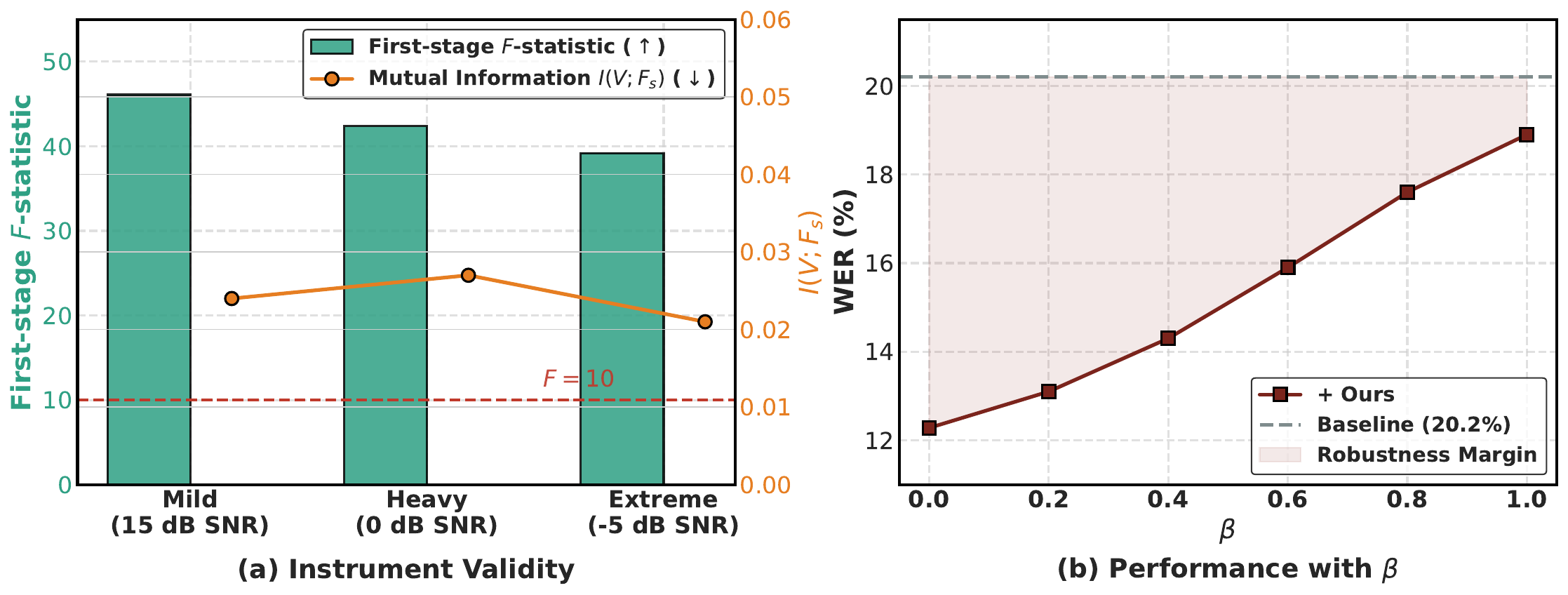}
    \caption{Evaluation of IV.}
    \label{fig:iv_added}
    \vspace{-0.1in}
\end{figure}

\section{Experiments}
\label{sec:7}

In this section, we conduct extensive experiments on various benchmark datasets to verify the effectiveness of $C^3$R. 
Specifically, we first illustrate the experimental settings in \textbf{Subsection \ref{sec:ex_experimental_settings}}. Then, we provide the performance comparison results in \textbf{Subsection \ref{sec:ex_performance_robustness}}. We record both the average and worst-case accuracy to evaluate the effectiveness and robustness. Next, consider the issues in practical applications, e.g., missing modalities and noises, we evaluate the performance of $C^3$R under these issues in \textbf{Subsection \ref{sec:ex_missing_modality}-\ref{sec:ex_noise}}. Also, to evaluate $C^3$R's ability to extract causal complete causes and how it works well, we conduct a series of visualization analyses and ablation studies in \textbf{Subsections \ref{sec:ex_learning_causal}-\ref{sec:ex_visualization}}.
More details and results are provided in \textbf{Appendix D}.

\subsection{Experimental Settings}
\label{sec:ex_experimental_settings}

\paragraph{Datasets} We select five types of datasets: (i) scenes recognition, i.e., NYU Depth V2 \cite{silberman2012indoor} and SUN RGBD \cite{song2015sun} datasets, with two modalities, i.e., RGB and depth images; (ii) image-text classification, i.e., UPMC FOOD101 \cite{wang2015recipe} and MVSA \cite{niu2016sentiment} datasets, with two modalities, i.e., image and text; (iii) segmentation when consider missing modalities on the BraTS dataset \cite{menze2014multimodal,bakas2018identifying} with four modalities, i.e., Flair, T1, T1c, and T2; (iv) EPIC-Kitchens dataset \cite{damen2018scaling} for domain shifts; and (v) MMLSynData, an MML synthetic dataset to evaluate whether learned representations contain causal sufficiency and necessity. See \textbf{Appendix D} for details.

\paragraph{Baselines}
For comparison of $C^3$R, we select 6 types of baselines for evaluation: (i) large model and foundation model for MML, i.e., CLIP \cite{sun2023eva}, ALIGN \cite{jia2021scaling}, CoOp \cite{jia2022visual}, MaPLe \cite{khattak2023maple}, and VPT \cite{jia2022visual}; 
(ii) classic MML methods, i.e., RGB \cite{explicitly3}, Depth \cite{explicitly3}, Late fusion \cite{wang2016learning}, ConcatMML \cite{zhang2021modality}, and AlignMML \cite{wang2016learning}; 
(iii) strong unimodal baselines and the corresponding multi-modal methods, i.e., Bow \cite{explicitly3}, Img \cite{explicitly3}, BERT \cite{explicitly3}, ConcatBow \cite{explicitly3}, and ConcatBERT \cite{explicitly3}; 
(iv) recently proposed and SOTA MML methods, i.e., MMTM \cite{joze2020mmtm} and TMC \cite{han2020trusted}, LCKD \cite{wang2023learnable}, UniCODE \cite{xia2024achieving}, SimMMDG \cite{dong2024simmmdg}, MMBT \cite{kiela2019supervised}, and QMF \cite{explicitly3}; (v) MML methods that specifically designed for missing modalities, i.e., HMIS \cite{havaei2016hemis}, HVED \cite{dorent2019hetero}, RSeg \cite{chen2019robust}, mmFm \cite{zhang2022mmformer}, and LCKD \cite{wang2023learnable}; and (vi) MML methods that used for domain generalization following \cite{dong2024simmmdg}, i.e., IBN-Net~\cite{nam2018batch}, Gradient Blending~\cite{wang2020makes}, TBN~\cite{kazakos2019epic}, AVSA~\cite{morgado2020learning}, Co-Attention~\cite{cheng2020look}, SENet~\cite{hu2018squeeze}, Non-Local~\cite{wang2018non}, MM-SADA~\cite{munro2020multi}, RNA-Net~\cite{planamente2022domain}, SimMMDG~\cite{dong2024simmmdg}.

\paragraph{Implementation Details} 
For the basic MML models, we follow the commonly used structure mentioned in \cite{zhang2023provable,mmlsurvey}.
For the causal representation learner, we use a three-layer multilayer perceptron (MLP) with activation functions following \cite{clevert2015fast}. The hidden dimensions are set to 64, 32, and 128. This module is inserted after the feature extractor of any MML model and learns via Eq.~\ref{eq:objective_c3r}, a projection matrix with the same dimensionality as the underlying representation.
For optimization, we use the Adam optimizer with momentum 0.8 and weight decay $10^{-4}$. The initial learning rate is 0.1 and can be linearly scaled when needed. The hyperparameters are selected by grid search, yielding $\lambda_v = 0.75$, $\lambda_{cb} = 0.7$, and $\lambda_{fe} = 0.4$ (\textbf{Subsection~\ref{sec:ex_ablation}}).
For evaluation, we randomly split the original training set into training and validation subsets and select hyperparameters on the validation set by maximizing validation performance. All results are averaged over five independent runs on NVIDIA RTX A6000 GPUs.

\subsection{Performance and Robustness Analyses}
\label{sec:ex_performance_robustness}

We assess the effectiveness of $C^3$R by measuring its impact on four benchmark datasets under modality corruption, following prior protocols \cite{han2020trusted,zhang2023provable}. Specifically, we add Gaussian noise to image modalities and blank out text modalities, and report both average accuracy (Avg.) and worst-case accuracy (Worst.) across tasks. 
Our objective is twofold: (i) to test whether $C^3$R consistently improves robustness and effectiveness, and (ii) to examine whether these gains extend to both average- and worst-case scenarios, especially under corrupted inputs.
From \textbf{Table \ref{tab:ex_1}}, we can observe that (i) On both scene recognition and image-text classification, adding $C^3$R yields consistent accuracy gains. (ii) In the presence of noise, $C^3$R enhances both average and worst-case performance, showing clear robustness advantages. (iii) The improvements are especially notable on challenging benchmarks such as SUN RGB-D and MVSA (over 4.5\%), confirming that $C^3$R scales well to more difficult and noisy conditions. (iv) The gains hold consistently across different types of baselines, demonstrating the universality of $C^3$R.
These results validate the robustness and universality of $C^3$R. By introducing causal sufficiency and necessity, $C^3$R not only boosts average accuracy but also mitigates performance degradation in worst-case scenarios.

\subsection{When Faces Missing Modalities} 
\label{sec:ex_missing_modality}
Due to the complexity of data in real systems, MML methods face the dilemma of missing modalities \cite{wang2023learnable,mmlsurvey}. This problem severely affects model performance, especially when important modes are missing. Therefore, we construct experiments to evaluate the performance of $C^3$R when facing missing modalities on BraTS. 
Specifically, we construct fifteen combinations of different modes following \cite {wang2023learnable}. Then, we record the performance of $C^3$R after five runs. From \textbf{Table \ref{tab:ex_2}}, we can observe that (i) using F1 and T1c, the model performs much better than others on Enhancing Tumour. Likewise, T1c and Flair from the Tumour Core and Whole Tumour contributed the most. (ii) The model has been significantly improved after the introduction of $C^3$R, especially when important modes are missing, e.g., F1 on Enhancing Tumour. (iii) $C^3$R can reduce the learning gap for the representations on different modal semantics, i.e., reducing the accuracy gap of difficult-to-identify Fl and T1 modalities and the easy T1c. For example, single-modality inputs which originally perform poorly are improved by more than 4\%, narrowing the gap with T1c-based combinations.
On Whole Tumour, improvements are consistently above 5\%, with the largest boost of 7.9\% under T1c+T2, confirming stable performance across tasks.
The results prove that $C^3$R can improve the stability.

\subsection{Results for Domain Generalization}
\label{sec:ex_distribution_shift}
Real-world multimodal data often exhibit significant distribution shifts across domains. A model that merely fits the training distribution may capture spurious correlations rather than causal relations. Therefore, we evaluate the performance improvement of $C^3$R under domain shifts.
Following the commonly used protocol \cite{dong2024simmmdg,munro2020multi}, we train models on multiple source domains and evaluate them on an unseen target domain using the EPIC-Kitchens dataset \cite{damen2018scaling}. This dataset contains eight action categories, i.e., ‘put’, ‘take’, ‘open’, ‘close’, ‘wash’, ‘cut’, ‘mix’, and ‘pour’, captured across three distinct kitchen environments, which serve as three separate domains, denoted as D1, D2, and D3.
We integrate $C^3$R into representative baselines under two configurations:
(i) I3D \cite{carreira2017quo} for video and BN-Inception \cite{ioffe2015batch} for audio to ensure fair comparison; and
(ii) SlowFast \cite{feichtenhofer2019slowfast} and ResNet-18 \cite{he2016deep}, which serve as stronger backbones for subsequent experiments.
The DeepAll baseline represents the naive setting without any DG-specific strategy. 
\textbf{Table \ref{tab:ex_distribution}} shows that across all configurations, incorporating $C^3$R consistently improves performance over the original baselines. Under the I3D and BN-Inception setup, $C^3$R brings an average gain of nearly 4\%, demonstrating its effectiveness even with moderate-capacity backbones. When switching to SlowFast and ResNet-18, the improvement remains stable, around 3.9\% on average. Moreover, when all three modalities are used jointly, the performance further increases. These results confirm that $C^3$R effectively enhances the generalization ability of MML.

\subsection{Learning Causal Complete Representations}
\label{sec:ex_learning_causal}
To verify whether our method $C^3$R truly extracts causal necessary and sufficient representations, we conduct experiments on the synthetic dataset, MMLSynData. Following \cite{yang2024invariant}, MMLSynData simulates MML scenarios with four types of data: sufficient and necessary causes (SNC), sufficient but unnecessary causes (SC), necessary but insufficient causes (NC), and spurious correlations (SP). We further introduce different levels of spurious correlation $D_{sp}$ for comparison, with $D_{sp}=0.3$ and $D_{sp}=0.5$.
We compare the MML methods with a baseline MML framework ($basic$) \cite{wang2016learning}. We then evaluate their correlation with the four data types in MMLSynData. As shown in \textbf{Figure \ref{fig:ex_app_3}}, incorporating $C^3$R consistently increases correlation with true causal factors (SNC, SC, NC) while suppressing correlation with spurious features (SP). 
Moreover, under a higher spurious correlation level ($D_{sp}=0.5$), $C^3$R maintains stable correlation with valid causes while keeping spurious correlation nearly unchanged, something other methods fail to achieve.
These results demonstrate that $C^3$R effectively filters out spurious information and consistently captures sufficient and necessary causal factors.

\subsection{Performance When Facing Noise}
\label{sec:ex_noise}

One objective of the experiments in \textbf{Subsection \ref{sec:ex_performance_robustness}} is to assess the impact of data noise and corruption. The gap between the worst and average results under the same setting serves as an indicator of noise sensitivity. \textbf{Table \ref{tab:ex_1}} demonstrate that $C^3$R markedly reduces this gap. We further evaluate more severe defects, such as missing modalities, and obtain similar results (see \textbf{Table \ref{tab:ex_2}}). 
To more intuitively evaluate the robustness of $C^3$R under noisy conditions, we additionally experiments on the benchmarks used in \textbf{Table \ref{tab:ex_1}}. Specifically, we apply random masks to 30\% of the data regions. We then select MMBT and QMF as baselines to measure performance changes before and after integrating $C^3$R. \textbf{Figure \ref{fig:app_noise}} shows that (i) noise reduces the performance of the baseline MML models by over 5\%, while (ii) after incorporating $C^3$R, the performance drop remains below 2\% compared with the original results (\textbf{Table \ref{tab:ex_1}}), even though some important features are masked. These results further confirm the robustness and effectiveness of $C^3$R in handling noisy data.

To move beyond passive feature aggregation and examine our framework's active causal filtration capacity, we further extend our empirical validation to extreme modality noise and real-world physical distortions.
Specifically, on simulated configurations, we follow the internationally recognized controlled corruption paradigm \cite{beemelmanns2024multicorrupt,hendrycks2019benchmarking,chen2023benchmarking} on the validation sets of NYU Depth V2 and MVSA, injecting high-intensity synthetic noise (randomly chosen between Gaussian noise and region masking) to the image modality with the corruption ratio scaling deeply from 50\% to 90\%. \textbf{Figure~\ref{fig:robust_extreme_noise}} reveals that while standard multi-modal baselines exhibit a continuous performance collapse as the corruption ratio escalates, the model integrated with $C^3$R undergoes a mild initial degradation and plateaus, maintaining a high performance bound even when 80\% of the samples are heavily corrupted. To validate this on real-world benchmarks, we implement the demanding audio-visual speech recognition (AVSR) evaluation protocol \cite{hong2023watch} on the LRS2 \cite{chung2017lip} and LRS3 \cite{afouras2018lrs3} datasets, embedding $C^3\text{R}$ to a classic Conformer Fusion network \cite{ma2021end}. This benchmark introduces highly threatening bi-modal physical corruptions, where the acoustic channel is poisoned by intense babble noise (SNR from Clean down to $-5$dB) and the visual stream is ruined by compound patch occlusions and high-order transmission blur. As shown in \textbf{Table~\ref{table:noise}}, as the environment deteriorates, the native Conformer suffers from acute feature poisoning, with its Word Error Rate (WER) escalating sharply, performing even worse than the audio-only uni-modal baseline; whereas Conformer+$C^3\text{R}$ demonstrates stable improvements across all noise levels, matching or even outperforming the SOTA baseline. These empirical findings confirm that $C^3$R can effectively filter out harmful information and aggregate helpful features.

\subsection{Ablation Study}
\label{sec:ex_ablation}

\subsubsection{Effect of Components within $C^3$R}
To evaluate the effect of each item in $C^3$R, we evaluate the performance change on LCKD+$C^3$R. We record the performance changes before and after introducing specific terms. We consider the standard and corner case (missing modality), and conduct experiments on FOOD 101 and BraTS. The results are shown in \textbf{Figure \ref{fig:ex_abla}}. We can observe that each item plays an important role.

\subsubsection{Model efficiency} 
Since the proposed $C^3$R is designed as a plug-and-play module, it is essential to verify its practical efficiency in real-world applications. To this end, we investigate the balance between model performance and computational cost. Specifically, we compare the trade-off performance of several baseline models with and without integrating $C^3$R, using the same Conv4 backbone to ensure fairness. As illustrated in \textbf{Figure \ref{fig:ex_model_effi}}, incorporating $C^3$R yields a substantial performance improvement while incurring only a minor increase in computational overhead. 
To provide a more comprehensive breakdown, we conducted a profiling of the training time (per epoch) and peak GPU memory consumption across multiple datasets in \textbf{Appendix D-I}.
This demonstrates that $C^3$R achieves an excellent balance between effectiveness and efficiency.

\subsubsection{Parameter sensitivity} 
We determine the hyperparameters of the regularization term empirically based on validation performance. Specifically, for each experimental setting, we evaluate the influence of different values of $\lambda_v$, $\lambda_{cb}$, and $\lambda_{fe}$ on model performance. The search range for each parameter is set to $\left[0.3, 0.9\right]$. We first conduct a coarse-grained grid search with a step size of 0.05 to identify the optimal interval, followed by a fine-grained search with a step size of 0.01 within that range. 
\textbf{Figures \ref{fig:ex_para_1}–\ref{fig:ex_para_3}} show that the model achieves its best performance when $\lambda_v = 0.75$, $\lambda_{cb} = 0.7$, and $\lambda_{fe} = 0.4$, which are adopted as the default settings. Moreover, the performance curves exhibit smooth trends, indicating that the model is insensitive to small hyperparameter variations. 

\subsubsection{Selection of instrumental variable}
To investigate how different choices for the IV affect the stability of the $C^3$ risk estimation, we design an ablation study comparing three distinct IV construction variants. Specifically, we compare our method with two representative approximations: (i) Cross-Modal IV: In this variant, we use the detached latent projection of the secondary modality as the instrumental variable for the primary modality following \cite{miao2018identifying}, which uses multi-view proxy variables in causal inference. It relies on the assumption that modality-specific spurious factors are statistically independent. By cross-referencing modalities, it attempts to isolate the shared causal factor while satisfying the exclusion restriction. (ii) VAE-based IV: Inspired by \cite{hartford2017deep,alemi2016deep}, this variant maps the multi-modal input to a latent Gaussian distribution using a Variational Autoencoder (VAE) structure. The IV $V$ is sampled via the reparameterization trick, and the Kullback-Leibler divergence forces the variable to discard high-frequency, modality-specific spurious noise $F_s$ while retaining the underlying causal core.
The results are provided in \textbf{Figure \ref{fig:abla_IV}}. We can observe that all three IV variants yield stable performance gains over the standard multi-modal baselines, showing the broad applicability of our causal framework. Besides, our method achieves the optimal results, i.e., achieves the highest overall accuracy on different datasets, even when all modalities are corrupted by extreme noise. This demonstrates the advantage of our method.

To further validate the performance of IV under extreme operational conditions, we report dedicated stress-test ablation studies.
Firstly, we evaluate the first-stage $F$-statistic \cite{staiger1994instrumental}, where $F > 10$ is universally accepted as the threshold for a valid instrument \cite{stock2002testing}. We also measure $I(V; F_s)$ between the constructed instrument $V$ and the spurious confounding features $F_s$ following \cite{belghazi2018mutual}. As shown in \textbf{Figure~\ref{fig:iv_added}(a)}, even at the extreme operational boundary of $-5$dB SNR, the IV maintains a good performance.
Then, to explicitly simulate the edge-case scenario where the exclusion restriction is violated, we manually injected an exogenous contamination coefficient $\beta \in [0, 1]$ following \cite{conley2012plausibly}, defined as $V^{c} = (1-\beta)V + \beta F_s$.  The results are shown in \textbf{Figure~\ref{fig:iv_added}(b)}, as $\beta$ scales asymptotically from $0.0$ (i.e., pure instrument) to $1.0$ (i.e., complete violation and full representation leakage), the model performance reduces slightly, and is still better than the baselines.

\subsection{Visualization Analyses}
\label{sec:ex_visualization}

\subsubsection{Visualization of Causal Complete Cause}
To better visualize how $C^3$R identifies and reweights causal factors, we construct a series of qualitative demonstrations.
Specifically, for each of the datasets used in our experiments, we randomly sample several training instances and visualize the importance heatmaps of sufficient and necessary causes derived from the learned $C^3$R representations. The resulting heatmaps, shown in \textbf{Figure \ref{fig:vis_heatmap}}, provide evidence that $C^3$R can distinguish causal regions from spurious correlations.
To further elucidate the practical role of $C^3$R and to analyze how it reshapes representations toward causal completeness, we conduct visualization experiments using the BraTS dataset as a case study. This dataset includes four modalities, F1, T1, T1c, and T2, with LCKD adopted as the baseline method. The results are summarized in \textbf{Figure \ref{fig:effect_representation}}. Here, ``Original'' denotes the representations directly extracted from LCKD with $C^3$R, ``Reduce'' refers to reducing the weights of high-weight elements and feeding them into the frozen classification head, while ``Increase'' doubles the weights of low-weight representation elements before normalization.
The visualization shows that $C^3$R adaptively adjusts the weight distribution and yields notable accuracy gains, demonstrating that $C^3$R effectively identifies and emphasizes the causal components.

\subsubsection{Visualization of Feature Space}
To better understand how the proposed $C^3$R affects the learned multimodal representations, we conduct a qualitative t-SNE analysis across multiple datasets. 
We consider six representative methods: Late fusion, ConcatBERT, MMTM, TMC, MMBT, QMF, and Late fusion+$C^3$R. For each method, we extract the penultimate-layer representations and project them into 2D using t-SNE. For large-scale datasets with many categories, e.g., NYU Depth V2, FOOD-101, and SUN RGB-D, we follow common practice and only visualize a subset of the classes to avoid clutter while keeping inter-class structure observable: sample 15 categories on NYU Depth V2, 10 on FOOD-101 and SUN RGB-D. 
The results are shown in \textbf{Figure \ref{fig:t-sne}}. We can observe that across all datasets, the baseline Late fusion exhibits the worst clustering quality; but when introducing $C^3$R, it consistently produces the most discriminative embeddings on all datasets, with clearly separated and compact clusters. These visual results corroborate our quantitative gains: enforcing causal sufficiency and necessity through $C^3$R not only improves accuracy but also regularizes the representation space towards clearer inter-class separation and reduced intra-class dispersion, leading to more robust and interpretable multimodal features.

\subsection{Semantic Integrity of Counterfactual Generation}
\label{sec:semantic_integrity}

To empirically validate that our twin network strictly maintains semantic integrity and avoids generating out-of-distribution (OOD) noise during counterfactual intervention, we conduct a validity analysis from both qualitative and quantitative perspectives.

\subsubsection{Qualitative Visualization via t-SNE}
To provide an evaluation across different modality couplings, we visualize the latent spaces of three distinct datasets (NYU Depth V2, SUN RGB-D, and FOOD 101) using t-SNE (perplexity=30). Specifically, we extract the high-dimensional multi-modal representations from the penultimate layer of our network prior to the final classifier. As illustrated in \textbf{Figure \ref{fig:ood_analysis}}(a)-(c), we project the original In-Distribution (ID) representations, the generated counterfactual representations ($\text{Z}_{c,i}$), and samples with Gaussian noise (sampled from $\mathcal{N}(0, \sigma^2 \mathbf{I})$, where $\sigma^2$ is matched to the empirical variance of the ID features to ensure a fair OOD baseline). The visualizations consistently demonstrate that across all datasets, the counterfactual samples do not scatter randomly into the latent space. Instead, they exhibit a trajectory of tight adherence and local shift around the boundaries of the original data manifolds. This confirms that the gradient-guided perturbation respects the semantic neighborhood limits imposed by Theorem \ref{theorem:causal_sustenance}.

\subsubsection{Quantitative OOD Detection} 
To eliminate potential visual biases introduced by dimensionality reduction, we quantitatively evaluate the semantic deviation directly in the original high-dimensional feature space using the Mahalanobis distance \cite{de2000mahalanobis}, a gold-standard metric for OOD detection. Following the established protocol, we first compute the empirical class-conditional means and the tied covariance matrix using the training set representations. Subsequently, we measure the statistical distance of various representations to these fitted distributions. As reported in \textbf{Figure \ref{fig:ood_analysis}}(d), across all evaluated datasets, the average Mahalanobis distance of our counterfactual representations ($D_{CF}$) remains exceptionally close to that of the original ID validation samples ($D_{ID}$). In stark contrast, the random noise samples exhibit a much higher distance ($D_{OOD}$, shown in log scale). This quantitative evidence confirms that our framework safely performs causal interventions within the valid data distribution, ensuring the reliability of the necessity evaluation.

%%%%%%%%%%%%%%%%%%%%%%%%%%%%%%%%%%%%%%%%%%%%%%%%%%%%%%%%%%%%%%%%

%%%%%%%%%%%%%%%%%%%%%%%%%%%%%%%%%%%%%%%%%%%%%%%%%%%%%%%%%%%%%%%%
\section{Conclusion}
\label{sec:8}
In this work, we propose a causal foundation for MML by introducing the concept of Causal Complete Cause ($C^3$), which formalizes sufficiency and necessity as essential criteria for MML representation quality. 
Unlike prior approaches that rely on exogeneity and monotonicity, the proposed methodology provides a principled way to evaluate whether learned representations capture true causal factors, even under spurious correlations and modality conflicts. 
To operationalize $C^3$ in practice, we develop a twin-network architecture: the real-world branch leverages instrumental variables to identify causal factors, while the hypothetical-world branch generates counterfactuals via gradient-based interventions. Constraints on causal bundle consistency and sustenance preservation ensure reliable estimation and stability under interventions. Theoretical analyses confirm that this framework faithfully measures both sufficiency and necessity while maintaining causal robustness.
Building on these results, we propose $C^3$ Regularization ($C^3$R), a plug-and-play strategy that minimizes $C^3$ risk to enforce causal completeness. $C^3$R is model-agnostic and can be seamlessly integrated into existing MML systems. Extensive experiments across various benchmark datasets demonstrate the advantages of $C^3$R.
We believe this framework lays the foundation for future research on causally grounded MML and its deployment in real-world scenarios.

\bibliographystyle{IEEEtran}
\bibliography{reference}

\end{document}